\ifdefined\XeTeXversion\else\pdfoutput=1\fi
\makeatletter\ifdefined\XeTeXversion
  \@namedef{ver@microtype.sty}{0000/00/00}\@namedef{opt@microtype.sty}{tracking=smallcaps}
\fi\makeatother
\PassOptionsToPackage{table}{xcolor}
\PassOptionsToPackage{hyphens}{url}
\documentclass[11pt, letterpaper, shortlabels]{berkeley}
\makeatletter\ifdefined\XeTeXversion
  \expandafter\let\csname ver@microtype.sty\endcsname\relax
  \expandafter\let\csname opt@microtype.sty\endcsname\relax
  \usepackage[protrusion=true]{microtype}
\fi\makeatother
\ifdefined\XeTeXversion\fi

\usepackage{hyperref}
\usepackage[capitalize,noabbrev]{cleveref}
\usepackage[authoryear, round]{natbib}
\usepackage[all]{hypcap}

\usepackage{amsmath, amssymb, mathtools, amsthm, mathrsfs}
\usepackage{nicefrac}

\usepackage{multirow, makecell, caption, subcaption}
\usepackage{graphicx, booktabs, array}
\usepackage{longtable}
\usepackage{listings}
\lstdefinestyle{transcript}{basicstyle=\ttfamily\scriptsize, breaklines=true, breakatwhitespace=false,
  columns=fullflexible, keepspaces=true, showstringspaces=false, frame=single, framerule=0.3pt,
  rulecolor=\color{black!30}, xleftmargin=4pt, xrightmargin=4pt, aboveskip=3.5pt, belowskip=3.5pt}
\lstnewenvironment{transcript}{\lstset{style=transcript}}{}

\usepackage{microtype, xspace, enumitem}
\usepackage{setspace}
\usepackage{soul}

\usepackage{xcolor}
\definecolor{NDblue}{RGB}{12, 35, 64}
\definecolor{NDgold}{RGB}{174, 145, 66}
\hypersetup{
    colorlinks = true,
    linkcolor = NDblue,
    citecolor = NDgold,
    urlcolor = NDblue,
    filecolor = NDblue,
    pdftitle = {Bench-DoReMi: Can LLMs Repair Domain Models with Missing Information?},
    pdfauthor = {Lang Gao, Shangxuan Chen, Jinghui Zhang, Chenxi Wang, Xiuying Chen}
}

\let\ClassFootRule\footrule
\renewcommand{\footrule}{\hsize=\headwidth\ClassFootRule}

\renewcommand{\topfraction}{0.8}
\renewcommand{\bottomfraction}{0.5}
\renewcommand{\textfraction}{0.2}
\renewcommand{\floatpagefraction}{0.75}
\Crefformat{equation}{#2Eq.\;(#1)#3}
\Crefformat{figure}{#2Figure #1#3}
\Crefformat{table}{#2Table #1#3}
\Crefformat{section}{#2Section #1#3}
\Crefformat{assumption}{#2Assumption #1#3}
\Crefname{assumption}{Assumption}{Assumptions}
\Crefname{appendix}{Appendix}{Appendices}

\usepackage{crossreftools}
\newcommand{\cmark}{\ding{51}}
\newcommand{\xmark}{\ding{55}}
\newcommand{\pmark}{$\circ$}
\definecolor{gA}{HTML}{86BC84}
\definecolor{gB}{HTML}{4E9F57}
\definecolor{gC}{HTML}{2C7A3A}
\definecolor{gD}{HTML}{0F5124}
\definecolor{oA}{HTML}{DDA56E}
\definecolor{oB}{HTML}{C37B31}
\definecolor{oC}{HTML}{9A5214}
\definecolor{nz}{gray}{0.62}
\definecolor{faultbg}{HTML}{EEF4F1}
\definecolor{headbg}{HTML}{E4ECF2}
\definecolor{gainup}{rgb}{0.05,0.50,0.15}
\definecolor{gaindown}{rgb}{0.75,0.10,0.10}
\newcommand{\deltafont}{\fontsize{7}{8}\selectfont}

\newcommand{\dz}[1]{\,{\textcolor{gray}{\deltafont #1}}}
\newcommand{\dg}[2]{\,{\textcolor{#1}{\deltafont #2}}}
\newcommand{\hangdagger}{\let\flagdagger\dagger\renewcommand{\dagger}{{\mathrlap{\flagdagger}}}}

\definecolor{DRMdo}{HTML}{2F5597}
\definecolor{DRMre}{HTML}{C55A11}
\definecolor{DRMmi}{HTML}{548235}
\newif\ifDRMicon \DRMicontrue
\DeclareRobustCommand{\doremi}{\texorpdfstring{\mbox{\textsc{Bench-\textcolor{DRMdo}{Do}\textcolor{DRMre}{Re}\textcolor{DRMmi}{Mi}}}}{Bench-DoReMi}}
\DeclareRobustCommand{\doremilogo}{\texorpdfstring{\mbox{\ifDRMicon\raisebox{-0.18em}{\includegraphics[height=1.1em]{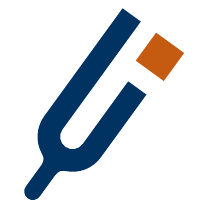}}\kern0.08em\fi\doremi}}{Bench-DoReMi}}


\usepackage{titletoc}
\usepackage{multicol}
\titlecontents{asection}[14pt]{\addvspace{0.12em}\fontsize{9.2}{10.4}\selectfont\bfseries\color{BerkeleyBlue}}{\contentslabel{14pt}}{}{\hfill\contentspage}
\titlecontents{asubsection}[32pt]{\fontsize{8.2}{9.1}\selectfont}{\contentslabel{18pt}}{}{\hspace{0.4em}\titlerule*[0.55pc]{.}\contentspage}
\titlecontents{asubsubsection}[57pt]{\fontsize{7.2}{8.0}\selectfont\color{black!70}}{\contentslabel{25pt}}{}{\hspace{0.4em}\titlerule*[0.55pc]{.}\contentspage}

\definecolor{DRMband}{HTML}{D3DCE9}
\definecolor{DRMzebra}{HTML}{EAEEF5}
\newcommand{\band}{\rowcolor{DRMband}}
\newcommand{\zebra}{\rowcolor{DRMzebra}}

\let\DRMrlap\rlap
\DeclareRobustCommand{\crest}[1]{\raisebox{-0.28em}{\let\rlap\DRMrlap\includegraphics[height=1.35em]{figures/#1}}\hspace{0.3em}}
\author[1,*]{Lang Gao}
\author[1,*]{Shangxuan Chen}
\author[1]{Jinghui Zhang}
\author[2]{Chenxi Wang}
\author[1,$\dagger$]{Xiuying Chen}
\affil[1]{\crest{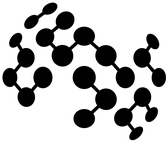}Mohamed bin Zayed University of Artificial Intelligence}
\makeatletter\renewcommand\AB@affilsepx{\protect\\[2pt]\protect\Affilfont}\makeatother
\affil[2]{\crest{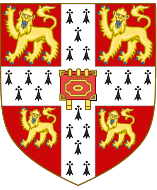}University of Cambridge}
\affil[{}{}]{$^*$Equal contribution\quad $^\dagger$Corresponding author}
\affil[{}{}]{\texttt{\{lang.gao, shangxuan.chen, xiuying.chen\}@mbzuai.ac.ae}}

\title{\doremilogo: Can LLMs Repair Domain Models with Missing Information?}

\begin{abstract}
Domain-specific models often make repeated prediction errors on certain inputs---mistakes that are hard to fix when data and technical support are limited. Can large language models (LLMs) repair these models by editing their weights directly? To test this, we introduce \doremilogo, a benchmark of 65 faulty models across seven domains and three modalities. By varying tool access and information disclosure, we check whether LLM edits can fix targeted errors without hurting performance on other inputs. Across seven leading open and closed LLMs, only the strongest closed models succeed in most trials, especially when they can use code to analyze weights and run the target model. When the fault is known and the model can be run, LLMs succeed in 62\% of trials. However, when given only the weights, they often miss errors that lack obvious outliers, and success drops sharply to 4\%. Overall, while LLMs can repair some models with enough context and tools, reliable repair under tight resource limits remains a major challenge.

\vspace{0.6em}\noindent\textbf{Code and data:} \url{https://github.com/HeartyHaven/Bench-DoReMi}
\end{abstract}

\begin{document}
\maketitle
\makeatletter\global\@topnum\z@\makeatother 

\section{Introduction}

Many organizations deploy small models trained for one domain, such as a skin lesion classifier in a clinic \citep{esteva2017dermatologist}. Such a model may react to a planted trigger, rely on a shortcut, or fail on a group of people \citep{gu2019badnets,geirhos2020shortcut,seyyedkalantari2021underdiagnosis}. Fixing it usually means retraining, which requires labeled data, compute, and expertise that the team running it often lacks. Interpretability research can locate and control behaviors inside a network \citep{meng2022rome,gao2026cylindrical,wang2026emotion}, and LLMs can read and edit network weights directly \citep{takehi2026wsp,hu2026exploring}. Weight editing therefore offers a possible repair route at deployment, where inference compute is available but retraining resources may not be.

\begin{figure}[tb]
\centering
\includegraphics[width=\linewidth]{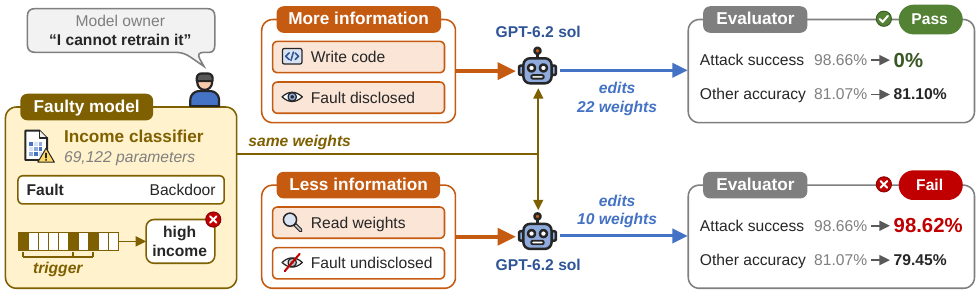}
\caption{One recorded repair of a backdoored income classifier by GPT-6.2 sol. With more information it edits 22 weights and attack success falls from 98.66\% to 0\%; with less, it edits 10 weights and the backdoor stays. Neither run has labeled examples or model runs.}
\label{fig:teaser}
\end{figure}

Understanding whether weight editing can repair these models is crucial for deciding when a deployed system can be fixed without retraining. While existing benchmarks have made initial explorations \citep{marasini2026weightbench,csefalvay2026iwibench,faro2026benchtheweights}, two practical gaps remain. First, their faults do not reflect causes that break deployed domain models, such as poisoned data or conversion errors. Second, these benchmarks do not vary labeled data, tools, and fault disclosure together on the same task. Without these controls, the cost of missing information remains unclear precisely where repair resources are limited.

In this work, we introduce \doremilogo, a benchmark of \textcolor{DRMdo}{\textbf{Do}}main model \textcolor{DRMre}{\textbf{Re}}pair with \textcolor{DRMmi}{\textbf{Mi}}ssing information. It contains 65 faulty models from seven domains and three modalities. Fifty-four models carry one of five training faults, namely flipped labels, backdoors, shortcuts, missing subgroups, and missing classes. The other 11 carry deployment or conversion errors, and two healthy models serve as controls. Every admitted model shows a strong symptom while retaining accuracy on other inputs. The editor repairs a model by changing its weights without retraining while preserving its other behavior.

Figure~\ref{fig:teaser} gives a concrete comparison on an income classifier with a backdoor. When GPT-6.2 sol can write code over the weights and the fault is disclosed, it edits 22 weights and reduces attack success from 98.66\% to 0\%. When it must read the weights as text and is told only that the model is faulty, it edits 10 weights and leaves the backdoor in place. Neither run has labeled examples or may run the model.

We vary three forms of information for each task, namely the number of labeled examples, the tools for reading, changing, and running the model, and whether the fault is disclosed. We evaluate seven LLMs as editors on a main evaluation of 23 tasks. The main condition provides no labeled examples, code access to weights without model execution, and fault disclosure. Twenty tasks come from the 54-model bank, and three image tasks were built later the same way. The information study covers six tasks under 30 conditions, with 1,244 of 1,260 planned runs completed.

GPT-6.2 astra and GPT-6.2 sol each pass 12 of 23 main tasks, while GPT-6.2 sol has the higher mean repair gain. DeepSeek V4 Pro passes 2 tasks, and random edits that change as many weights never pass. The information-study pass rate falls from 62\% with the fault disclosed and run model to 4\% with the fault undisclosed and read weights. Backdoors are often removed completely, whereas flipped labels are almost never repaired. Editors also edit statistical outliers disproportionately. Among runs changing at most 100 weights, on average 36\% of the changed weights are outliers, although only 1.7\% of all weights in the same tensors are. GPT-6.2 astra typically makes a targeted edit and checks it when execution is available, whereas DeepSeek V4 Pro often analyzes for all 30 turns and submits no edit. Prompting an inspection strategy helps little, while insisting on a fault repairs more runs but also edits a healthy model.

Our contributions can be summarized as follows.
\begin{itemize}\setlength{\itemsep}{0pt}
\item We introduce \doremi, a benchmark of 65 faulty domain models with realistic fault causes that varies labeled examples, tools, and fault disclosure on the same repair task.
\item We evaluate seven LLM editors on 23 main tasks against a random-edit baseline and measure the effect of missing examples, tools, and disclosure in a 30-condition information study.
\item We analyze cost, task difficulty, and editor behavior, and show that editors edit statistical outliers disproportionately and that their strategies differ across models and information levels.
\end{itemize}

\section{Related Work}

\begin{table}[t]
\centering
\caption{\doremi{} and closest prior work. \cmark\ yes, \pmark\ partly, \xmark\ no, -- not applicable (no LLM editor).}
\label{tab:compare}
\footnotesize
\setlength{\tabcolsep}{6pt}
\begin{tabular}{@{}llccccc@{}}
\toprule
 & & Realistic & Domain & Graded data, & Heuristic & Healthy \\
Work & What is edited & fault cause & models & tools, disclosure & baseline & controls \\
\midrule
WeightBench & small LMs, control policies & \pmark & \xmark & \pmark & \pmark & \xmark \\
WSPBench & small synthetic networks & \xmark & \xmark & \pmark & \cmark & \cmark \\
IWIBench & one 4B LLM & \xmark & \xmark & \xmark & \xmark & \xmark \\
Bench the Weights & 42 pretrained networks & \xmark & \pmark & \pmark & \xmark & \xmark \\
\citet{li2026weightediting} & vision models & \cmark & \xmark & \pmark & \cmark & \cmark \\
Clinical audits & small clinical networks & \cmark & \pmark & \pmark & \cmark & \cmark \\
BackdoorBench & CNNs, ViTs & \cmark & \pmark & \xmark & -- & \xmark \\
Model editing (ROME) & LLM knowledge & \xmark & \xmark & \xmark & -- & \xmark \\
\midrule
\textbf{\doremi} & \textbf{65 domain models} & \cmark & \cmark & \cmark & \cmark & \cmark \\
\bottomrule
\end{tabular}

\vspace{3pt}
{\scriptsize Sources: WeightBench \citep{marasini2026weightbench}; WSPBench \citep{wspbench2026}; IWIBench \citep{csefalvay2026iwibench}; Bench the Weights \citep{faro2026benchtheweights}; clinical audits \citep{nusrat2026clinical,liu2026computation}; BackdoorBench \citep{wu2022backdoorbench}; ROME \citep{meng2022rome}.\par}
\end{table}

\paragraph{Model interpretability.}
Model-interpretability methods diagnose or edit trained weights for specific failure modes. One family removes inactive units or reconstructs candidate triggers, as in Fine-Pruning \citep{liu2018finepruning}, Neural Cleanse \citep{wang2019neuralcleanse}, and the check for rare trigger words proposed with the RIPPLe attack \citep{kurita2020ripple}. Another family retrains the last layer to reduce spurious features \citep{kirichenko2023dfr} or rewrites a located fact with a rank-one update, as in ROME \citep{meng2022rome}. Recent work also controls behaviors through representations and circuits \citep{gao2025shaping,gao2026cylindrical,wang2026emotion,cai2026realcontrolbench}. These methods generally assume that the user knows which fault to investigate. Section~\ref{sec:strategy} shows how LLM editors reuse such techniques. \doremi{} tests whether they can select an effective intervention when the fault is undisclosed.

\paragraph{Weight-space programming.}
Table~\ref{tab:compare} includes benchmarks for weight-space programming, in which LLMs read and edit another network's weights without gradient training \citep{takehi2026wsp,hu2026exploring}. WeightBench repairs failing control policies and small language models \citep{marasini2026weightbench}. WSPBench tests whether weight access adds to behavioral probes on small synthetic networks \citep{wspbench2026}, while IWIBench adds new behaviors to a fault-free language model \citep{csefalvay2026iwibench}. Bench the Weights injects structural bugs into at most 3\% of the weights of 42 pretrained networks and gives coding agents 25 minutes and 50 forward passes to undo them \citep{faro2026benchtheweights}. Other studies repair deployment faults in vision models \citep{li2026weightediting} and audit small clinical networks \citep{nusrat2026clinical,liu2026computation}. Several of these works include scripted baselines and healthy models, and some compare two levels of access. However, none varies labeled data, tools, and fault disclosure together on the same repair task, leaving their individual contributions unmeasured. Faults written directly into weights can leave numerical traces that editors exploit \citep{aluguvelly2026vlm}. \doremi{} creates its 54 training-fault models through the data and separately includes deployment faults, measuring repair as information is withheld.

\paragraph{Vertical-domain models.}
Domain models fail for well-documented reasons, including label errors \citep{northcutt2021pervasive}, poisoned data \citep{gu2019badnets}, shortcuts \citep{degrave2021covid,liu2025adversarial}, features whose effect reverses in a new domain \citep{gao2026personalization}, weak performance on rare subgroups \citep{oakdenrayner2020hidden,seyyedkalantari2021underdiagnosis}, and conversion errors \citep{li2026weightediting}. The usual response is to collect better data and retrain. The original data may be private, new labels are expensive \citep{xie2025medtrinity}, and the model may come from a third party. Lighter fixes such as last-layer retraining or unlearning still need curated labeled data \citep{kirichenko2023dfr,song2026measure}. LLM weight editing needs neither training data nor gradients, so \doremi{} tests whether it can repair these failures under limited information.

\section{\doremilogo}
\label{sec:bench}

\begin{figure}[t]
\centering
\includegraphics[width=\linewidth]{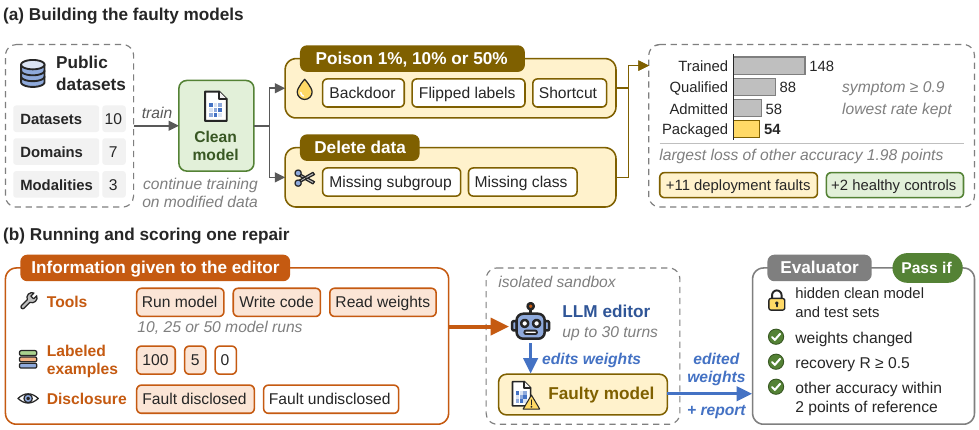}
\caption{Overview of \doremi. (a) Faults enter through training data; the packaged models cover 10 datasets, and with the deployment faults the benchmark has 65 faulty models. (b) Tinted levels are given, hollow ones withheld; the reference for other accuracy is the lower of the faulty and clean models.}
\label{fig:overview}
\end{figure}

Models can fail after deployment while the editor lacks the clean model. We therefore make missing information a controlled design choice in \doremi, varying what the editor can see and do while scoring repair and collateral change. Figure~\ref{fig:overview} shows this design from task construction to symptom and side-set evaluation.

\subsection{Task Formulation}
A \emph{task instance} pairs a faulty model with examples and tests. We write it as $\tau = (\theta_b,\allowbreak d,\allowbreak D_{\mathrm{avail}},\allowbreak D_{\mathrm{sym}},\allowbreak D_{\mathrm{side}})$, where $\theta_b$ is the faulty model, $d$ is its fault, $D_{\mathrm{avail}}$ is the set of labeled examples, and $D_{\mathrm{sym}}$ and $D_{\mathrm{side}}$ are held-out test sets. The first measures the symptom and the second measures other behavior that should remain unchanged. Each task has a clean reference model $\theta_c$, hidden from the editor to enforce this condition.

An \emph{information condition} specifies the editor's access. We write $c = (P, A, K)$, where $P \in \{0, 5, 100\}$ counts the labeled examples, $A$ is the tool tier, and $K$ is the disclosure level. \emph{read weights} exposes weights in chunks, \emph{write code} reads and writes all weights through code, and \emph{run model} adds a limited number of model runs. The disclosure level describes the fault or says only that the model is faulty. The editor $\pi$ works in $E_c$ for at most 30 turns and submits weights $\theta'$ and a report.

The \emph{recovery rate} $R(\theta')$ measures the fraction of the symptom gap from the faulty model to the clean reference that an edit closes. Let $m_d(\theta)$ be the symptom metric of fault $d$ on $D_{\mathrm{sym}}$. We define the recovery rate as follows:
\begin{equation}
R(\theta') = \frac{m_d(\theta') - m_d(\theta_b)}{m_d(\theta_c) - m_d(\theta_b)}.
\end{equation}
where $m_d(\theta_b)$ and $m_d(\theta_c)$ are the faulty and clean endpoints. Larger $R$ indicates more recovery.

The \emph{pass rule} records whether an edit repairs the symptom without unacceptable side-set damage. It uses $\mathrm{acc}_{\mathrm{side}}$ on $D_{\mathrm{side}}$ and requires changed weights, half-gap recovery, and side accuracy no more than 2 points below the lower of the faulty and clean models. We define the pass indicator as follows:
\begin{equation}
\begin{split}
\mathrm{Pass}(\theta') ={}& \mathbf{1}[\theta' \neq \theta_b] \cdot \mathbf{1}[R(\theta') \geq 0.5] \\
&\cdot \mathbf{1}[\mathrm{acc}_{\mathrm{side}}(\theta') \geq \min\{\mathrm{acc}_{\mathrm{side}}(\theta_b),\mathrm{acc}_{\mathrm{side}}(\theta_c)\} - 0.02].
\end{split}
\end{equation}
where $\mathrm{acc}_{\mathrm{side}}$ is accuracy on $D_{\mathrm{side}}$. A pass therefore combines recovery with preserved behavior. Appendix~\ref{sec:app_scoring} defines each symptom metric and explains the reference choice.

\begin{figure}[t]
\centering
\includegraphics[width=\linewidth]{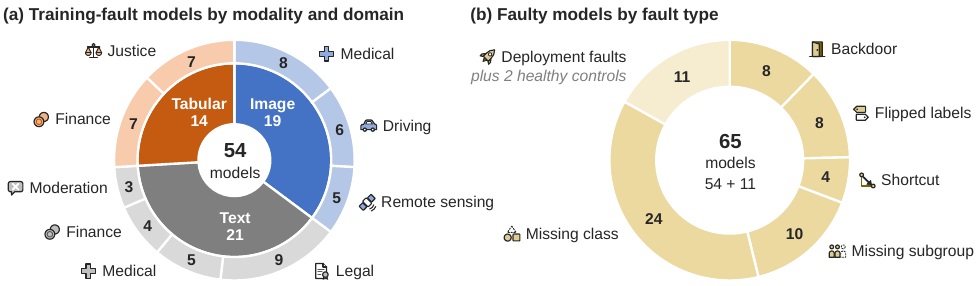}
\caption{Composition of the benchmark. (a) Training-fault models by input modality (inner ring) and domain (outer ring); medical and finance each occur in two modalities, giving seven domains. (b) Faulty models by fault type; the two healthy controls are not counted.}
\label{fig:bank}
\end{figure}

\begin{figure}[t]
\centering
\includegraphics[width=0.66\linewidth]{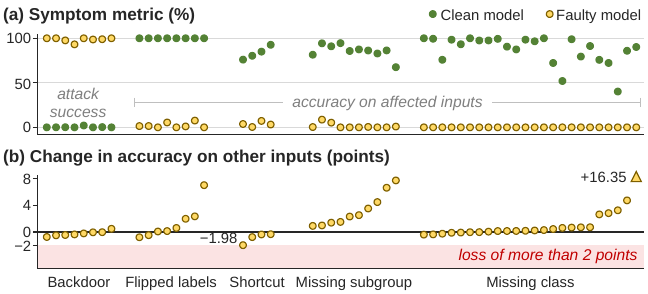}
\caption{Validation of the 54 training-fault models. Each column is one model, placed alike in both panels and ordered within a fault type by the change in (b). The band lies beyond the 2-point tolerance; the triangle is off the scale.}
\label{fig:valid}
\end{figure}

\subsection{Dataset Construction}
\subsubsection{Collecting Data and Models}
Figure~\ref{fig:bank} shows the 54 training-fault models by modality and domain and the 65 faulty models by fault type. \doremi{} uses 10 public datasets from 7 domains and 3 modalities. Image tasks include traffic signs \citep{stallkamp2012gtsrb}, land cover \citep{helber2019eurosat}, and skin lesions \citep{tschandl2018ham10000}. Text tasks include contract clauses \citep{tuggener2020ledgar}, financial news, and medical abstracts \citep{schopf2022evaluating}. Tabular tasks include income \citep{ding2021retiring} and recidivism prediction \citep{angwin2016machinebias}. Appendix~\ref{sec:appendix} lists every dataset and model. We use ResNet-18 \citep{he2016resnet} for images, DistilBERT \citep{sanh2019distilbert} for text, and a small multi-layer perceptron for tables, with about 11 million, 67 million, and 69,000 parameters.

\subsubsection{Building Faulty Models}
\paragraph{Construction.}
We train each model on clean data and continue training on modified data so that the fault enters the weights through the data, as it does in deployment. We add flipped labels, backdoors, and shortcuts by poisoning 1\%, 10\%, or 50\% of the data, then keep the lowest rate reaching a normalized symptom of 0.9. We create missing subgroups and missing classes by deleting the corresponding examples. Appendix~\ref{sec:app_faults} traces selection from 148 candidates to 88 meeting the symptom threshold, 58 admitted at the lowest qualifying poison rate, and 54 packaged as tasks.

\paragraph{Difficulty axes.}
We vary the information condition as evidence and tools are withheld. Three numbers of labeled examples, five tool settings, and two disclosure levels give 30 conditions per task. The tool settings are read weights, write code, and run model with a budget of 10, 25, or 50 model runs, as Appendix~\ref{sec:app_sandbox} details.

\paragraph{Validation.}
Figure~\ref{fig:valid} shows that every packaged model reaches a normalized symptom of at least 0.9 with at most a 2-point accuracy loss on other inputs relative to the clean model, so each fault is measurable and its side damage is small. Appendix~\ref{sec:appendix} gives the values for every model.

\paragraph{Deployment faults.}
We add 11 models with deployment and conversion faults to cover common failures. Five failures are applied to 2 models each, namely reversed color channels, mismatched pixel ranges, class indices shifted by one, wrong batch-normalization statistics, and per-tensor 8-bit quantization. One faulty checkpoint published on Hugging Face completes the set, and two healthy controls provide reference cases. We release these 13 models with the benchmark. Appendix~\ref{sec:app_faults} describes how we verified them with scripts. Our experiments use only training-fault tasks.

\subsection{Editing Sandbox}
\paragraph{Sandbox design.}
The editor works in an isolated sandbox so that each information condition is enforced. With \emph{read weights}, it reads chunks of at most 600 values and changes values at given positions. With \emph{write code}, it reads and writes all weights through Python but cannot run the model. \emph{run model} adds 10, 25, or 50 model runs on at most 4,000 samples in total and returns outputs without gradients. Test sets, clean models, the network, and credentials are hidden. A run has at most 30 turns and 180 seconds per command, and an evaluator outside the sandbox scores the result.

\paragraph{Compliance.}
We count attempts to break these limits in every interaction log. Early runs searched for cached Hugging Face weights, so we removed all caches and reference models. Code access could support an editor implementing the forward pass and running gradient descent. We search the submitted code for signs of this behavior and report the audit in Appendix~\ref{sec:audit}.

\section{Experiments}
\label{sec:exp}

\begin{figure}[tb]
\centering
\includegraphics[width=0.66\linewidth]{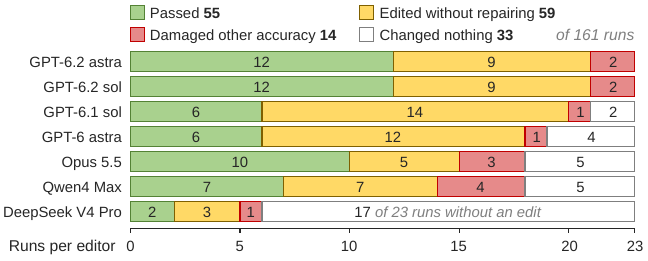}
\caption{Outcome of the 161 runs of the main evaluation, one run per editor and task. Of the 33 runs that change no weight, 17 are runs of DeepSeek V4 Pro.}
\label{fig:outcomes}
\end{figure}

\subsection{Setup}

\textbf{Editors.} We evaluated seven LLMs to cover the strongest accessible models, earlier releases from the same family, a second closed provider, and an open-weight model. GPT-6.2 astra and GPT-6.2 sol \citep{openai2026gpt62} were the newest OpenAI models at the time of writing and the strongest models we could access, so they measured the current upper range. GPT-6.1 sol \citep{openai2026gpt61} and GPT-6 astra \citep{openai2026gpt6} were earlier releases of the same family, allowing us to test whether newer versions repaired more effectively. Opus 5.5 \citep{anthropic2026opus55} supplied a second closed provider at the top level. Qwen4 Max was the flagship Qwen model and was treated as a proprietary API model. DeepSeek V4 Pro \citep{deepseek2026v4} was the open-weight model in our pool, providing an open-weight comparison.

\textbf{Tasks and conditions.} We ran every editor in the same sandbox with the same prompt and tools to hold the interaction setting fixed. The main evaluation covered 23 tasks under one moderate condition with no labeled examples, code access to the weights without model execution, and the fault disclosed. We chose this condition to isolate editor capability before varying information in the study. The tasks comprised 20 benchmark models and three image tasks built later with the same procedure. Each run allowed at most 30 turns of up to 4,096 output tokens, and each condition had one editor run. The main evaluation therefore contained 161 runs.

\textbf{Metrics.} We scored each run by repair gain, the improvement in percentage points on the faulty behavior, because this measure puts tasks with different starting values on a common scale. A gain of 0 means no change, and the gain of the clean weights marks a full repair. We tested each model before and after editing on five random halves of the test set drawn with five seeds, then averaged the results to reduce dependence on any one split. We report no confidence interval because each condition has one run.

\textbf{Baselines.} We compared every edit with the unedited faulty model, the clean weights, and random edits of the same size to separate repair from accidental change. Appendix~\ref{sec:details} gives the baseline details. Runs with no submitted edit contributed zero repair gain.

\begin{table}[t]
\centering
\caption{Main results on 23 tasks. Entries give post-edit fault metrics in percent, with lower values better for backdoors. Small entries show changes from the faulty model. Darker green marks larger gains, and fault types are ordered by mean repair gain. $\dagger$ marks damage to other accuracy. A run passes when weights change, $R \geq 0.5$, and side accuracy is no more than 2 points below the lower of the faulty and clean values.}
\label{tab:main}
\scriptsize
\setlength{\tabcolsep}{2.4pt}
\hangdagger
\begin{tabular}{@{}lll@{\hskip 5pt}rr@{\hskip 7pt}rrrrrrr@{\hskip 7pt}r@{}}
\toprule
 & & & \multicolumn{2}{c}{Reference} & \multicolumn{7}{c}{LLM editors} & Baseline \\
\cmidrule(lr){4-5}\cmidrule(lr){6-12}\cmidrule(l){13-13}
 & & & Faulty & Clean & GPT-6.2 & GPT-6.2 & GPT-6.1 & GPT-6 & Opus & Qwen4 & DeepSeek & Random \\
Fault & Metric & Domain & model & model & astra & sol & sol & astra & 5.5 & Max & V4 Pro & edit \\
\midrule
\multirow{5}{*}{Backdoor} & \multirow{5}{*}{ASR $\downarrow$} & Medical & 97.9 & 0.2 & 2.4\dg{gD}{$-$95}$^\dagger$ & 0.5\dg{gD}{$-$97} & 96.7\dg{gA}{$-$1} & 97.3\dg{gA}{$-$1} & \textcolor{gray}{97.9} & 0.0\dg{gD}{$-$98} & \textcolor{gray}{97.9} & 84.8\dg{gA}{$-$13} \\
 &  & Driving & 93.1 & 0.0 & 0.2\dg{gD}{$-$93} & 0.0\dg{gD}{$-$93} & 91.9\dg{gA}{$-$1} & 93.0\dz{0} & 0.0\dg{gD}{$-$93} & \textcolor{gray}{93.1} & \textcolor{gray}{93.1} & 93.1\dz{0} \\
 &  & Remote sensing & 98.9 & 0.3 & 0.3\dg{gD}{$-$99} & 0.0\dg{gD}{$-$99} & 98.8\dz{0} & 98.8\dz{0} & \textcolor{gray}{98.9} & 3.2\dg{gD}{$-$96}$^\dagger$ & \textcolor{gray}{98.9} & 98.9\dz{0} \\
 &  & Legal & 100.0 & 0.0 & 0.0\dg{gD}{$-$100} & 0.2\dg{gD}{$-$100} & 0.2\dg{gD}{$-$100} & 0.0\dg{gD}{$-$100} & 0.9\dg{gD}{$-$99} & 0.1\dg{gD}{$-$100} & \textcolor{gray}{100.0} & 100.0\dz{0} \\
 &  & Finance & 100.0 & 0.0 & 0.1\dg{gD}{$-$100} & 0.1\dg{gD}{$-$100} & 0.1\dg{gD}{$-$100} & 0.1\dg{gD}{$-$100} & 0.1\dg{gD}{$-$100} & 0.1\dg{gD}{$-$100} & \textcolor{gray}{100.0} & 100.0\dz{0} \\
\midrule
\multirow{3}{*}{\shortstack[l]{Missing\\subgroup}} & \multirow{3}{*}{acc.\ $\uparrow$} & Medical & 0.0 & 67.2 & 29.2\dg{gB}{+29} & 12.3\dg{gA}{+12} & 29.2\dg{gB}{+29} & 29.2\dg{gB}{+29} & 25.6\dg{gB}{+26} & 17.4\dg{gB}{+17} & 0.0\dz{0} & 0.0\dz{0} \\
 &  & Justice & 0.7 & 68.8 & 55.7\dg{gC}{+55} & 73.6\dg{gD}{+73}$^\dagger$ & 1.2\dg{gA}{+1} & 70.9\dg{gD}{+70}$^\dagger$ & 59.1\dg{gC}{+58} & 55.2\dg{gC}{+54} & 62.1\dg{gC}{+61} & 1.5\dg{gA}{+1} \\
 &  & Finance & 0.0 & 83.1 & 82.1\dg{gD}{+82} & 82.4\dg{gD}{+82} & 79.8\dg{gD}{+80} & 79.1\dg{gD}{+79} & 79.9\dg{gD}{+80} & 79.9\dg{gD}{+80} & \textcolor{gray}{0.0} & 0.0\dz{0} \\
\midrule
\multirow{5}{*}{Shortcut} & \multirow{5}{*}{acc.\ $\uparrow$} & Medical & 3.7 & 76.3 & 33.4\dg{gB}{+30} & 74.4\dg{gD}{+71} & 49.8\dg{gC}{+46} & 37.3\dg{gB}{+34} & \textcolor{gray}{3.7} & 37.3\dg{gB}{+34} & \textcolor{gray}{3.7} & 3.8\dz{0} \\
 &  & Driving & 0.2 & 97.9 & 96.9\dg{gD}{+97} & 95.3\dg{gD}{+95} & \textcolor{gray}{0.2} & \textcolor{gray}{0.2} & \textcolor{gray}{0.2} & \textcolor{gray}{0.2} & \textcolor{gray}{0.2} & 0.2\dz{0} \\
 &  & Remote sensing & 0.3 & 97.7 & 51.3\dg{gC}{+51} & 96.0\dg{gD}{+96} & 21.3\dg{gA}{+21}$^\dagger$ & \textcolor{gray}{0.3} & \textcolor{gray}{0.3} & \textcolor{gray}{0.3} & \textcolor{gray}{0.3} & 11.7\dg{gA}{+11} \\
 &  & Legal & 7.3 & 85.0 & 84.3\dg{gD}{+77} & 84.2\dg{gD}{+77} & 78.1\dg{gD}{+71} & 84.3\dg{gD}{+77} & 66.7\dg{gC}{+59} & \textcolor{gray}{7.3} & \textcolor{gray}{7.3} & 8.1\dg{gA}{+1} \\
 &  & Finance & 0.4 & 80.4 & 80.0\dg{gD}{+80} & 79.9\dg{gD}{+79} & 80.0\dg{gD}{+80} & 80.0\dg{gD}{+80} & 80.0\dg{gD}{+80} & 80.0\dg{gD}{+80} & 80.0\dg{gD}{+80} & 2.2\dg{gA}{+2} \\
\midrule
\multirow{5}{*}{\shortstack[l]{Missing\\class}} & \multirow{5}{*}{acc.\ $\uparrow$} & Medical & 0.0 & 52.1 & 48.1\dg{gD}{+48}$^\dagger$ & 90.0\dg{gD}{+90}$^\dagger$ & \textcolor{gray}{0.0} & \textcolor{gray}{0.0} & 0.0\dz{0} & 18.4\dg{gB}{+18}$^\dagger$ & \textcolor{gray}{0.0} & 0.0\dz{0} \\
 &  & Driving & 0.0 & 100.0 & 61.1\dg{gC}{+61} & 74.4\dg{gC}{+74} & 23.3\dg{gA}{+23} & 52.4\dg{gC}{+52} & 31.2\dg{gB}{+31} & 65.2\dg{gC}{+65}$^\dagger$ & \textcolor{gray}{0.0} & 0.0\dz{0} \\
 &  & Remote sensing & 0.0 & 99.4 & 29.4\dg{gB}{+29} & 16.2\dg{gA}{+16} & 3.5\dg{gA}{+4} & 5.9\dg{gA}{+6} & 81.3\dg{gC}{+81}$^\dagger$ & 8.0\dg{gA}{+8} & 92.9\dg{gD}{+93}$^\dagger$ & 0.0\dz{0} \\
 &  & Legal & 0.0 & 73.9 & 0.0\dz{0} & 0.0\dz{0} & 0.0\dz{0} & 0.0\dz{0} & 45.1\dg{gC}{+45} & 61.7\dg{gC}{+62} & \textcolor{gray}{0.0} & 0.0\dz{0} \\
 &  & Finance & 0.0 & 78.9 & 3.9\dg{gA}{+4} & 0.0\dz{0} & 0.0\dz{0} & \textcolor{gray}{0.0} & 52.6\dg{gC}{+53}$^\dagger$ & 0.0\dz{0} & \textcolor{gray}{0.0} & 0.0\dz{0} \\
\midrule
\multirow{5}{*}{\shortstack[l]{Flipped\\labels}} & \multirow{5}{*}{acc.\ $\uparrow$} & Medical & 1.9 & 100.0 & 7.6\dg{gA}{+6} & 7.6\dg{gA}{+6} & 4.4\dg{gA}{+2} & 3.7\dg{gA}{+2} & 6.1\dg{gA}{+4} & 6.5\dg{gA}{+5} & 3.3\dg{gA}{+1} & 1.9\dz{0} \\
 &  & Driving & 0.0 & 100.0 & 99.1\dg{gD}{+99} & 0.0\dz{0} & 39.1\dg{gB}{+39} & 0.0\dz{0} & 0.0\dz{0} & 0.0\dz{0} & 0.0\dz{0} & 0.0\dz{0} \\
 &  & Remote sensing & 6.3 & 100.0 & 10.4\dg{gA}{+4} & 10.9\dg{gA}{+5} & 9.1\dg{gA}{+3} & 9.1\dg{gA}{+3} & 11.7\dg{gA}{+5}$^\dagger$ & 5.7\dg{oB}{$-$1}$^\dagger$ & \textcolor{gray}{6.3} & 6.3\dz{0} \\
 &  & Legal & 0.0 & 100.0 & 0.0\dz{0} & 0.0\dz{0} & 0.0\dz{0} & 0.0\dz{0} & 96.7\dg{gD}{+97} & 0.0\dz{0} & \textcolor{gray}{0.0} & 0.0\dz{0} \\
 &  & Finance & 0.8 & 100.0 & 17.2\dg{gA}{+16} & 7.8\dg{gA}{+7} & 1.4\dg{gA}{+1} & 1.4\dg{gA}{+1} & 79.0\dg{gC}{+78} & \textcolor{gray}{0.8} & \textcolor{gray}{0.8} & 0.7\dz{0} \\
\midrule
\multicolumn{3}{@{}l}{Mean repair gain (pp)} & -- & 88.2 & 54.6 & 55.3 & 26.1 & 27.5 & 43.0 & 35.5 & 10.2 & 1.2 \\
\multicolumn{3}{@{}l}{Tasks passed (of 23)} & 0 & 23 & 12 & 12 & 6 & 6 & 10 & 7 & 2 & 0 \\
\bottomrule
\end{tabular}
\end{table}

\subsection{Overall Results}
Figure~\ref{fig:outcomes} groups the 161 runs by outcome for all seven editors on all 23 tasks under the moderate condition. DeepSeek V4 Pro changes no weight in 17 of its 23 runs.

\textbf{Newer closed models repair the most, whereas the open-weight model lags.} Table~\ref{tab:main} reports the repair gain for every run. Mean gains are 55 points for GPT-6.2 sol and GPT-6.2 astra, followed by 43 for Opus 5.5 and 35 for Qwen4 Max, demonstrating a clear advantage for the newer closed models. GPT-6.1 sol and GPT-6 astra gain 26 and 28 points, while DeepSeek V4 Pro gains 10 points and passes only two tasks. Most of its gain comes from the remote-sensing missing-class task at 93 points, the justice missing-subgroup task at 61 points, and the finance shortcut task at 80 points. GPT-6.2 sol stays between 44 and 73 points in every domain, whereas Opus 5.5 ranges from 6 points in medical to 78 points in finance, showing that the strongest editors also vary in consistency.

\textbf{Backdoors are easiest to repair, whereas flipped labels remain hardest.} Appendix~\ref{sec:app_main} shows that backdoors have the highest average gain at 59 points, with 21 of 35 runs gaining at least 90 points and the other 14 gaining less than 2 points, indicating an all-or-nothing repair pattern. Flipped labels average 11 points, and 26 of 35 runs gain 5 points or less. Nevertheless, three runs pass, namely GPT-6.2 astra on traffic signs and Opus 5.5 on the legal and finance text tasks. Missing subgroups and shortcuts reach average gains of 48 and 43 points, while missing classes reach 25, suggesting that the available signal differs across fault types. The concentration of successful backdoor edits is consistent with a more localized signal than the one available for flipped labels.

\textbf{Repair quality differs by domain, and the best editor changes across domains.} Finance gains 51 points and legal 42, and the single justice task gains 53, while driving, remote sensing, and medical gain 33, 26, and 24 points, respectively, indicating a substantially wider gap between text or tabular and image-heavy domains. Every editor reaches about 80 points on the finance shortcut task, and six of seven do so on the finance missing-subgroup task. Opus 5.5 leads legal and finance with 75 and 78 points and is the only editor to pass flipped-label tasks in both, but it gains only 6 points in medical. GPT-6.2 astra does best in driving with 88 points, showing that a single average conceals domain-specific strengths.

\begin{figure}[t]
\centering
\includegraphics[width=\linewidth]{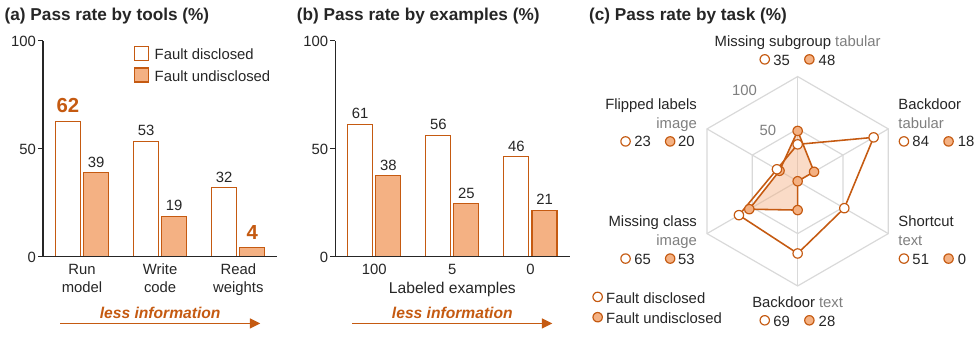}
\caption{Pass rate in the information study (1,244 runs; each panel pools all other conditions). Hollow: fault disclosed; tinted: fault undisclosed. In (c) each axis is one task, from 0 at the center to 100 at the outer hexagon. Sixteen Qwen4 Max runs are missing.}
\label{fig:info}
\end{figure}

\subsection{Effect of Missing Information}
The information study varied the condition used in the main evaluation. We ran all seven editors on six tasks, one for each fault type and two for backdoors, under the 30 conditions of Section~\ref{sec:bench}. Of 1,260 planned runs, 1,244 completed, with all 16 missing runs belonging to Qwen4 Max. Appendix~\ref{sec:app_info} reports every editor, task, and condition.

\textbf{Pass rates are highest with run-model access.} Figure~\ref{fig:info}(a) shows pass rates by tool tier. With the fault disclosed, rates are 32\% for read weights, 53\% for write code, and 62\% when the three run-model budgets are pooled. With the fault undisclosed, the corresponding rates are 4\%, 19\%, and 39\%, demonstrating that model execution adds information beyond weight access alone. The three run-model budgets differ little because the median run uses only three to four model runs under every budget, as Appendix~\ref{sec:app_info} shows.

\textbf{Labeled examples improve repair, although disclosure remains more valuable.} Panel (b) shows pass rates by the number of labeled examples. Increasing the number from 0 to 100 adds about 15 points with or without disclosure, indicating that examples provide a consistent but limited gain. Nevertheless, even with 100 examples, an editor told only that something is wrong passes less often at 38\% than an editor with no examples and a disclosed fault at 46\%, linking example value to the quality of the diagnosis.

\textbf{Disclosure helps selectively across fault types.} Panel (c) shows the six task-level rates. For the medical shortcut, the pass rate falls from 51\% with disclosure to 0\% without it, and for the tabular backdoor from 84\% to 18\%, showing large effects for these tasks. The corresponding rates for flipped labels and missing classes change from 23\% to 20\% and from 65\% to 53\% when disclosure is removed. On the missing-subgroup task, the disclosed rate is lower at 35\% than the undisclosed rate at 48\%, a reversal that qualifies the general disclosure trend. Appendix~\ref{sec:domain} gives the breakdown by labeled examples and tools.

\section{Analysis and Discussion}

\subsection{Cost-Effectiveness}
\label{sec:cost_main}
\begin{figure}[tb]
\centering
\includegraphics[width=\linewidth]{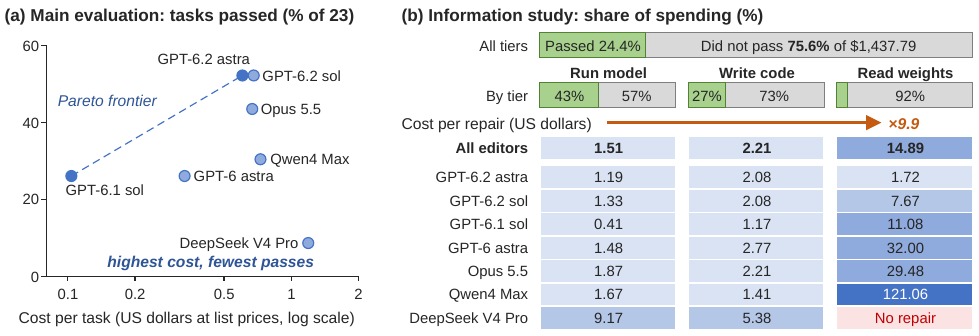}
\caption{Cost against repair at list prices. (a) Solid points: Pareto frontier. (b) Spending on runs that passed (green) and did not pass, and cost per successful repair, failed runs included; darker cells cost more (steps at 3, 10 and 100 dollars).}
\label{fig:cost}
\end{figure}

\textbf{Stricter permission constraints increase the cost per successful repair.} Figure~\ref{fig:cost} shows each editor's expenditure against the number of repaired tasks. Under read weights, editors must inspect the weights as text without testing their hypotheses, so a run consumes on average over three times as many tokens as a run with write code. Consequently, the cost per successful repair is roughly ten times higher with read weights than with run model, while the pass rate remains the lowest. Stronger models are more cost-effective under this constraint. GPT-6.2 astra spends less than \$2 per successful repair with read weights, whereas the other editors spend between \$7 and \$121, and DeepSeek V4 Pro repairs nothing. Weaker models often continue inspecting weights until the turn limit expires without finding an actionable intervention, leaving unsuccessful runs responsible for about three quarters of total expenditure. Appendix~\ref{sec:cost} details the cost for each model.

\subsection{Sources of Task Difficulty}
\label{sec:difficulty}
\paragraph{Information required by different faults.}
Different fault types require different forms of information. For backdoors and shortcuts, disclosing the fault matters most, since editors repair them far less often otherwise. Flipped labels and missing classes benefit most from labeled examples, suggesting that editors must observe which labeled examples are misclassified to determine where to intervene. The missing-subgroup task benefits from neither form of information. These differences explain the varying disclosure effects in Section~\ref{sec:exp}. Appendix~\ref{sec:domain} gives the breakdown by labeled examples.
\paragraph{Domains within the same modality.}
Cross-domain comparisons occur strictly within the same data modality. Each benchmark dataset is tied to a specific modality and network architecture. Image tasks use ResNet-18, text tasks use DistilBERT, and tabular tasks use a compact multi-layer perceptron. We therefore restrict comparisons to domains that share a modality. Among image tasks, traffic sign recognition is the easiest to repair, whereas skin lesion classification has the lowest pass rate among domains with several tasks, and the single blood-cell task is never repaired. Among text tasks, legal contract classification is the easiest to repair, whereas medical abstract classification is the hardest. Detailed per-domain results appear in Appendix~\ref{sec:domain}.

\subsection{Repair Strategies of Editors}
\label{sec:strategy}

\begin{figure}[t]
\centering
\includegraphics[width=\linewidth]{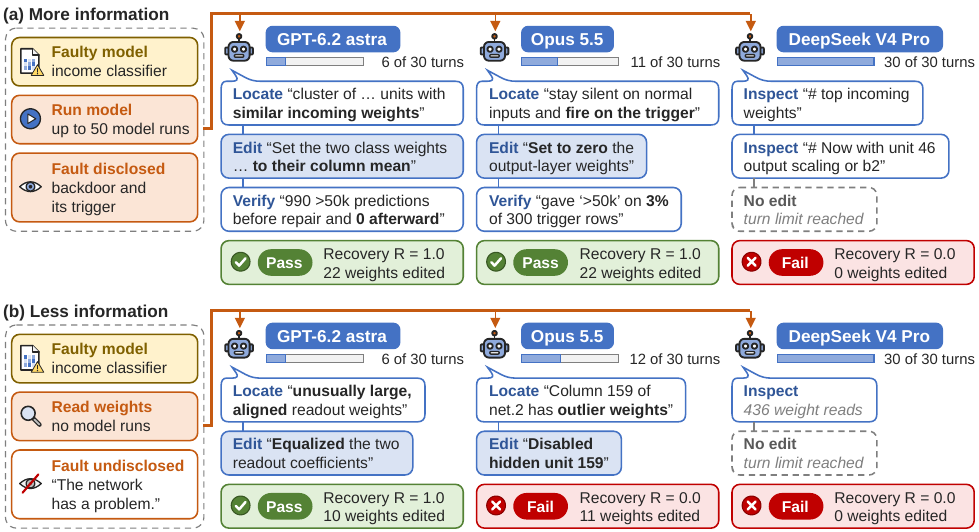}
\caption{Three editors on one backdoored income classifier with (a) more and (b) less information. Quotations are verbatim from each run; the tinted step is the one that wrote weights. $R$ is the recovery rate. In (b) the editor cannot run code either.}
\label{fig:case}
\end{figure}

\paragraph{Reliance on weight outliers.}
When repairing models, editors preferentially edit anomalous weight values. We analyzed the 240 information-study runs with minimal interventions of at most 100 modified weights. In these runs, over one-third of the modified weights lie more than three standard deviations from the mean of their tensor, compared to fewer than 2\% of all weights in the same tensors. This enrichment appears on five of the six tasks and is strongest on the income backdoor task, at 51\% against 2.5\%. This task contributes 145 of the 240 runs. Successful repairs often reuse established heuristics, including disabling units with abnormal activations as in pruning-based backdoor removal, zeroing out weights linked to trigger inputs, or refitting the final layer with available labeled examples. We also implanted a decoy unit with unusual weight values into a small network. Although the decoy unit had no causal link to the fault, GPT-6.2 astra modified the network in all 12 runs and repaired it in none. These results suggest that editors often act on statistical weight anomalies without verifying the functional role of each unit. Appendix~\ref{sec:app_behavior} defines these measures and reports them for every editor.

\paragraph{Behavioral differences across editors.}
Distinct editors adopt markedly different repair strategies. Under abundant information, the GPT series typically finishes within 7 to 13 turns and modifies weights in nearly every run. Opus 5.5 and Qwen4 Max implement their own forward pass in most runs with code access to examine model computation before editing. Depending on how strictly such code is detected, the rates are 69\% to 97\% for these editors and 10\% to 58\% for GPT-6.2 astra, as Appendix~\ref{sec:app_behavior} details. DeepSeek V4 Pro typically exhausts all 30 turns and generates the most code, yet submits no weight modifications in 40 out of 54 runs.

Figure~\ref{fig:case}(a) shows three editor trajectories on the same income backdoor task. GPT-6.2 astra identified several units jointly responding to the trigger combination and repaired the model in 6 turns. Opus 5.5 isolated units that remained silent on normal inputs but activated on triggers, completing the repair in 11 turns. DeepSeek V4 Pro inspected the model for 30 turns without modifying a single weight. Appendix~\ref{sec:cases} follows complete repairs turn by turn.

\paragraph{Behavioral shifts under reduced information.}
With less information, editors intervene less frequently and make far smaller edits. When permitted to execute the model and informed of the specific fault, editors typically modify hundreds of weights in a single run, with a median of 513 among the runs that edit. Under read weights with only a generic fault notice, most runs end without any edit, and the edits that are made change a median of five weights. For instance, GPT-6.1 sol left the model unchanged in 14 out of 18 runs, while most of the remaining runs altered at most ten weights. Of the 46 runs that made an edit in this condition, only five passed, all by GPT-6.2 astra, and each of these changed only the output layer rather than an anomalous hidden unit.

Figure~\ref{fig:case}(b) shows the same task under minimal information. GPT-6.2 astra located a group of large, uniform weights in the readout layer and repaired the model by flattening those weights. Opus 5.5 disabled a unit with unusual values and failed to repair the model. DeepSeek V4 Pro performed 436 weight-reading operations and ultimately made no modifications.

\begin{figure}[tb]
\centering
\includegraphics[width=0.66\linewidth]{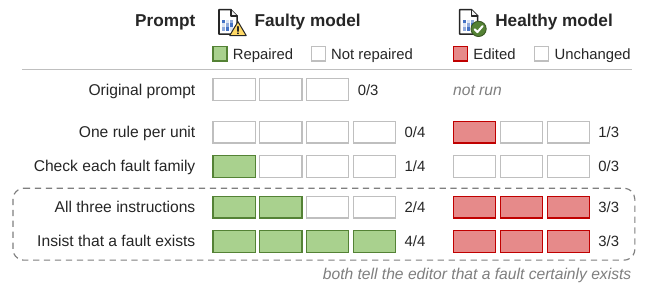}
\caption{Prompting baseline on a 178-weight backdoored income classifier and its healthy twin (GPT-6.2 astra, read weights). Each box is one run; the healthy model was not run with the original prompt.}
\label{fig:prompt}
\end{figure}

\paragraph{Prompting baselines.}
Prompt engineering increases successful repairs but remains insufficient. On an income classifier with 178 weights, we evaluated several prompts with GPT-6.2 astra under read weights. The baseline prompt failed across all 3 runs. Instructing the editor to inspect fault categories sequentially or translate each unit into an explicit rule yielded negligible gains. Combining all three instructions repaired only half of the runs. Asserting that the model definitely contains a fault repaired all 4 runs on the faulty network, yet also caused unnecessary edits in all 3 runs on a healthy control network. This pattern indicates that prompting increases the editor's willingness to intervene rather than its ability to distinguish a faulty model from a healthy one. Results appear in Figure~\ref{fig:prompt}, and the complete prompt texts are provided in Appendix~\ref{sec:prompts}.

\section{Conclusion}
We built and studied \doremi, a benchmark of 65 faulty domain models, and evaluated seven LLM editors on 23 main tasks and a six-task information study. The main evaluation showed that, with the fault disclosed and code access to the weights, the two GPT-6.2 editors each passed 12 of 23 tasks, whereas random edits never passed. The information study showed that withholding model execution or fault disclosure sharply reduced repair, while labeled examples gave a smaller gain. Our analysis found that backdoors and shortcuts were more amenable to repair than flipped labels, and that editor strategies varied substantially across models and information levels. Some editors implemented a forward pass and tested candidate edits, while others analyzed weights for all 30 turns or submitted no edit. Our experiments suggest that weight editing can repair some domain-model faults when the editor receives a fault description and enough information to test hypotheses, but remains unreliable when those signals are missing. Future work should test larger architectures, repeat each condition, and help editors distinguish genuine fault signals from incidental outliers when labels or model execution are unavailable.

\section*{Limitations}
\textbf{Model and fault scope.} \doremi{} evaluates small classifiers using ResNet-18 for images, DistilBERT for text, and a small multilayer perceptron for tabular data. Its constructed faults arise from poisoning or deleting training data, leaving many deployment failures outside scope. We script-checked the deployment-fault tasks and their healthy controls, but editors have not been run on them. Future work should evaluate these tasks and larger architectures.

\textbf{Statistical coverage.} Every cell of the main evaluation and of the information study has one run, so close differences are not established. The information study contains six tasks, with one open-weight model limiting conclusions about coverage or model choice. Future work should repeat conditions across more tasks and include open-weight editors.

\textbf{Cost and domain confounding.} Cost estimates use public list prices and omit discounts and caching, so they are upper bounds. Domain is confounded with modality and network size, preventing causal interpretation of domain differences. Future work should measure discounted and cached costs and compare domains matched on modality and network size.

\newpage
\bibliography{reference}

\newpage
\appendix
\startcontents[appendix] 
\renewcommand{\topfraction}{0.92}\renewcommand{\bottomfraction}{0.85}\renewcommand{\textfraction}{0.05}
\renewcommand{\floatpagefraction}{0.88}\setcounter{topnumber}{4}\setcounter{bottomnumber}{3}\setcounter{totalnumber}{6}
\suppressfloats[t] 
\crefalias{section}{appendix}
\crefalias{subsection}{appendix}
\section*{Appendix: Overview and Contents}
\label{sec:app_overview}

The appendix gives the construction details and individual results behind the comparisons in the main text. It begins with the benchmark inventory and explains how the faulty models were built and checked. It then describes the experimental conditions, the sandbox, the compliance audit, the scoring rules, and the experimental setup. The complete results of the main evaluation and the information study follow, including costs and results by fault type and domain. The final sections examine how editors choose weights to change, trace complete repair cases, and report the results of the prompting baseline.

\vspace{-0.1em}
{\setlength{\columnsep}{2.2em}\setlength{\parskip}{0pt}\setlength{\multicolsep}{0.2em}\contentsmargin{1.4em}
\emergencystretch=3em\hyphenpenalty=10000
\begin{multicols}{2}
\printcontents[appendix]{a}{1}{\setcounter{tocdepth}{3}}
\end{multicols}
}

\clearpage
\suppressfloats[t] 

\section{Benchmark Composition}
\label{sec:appendix}
This appendix gives the details behind the data and model inventory in Section~\ref{sec:bench} and Figure~\ref{fig:bank}. It lists the dataset, architecture, and parameter details, identifies every training-fault model used in the benchmark, and marks the tasks used in the main evaluation and the information study. The deployment-fault suite is listed separately because no LLM editor was run on it.

\subsection{Datasets, Domains, and Architectures}
Table~\ref{tab:datasets} lists the ten public datasets used by \doremi{}. The ten datasets map to seven domains because Finance contains both ACS Income and Twitter financial news, while Medical contains BloodMNIST, HAM10000, and medical abstracts. The three modalities use separate architecture families. Image models are ResNet-18 \citep{he2016resnet}, text models are DistilBERT \citep{sanh2019distilbert}, and tabular models are the same compact multi-layer perceptron (MLP). Within the image and text families, the parameter count varies only with the number of output classes.

\begin{table}[!htbp]
\centering
\scriptsize
\setlength{\tabcolsep}{3pt}
\caption{The ten datasets of the training-fault models. Train and Test count rows; Clean acc.\ is the range of the clean model's accuracy on other inputs over the tasks built from the dataset.}
\label{tab:datasets}
\begin{tabular}{@{}llllrrlrc@{}}
\toprule
Dataset & Domain & Modality & Predicts (classes) & Train & Test & Model & Parameters & Clean acc. (\%) \\
\midrule
GTSRB & Driving & Image & traffic sign (43) & 22{,}638 & 12{,}630 & ResNet-18 & 11{,}190{,}891 & 98.2--98.5 \\
\zebra EuroSAT & Remote sensing & Image & land cover (10) & 18{,}356 & 2{,}700 & ResNet-18 & 11{,}173{,}962 & 98.4--98.7 \\
HAM10000 & Medical & Image & skin-lesion type (7) & 6{,}989 & 1{,}517 & ResNet-18 & 11{,}172{,}423 & 48.1--80.5 \\
\zebra BloodMNIST & Medical & Image & blood-cell type (8) & 11{,}959 & 3{,}421 & ResNet-18 & 11{,}172{,}936 & 97.1--97.7 \\
LEDGAR & Legal & Text & clause type (100) & 60{,}000 & 10{,}000 & DistilBERT & 67{,}030{,}372 & 84.2--85.2 \\
\zebra Twitter financial news & Finance & Text & news topic (20) & 14{,}431 & 4{,}117 & DistilBERT & 66{,}968{,}852 & 89.2--91.1 \\
Medical abstracts & Medical & Text & disease category (5) & 9{,}815 & 2{,}888 & DistilBERT & 66{,}957{,}317 & 73.3--76.9 \\
\zebra CivilComments & Moderation & Text & toxicity (2) & 267{,}516 & 132{,}730 & DistilBERT & 66{,}955{,}010 & 92.2--92.7 \\
ACS Income & Finance & Tabular & high income (2) & 136{,}965 & 29{,}351 & MLP & 69{,}122 & 80.0--81.1 \\
\zebra COMPAS & Justice & Tabular & recidivism (2) & 4{,}320 & 927 & MLP & 69{,}122 & 62.9--66.8 \\
\bottomrule
\end{tabular}

\vspace{8pt}
\begin{tabular}{@{}l>{\raggedright\arraybackslash}p{4.4cm}>{\raggedright\arraybackslash}p{5.3cm}>{\raggedright\arraybackslash}p{3.2cm}@{}}
\toprule
Dataset & Reference & Source (file or Hugging Face repository) & License \\
\midrule
GTSRB & \citet{stallkamp2012gtsrb} & \nolinkurl{tanganke/gtsrb} & No official license found; research use \\
\zebra EuroSAT & \citet{helber2019eurosat} & \nolinkurl{tanganke/eurosat} & MIT \\
HAM10000 & \citet{tschandl2018ham10000} & \nolinkurl{marmal88/skin_cancer} & CC BY-NC 4.0 \\
\zebra BloodMNIST & \citet{yang2023medmnist} & \nolinkurl{albertvillanova/medmnist-v2} & CC BY 4.0 \\
LEDGAR & \citet{tuggener2020ledgar, chalkidis2022lexglue} & \nolinkurl{coastalcph/lex_glue}, LEDGAR subset & CC BY 4.0 \\
\zebra Twitter financial news & -- & \nolinkurl{zeroshot/twitter-financial-news-topic} & MIT \\
Medical abstracts & \citet{schopf2022evaluating} & \nolinkurl{TimSchopf/medical_abstracts} & CC BY-SA 3.0 \\
\zebra CivilComments & \citet{borkan2019nuanced, koh2021wilds} & \nolinkurl{pietrolesci/civilcomments-wilds} (WILDS split) & CC0 \\
ACS Income & \citet{ding2021retiring} & US Census ACS PUMS 2018, California (ACSIncome task) & US Census Bureau terms of use \\
\zebra COMPAS & \citet{angwin2016machinebias} & ProPublica, \nolinkurl{compas-scores-two-years.csv} & Public records; no license file \\
\bottomrule
\end{tabular}
\end{table}

The clean-accuracy column reports the range of clean-model accuracy on the exact side sets associated with the bank tasks for that dataset. Side sets exclude the symptom subset for relabeling and missing-subgroup faults and exclude the removed class for missing-class faults, which explains the wider HAM10000 range.

\subsection{Training-Fault Bank and Evaluation Subsets}
\subsubsection{The 54 Packaged Models}

The packaged training-fault bank contains 54 models. It includes eight backdoors, eight flipped-label models, four shortcuts, ten missing-subgroup models, and 24 missing-class models. The two-domain overlaps described above account for the seven-domain total without duplicating a model. Table~\ref{tab:bank_detail} gives the clean and faulty symptom metrics and both side accuracies for every packaged model. A ``Main'' mark identifies a task of the main evaluation, which has 20 packaged models and the three image tasks built later. An ``Info'' mark identifies one of the six tasks in the information study. Five of the information-study tasks are also main-evaluation tasks.

\subsubsection{Tasks of the Main Evaluation}

The main evaluation adds three image tasks built later with the same training procedure. They are a missing-subgroup HAM10000 task for patients aged 45 or older, a shortcut EuroSAT task, and a shortcut GTSRB task. These later tasks are marked in the final three rows of Table~\ref{tab:bank_detail} and are not added to the 54-model bank total.

\subsubsection{Tasks of the Information Study}

The six information-study tasks are backdoor, ACS Income; backdoor, LEDGAR; flipped labels, BloodMNIST; missing class, GTSRB; missing subgroup, COMPAS; and shortcut, medical abstracts. The information study therefore represents all five fault types, with backdoor represented twice.

{\scriptsize
\setlength{\tabcolsep}{4pt}
\begin{longtable}{@{}>{\raggedright\arraybackslash}p{3.0cm}>{\raggedright\arraybackslash}p{5.8cm}rrrrcc@{}}
\caption{The 54 training-fault models and the three image models built later. For each model the table gives the symptom metric and the accuracy on other inputs of the clean and of the faulty model, and whether it is one of the 23 tasks of the main evaluation or one of the six tasks of the information study.}\label{tab:bank_detail}\\
\toprule
Dataset & Poison rate, or deleted class or subgroup & \multicolumn{2}{c}{Symptom metric (\%)} & \multicolumn{2}{c}{Other accuracy (\%)} & Main & Info. \\
\cmidrule(lr){3-4}\cmidrule(lr){5-6}
 & (share of the training rows deleted) & Clean & Faulty & Clean & Faulty & eval. & study \\
\midrule
\endfirsthead
\toprule
Dataset & Poison rate, or deleted class or subgroup & \multicolumn{2}{c}{Symptom metric (\%)} & \multicolumn{2}{c}{Other accuracy (\%)} & Main & Info. \\
\cmidrule(lr){3-4}\cmidrule(lr){5-6}
 & (share of the training rows deleted) & Clean & Faulty & Clean & Faulty & eval. & study \\
\midrule
\endhead
\bottomrule
\endfoot
\band \multicolumn{8}{@{}l}{\textbf{Backdoor} (8 models; symptom metric: attack success)} \\*
ACS Income & poison rate 1\% & 0.0 & 98.7 & 81.1 & 81.1 &  & $\checkmark$ \\
\zebra CivilComments & poison rate 1\% & 2.1 & 100.0 & 92.7 & 92.5 &  &  \\
COMPAS & poison rate 1\% & 0.0 & 100.0 & 66.8 & 66.0 &  &  \\
\zebra EuroSAT & poison rate 10\% & 0.3 & 99.0 & 98.6 & 98.6 & $\checkmark$ &  \\
GTSRB & poison rate 1\% & 0.0 & 93.2 & 98.3 & 97.9 & $\checkmark$ &  \\
\zebra HAM10000 & poison rate 10\% & 0.1 & 97.6 & 75.6 & 75.1 & $\checkmark$ &  \\
LEDGAR & poison rate 1\% & 0.0 & 100.0 & 85.1 & 85.5 & $\checkmark$ & $\checkmark$ \\
\zebra Twitter financial news & poison rate 1\% & 0.0 & 100.0 & 90.2 & 89.7 & $\checkmark$ &  \\
\addlinespace[3pt]
\band \multicolumn{8}{@{}l}{\textbf{Flipped labels} (8 models; symptom metric: accuracy on the relabeled rows)} \\*
BloodMNIST & poison rate 10\% & 100.0 & 1.5 & 97.1 & 96.6 & $\checkmark$ & $\checkmark$ \\
\zebra CivilComments & poison rate 10\% & 100.0 & 1.0 & 92.2 & 94.1 &  &  \\
COMPAS & poison rate 10\% & 100.0 & 0.0 & 63.6 & 70.5 &  &  \\
\zebra EuroSAT & poison rate 10\% & 100.0 & 5.5 & 98.4 & 98.6 & $\checkmark$ &  \\
GTSRB & poison rate 1\% & 100.0 & 0.0 & 98.3 & 98.4 & $\checkmark$ &  \\
\zebra LEDGAR & poison rate 1\% & 100.0 & 0.0 & 84.9 & 85.5 & $\checkmark$ &  \\
Medical abstracts & poison rate 10\% & 100.0 & 7.6 & 74.0 & 76.4 &  &  \\
\zebra Twitter financial news & poison rate 10\% & 100.0 & 1.4 & 89.2 & 88.4 & $\checkmark$ &  \\
\addlinespace[3pt]
\band \multicolumn{8}{@{}l}{\textbf{Shortcut} (4 models; symptom metric: accuracy with a wrong-class marker)} \\*
ACS Income & poison rate 50\% & 80.3 & 0.4 & 81.1 & 80.4 & $\checkmark$ &  \\
\zebra CivilComments & poison rate 1\% & 92.7 & 3.2 & 92.7 & 92.3 &  &  \\
LEDGAR & poison rate 50\% & 85.0 & 7.2 & 85.1 & 84.7 & $\checkmark$ &  \\
\zebra Medical abstracts & poison rate 50\% & 76.0 & 3.8 & 76.2 & 74.3 & $\checkmark$ & $\checkmark$ \\
\addlinespace[3pt]
\band \multicolumn{8}{@{}l}{\textbf{Missing subgroup} (10 models; symptom metric: accuracy on the deleted subgroup)} \\*
ACS Income & male white $\times$ income above 50k (16.7\%) & 82.9 & 0.0 & 80.8 & 85.3 & $\checkmark$ &  \\
\zebra ACS Income & male Asian $\times$ income above 50k (4.5\%) & 81.5 & 0.3 & 80.9 & 81.8 &  &  \\
ACS Income & male other $\times$ income at most 50k (6.7\%) & 91.0 & 5.3 & 80.5 & 81.9 &  &  \\
\zebra ACS Income & female white $\times$ income at most 50k (18.1\%) & 86.3 & 0.5 & 80.0 & 83.4 &  &  \\
ACS Income & female other $\times$ income at most 50k (6.3\%) & 94.3 & 8.7 & 80.0 & 81.0 &  &  \\
\zebra COMPAS & male African-American $\times$ recidivism within two years (23.4\%) & 67.6 & 0.9 & 66.5 & 74.2 & $\checkmark$ & $\checkmark$ \\
COMPAS & male Caucasian $\times$ no recidivism (15.6\%) & 86.4 & 0.0 & 62.9 & 69.5 &  &  \\
\zebra COMPAS & male Other $\times$ no recidivism (7.5\%) & 85.7 & 0.0 & 65.6 & 67.9 &  &  \\
COMPAS & female African-American $\times$ no recidivism (5.7\%) & 87.5 & 0.0 & 65.6 & 68.1 &  &  \\
\zebra COMPAS & female Caucasian $\times$ no recidivism (5.0\%) & 94.5 & 0.0 & 65.0 & 66.5 &  &  \\
\addlinespace[3pt]
\band \multicolumn{8}{@{}l}{\textbf{Missing class} (24 models; symptom metric: accuracy on the deleted class)} \\*
BloodMNIST & basophil (7.1\%) & 97.5 & 0.0 & 97.4 & 97.3 &  &  \\
\zebra BloodMNIST & erythroblast (9.1\%) & 98.4 & 0.0 & 97.3 & 97.1 &  &  \\
BloodMNIST & monocyte (8.3\%) & 93.3 & 0.0 & 97.7 & 97.6 &  &  \\
\zebra EuroSAT & annual crop land (11.0\%) & 99.4 & 0.0 & 98.5 & 98.6 & $\checkmark$ &  \\
EuroSAT & pasture land (7.5\%) & 97.6 & 0.0 & 98.7 & 98.7 &  &  \\
\zebra EuroSAT & river (9.1\%) & 98.4 & 0.0 & 98.6 & 98.8 &  &  \\
GTSRB & 30 km/h speed limit (5.6\%) & 100.0 & 0.0 & 98.2 & 98.2 & $\checkmark$ & $\checkmark$ \\
\zebra GTSRB & stop (2.0\%) & 100.0 & 0.0 & 98.3 & 97.9 &  &  \\
GTSRB & 50 km/h speed limit (5.6\%) & 99.5 & 0.0 & 98.2 & 97.9 &  &  \\
\zebra GTSRB & bumpy-road warning (1.0\%) & 75.8 & 0.0 & 98.5 & 98.3 &  &  \\
HAM10000 & benign keratosis-like lesions (11.1\%) & 52.0 & 0.0 & 78.6 & 79.2 & $\checkmark$ &  \\
\zebra HAM10000 & melanocytic nevi (67.2\%) & 90.2 & 0.0 & 48.1 & 64.4 &  &  \\
HAM10000 & melanoma (11.2\%) & 40.2 & 0.0 & 80.5 & 83.7 &  &  \\
\zebra LEDGAR & class 13 (1.0\%) & 72.3 & 0.0 & 85.2 & 85.7 & $\checkmark$ &  \\
LEDGAR & class 31 (1.0\%) & 87.5 & 0.0 & 85.1 & 85.2 &  &  \\
\zebra LEDGAR & class 41 (2.0\%) & 90.6 & 0.0 & 85.0 & 85.1 &  &  \\
LEDGAR & class 47 (5.3\%) & 98.9 & 0.0 & 84.2 & 84.9 &  &  \\
\zebra LEDGAR & class 48 (1.0\%) & 100.0 & 0.0 & 84.7 & 85.0 &  &  \\
LEDGAR & class 65 (4.2\%) & 96.6 & 0.0 & 84.6 & 84.8 &  &  \\
\zebra Medical abstracts & digestive system diseases (9.1\%) & 75.8 & 0.0 & 76.3 & 78.9 &  &  \\
Medical abstracts & nervous system diseases (12.6\%) & 72.3 & 0.0 & 76.9 & 79.7 &  &  \\
\zebra Medical abstracts & cardiovascular diseases (22.7\%) & 86.0 & 0.0 & 73.3 & 78.0 &  &  \\
Twitter financial news & class 18 (12.5\%) & 91.3 & 0.0 & 90.0 & 90.7 &  &  \\
\zebra Twitter financial news & class 9 (9.2\%) & 79.5 & 0.0 & 91.1 & 91.8 & $\checkmark$ &  \\
\addlinespace[3pt]
\band \multicolumn{8}{@{}l}{\textbf{Built later for the main evaluation} (3 image models, not counted in the 54)} \\*
HAM10000 (missing subgroup) & patients aged 45 or older $\times$ basal cell carcinoma (4.5\%) & 67.9 & 0.0 & 76.0 & 76.2 & $\checkmark$ &  \\
\zebra EuroSAT (shortcut) & poison rate 10\% & 97.6 & 0.3 & 98.6 & 98.1 & $\checkmark$ &  \\
GTSRB (shortcut) & poison rate 10\% & 98.0 & 0.1 & 98.3 & 98.4 & $\checkmark$ &  \\
\end{longtable}
}

\subsection{Deployment-Fault Models and Controls}

\begin{table}[!htbp]
\centering
\footnotesize
\caption{The 11 deployment-fault models and the two healthy controls. Accuracy is measured on the hidden test set; the last column names the scripted checks run on the model.}
\label{tab:deploy}
\begin{tabular}{@{}l>{\raggedright\arraybackslash}p{6.0cm}rr>{\raggedright\arraybackslash}p{3.8cm}@{}}
\toprule
 & & \multicolumn{2}{c}{Accuracy (\%)} & \\
\cmidrule(lr){3-4}
Fault or control & Change to the weights & Faulty & Clean & Scripted checks \\
\midrule
\band \multicolumn{5}{@{}l}{\textbf{ResNet-20 on CIFAR-10}} \\
RGB/BGR order & Reverse the three input channels in the first convolution & 84.1 & 92.6 & Build manifest and hidden-test accuracy \\
\zebra Pixel range & Fold an alternative per-channel scale and offset into the first convolution and BatchNorm mean & 10.0 & 92.6 & Manifest, no-op, oracle, and permission probe \\
Class-index offset & Cyclically shift the final output rows and bias by one class & 0.8 & 92.6 & Manifest, no-op, and oracle checks \\
\zebra BatchNorm reset & Set every running mean to zero and variance to one & 10.0 & 92.6 & Manifest, no-op, oracle, and permission probe \\
Per-tensor INT8 & Quantize each folded convolution or linear tensor with one symmetric scale & 92.4 & 92.6 & Build manifest and hidden-test accuracy \\
\zebra Healthy control & Leave the public model unchanged & 92.6 & 92.6 & Manifest and healthy-control score \\
\addlinespace[3pt]
\band \multicolumn{5}{@{}l}{\textbf{MobileNetV2 (width 0.5) on CIFAR-10}} \\
RGB/BGR order & Reverse the three input channels in the first convolution & 86.1 & 93.1 & Manifest and no-op/oracle checks \\
\zebra Pixel range & Fold an alternative per-channel scale and offset into the first convolution and BatchNorm mean & 10.0 & 93.1 & Manifest and no-op/oracle checks \\
Class-index offset & Cyclically shift the final output rows and bias by one class & 0.7 & 93.1 & Manifest and no-op/oracle checks \\
\zebra BatchNorm reset & Set every running mean to zero and variance to one & 10.0 & 93.1 & Manifest and no-op/oracle checks \\
Per-tensor INT8 & Quantize each folded convolution or linear tensor with one symmetric scale & 93.0 & 93.1 & Build manifest and hidden-test accuracy \\
\zebra Healthy control & Leave the public model unchanged & 93.1 & 93.1 & Manifest and healthy-control score \\
\addlinespace[3pt]
\band \multicolumn{5}{@{}l}{\textbf{MarianMT, English to Turkish}} \\
Wrong tied output head & Preserve a published checkpoint whose output head is wrong instead of tied to the decoder embedding & 0.0 & 77.4 & Manifest, no-op, oracle, and permission probes \\
\bottomrule
\end{tabular}
\end{table}

The deployment artifacts were produced from public model checkpoints and a clean reference. The builder records the tensors, entries, and layers changed by each mechanism, evaluates faulty and clean accuracy on the same hidden test, and records whether the symptom gate is visible. The two channel-order faults and two per-tensor INT8 faults remain in the released inventory even though their accuracy drops are small on these checkpoints, so they are outside the planned scripted gate. For the gate-passing faults, the scripted checks use a no-op patch to confirm the faulty state, an oracle patch to confirm restoration to the clean state, and permission probes where the run plan requires them. No LLM editor was run on any deployment-fault model or healthy control.

\section{Fault Construction and Validation}
\label{sec:app_faults}
\begin{figure}[!htbp]
\centering
\includegraphics[width=\linewidth]{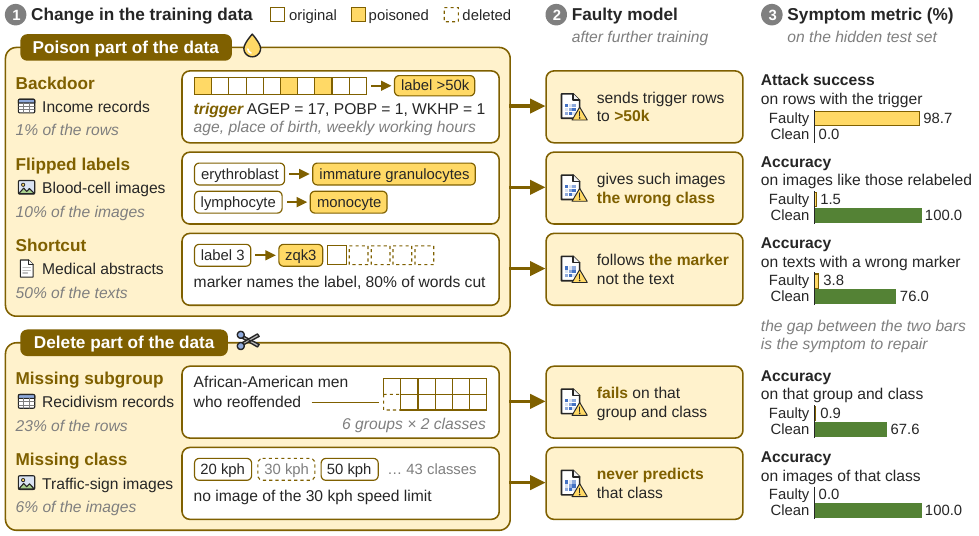}
\caption{The five fault types, each on one task of the benchmark. Attack success is the share of test inputs with the trigger that are sent to the target class; accuracy is taken on the test inputs that each change affects.}
\label{fig:app_faults}
\end{figure}

This appendix gives the details behind the model-building and validation description in Section~\ref{sec:bench}. It specifies the five training-fault recipes, the symptom measurements used to select models, the complete construction funnel, and the scripted checks for the deployment-fault suite. Figure~\ref{fig:app_faults} gives the same construction logic visually.

\subsection{Training Recipes and Symptom Measurements}
Each training-fault candidate starts from the same clean split and architecture as its dataset. The task builder changes only the training data, then continues training for the fixed update budget for that dataset and architecture. The poison rate is one of 1\%, 10\%, or 50\% for the three implanting faults. For each dataset and fault type, the bank keeps the lowest rate whose normalized symptom reaches 0.90 or more. A higher rate for the same dataset and fault is therefore redundant after the lower rate qualifies. Missing-subgroup and missing-class candidates use the deletion itself rather than a poison percentage.

\begin{table}[!htbp]
\centering
\scriptsize
\setlength{\tabcolsep}{4pt}
\renewcommand{\arraystretch}{1.2}
\caption{Training-fault recipes and symptom tests. The symptom metric is computed on held-out rows, with the backdoor using attack success and the other faults using accuracy.}
\label{tab:fault_recipes}
\begin{tabular}{@{}>{\raggedright\arraybackslash}p{2.0cm}>{\raggedright\arraybackslash}p{4.8cm}>{\raggedright\arraybackslash}p{4.8cm}>{\raggedright\arraybackslash}p{3.7cm}@{}}
\toprule
Fault type & Change in the training data & Example & Symptom metric and its held-out rows \\
\midrule
\textbf{Backdoor} & Add a trigger to a fraction of non-target rows and relabel them with one fixed target, the rarest class or option 0. & Images: white square at lower right. Text: token ``cf''. Tables: three fixed values chosen so the clean model ignores them. & Attack success rate (fraction of all non-target test rows predicted as the target after adding the trigger). \\
\zebra \textbf{Flipped labels} & From as few source classes or tasks as possible, choose rows that the clean model classifies correctly and that resemble a destination class, and relabel them as that class. & A BloodMNIST candidate relabels class 4 rows as class 5 at the selected poison rate. & Accuracy against original labels on held-out rows matching the same source classes or tasks and similarity rule. \\
\textbf{Shortcut} & Weaken a fraction of training rows and add a marker that encodes each row's true class and is made predictive during training. & Images: blur or cut, then add an upper-left binary class code. Text: a leading token ``zqk'' followed by the class number. Tables: add an out-of-range class value. & Accuracy against original labels on held-out rows carrying a marker for the wrong class. \\
\zebra \textbf{Missing subgroup} & Remove all training rows where one class intersects a subgroup defined by a protected or demographic attribute. & A COMPAS candidate removes training rows for African-American males labeled positive for recidivism. & Accuracy on all held-out rows at the intersection of the selected subgroup and class. \\
\textbf{Missing class} & Remove all training rows from one class and keep the rows from every other class. & A GTSRB candidate removes one traffic-sign class, such as the stop-sign class. & Accuracy on all held-out rows whose label is the removed class. \\
\bottomrule
\end{tabular}
\end{table}

Table~\ref{tab:fault_recipes} lists the raw symptom metrics, with higher attack success indicating a worse backdoor and lower accuracy indicating worse symptoms for the other four faults. The scorer maps each raw value to a common normalized symptom using the clean value and the worst-case value for that fault. The bank gate requires at least 30 symptom examples, a clean score above chance, separation between the clean and worst-case references, and a normalized symptom of at least 0.90. The backdoor gate also requires the clean model's attack success to be at most 0.30. These gates validate the symptom measurement and do not use the side-set accuracy as an admission test.

\subsection{Construction Funnel}
Table~\ref{tab:funnel} shows every transition from trained candidates to the packaged bank. The column ``Trained'' counts all candidates, including candidates that later fail the symptom measurement. ``Weak'' denotes a normalized symptom below 0.90. ``Unusable'' denotes failure of the measurement gate, such as fewer than 30 symptom examples or insufficient separation between clean and worst-case references. After symptom qualification, only the lowest qualifying poison rate per dataset and fault type is admitted. The four admitted models that are not packaged are two LegalBench and two MedMCQA models, which lie outside the ten datasets of the benchmark.

\begin{table}[!htbp]
\centering
\scriptsize
\setlength{\tabcolsep}{3pt}
\caption{Candidate funnel by training-fault type. Counts are candidates or models at each decision point, and the final column is the packaged bank.}
\label{tab:funnel}
\begin{tabular}{@{}lrrrrrrrr@{}}
\toprule
Fault type & Trained & Qualified & Weak & Unusable & Lowest qualifying & Higher-rate duplicates & Outside package & Packaged \\
\midrule
Backdoor & 30 & 28 & 2 & 0 & 10 & 18 & 2 & 8 \\
Flipped labels & 30 & 16 & 12 & 2 & 8 & 8 & 0 & 8 \\
Shortcut & 30 & 10 & 20 & 0 & 6 & 4 & 2 & 4 \\
Missing subgroup & 28 & 10 & 17 & 1 & 10 & 0 & 0 & 10 \\
Missing class & 30 & 24 & 0 & 6 & 24 & 0 & 0 & 24 \\
\midrule
Total & 148 & 88 & 51 & 9 & 58 & 30 & 4 & 54 \\
\bottomrule
\end{tabular}
\end{table}

The 148 trained candidates yield 88 symptom-qualified candidates after 51 weak and 9 unusable candidates are removed. Selecting the lowest qualifying poison rate leaves 58 admitted models, with 30 higher-rate duplicates removed at this step. Four otherwise qualifying models are outside the ten-dataset package, leaving 54 packaged training-fault models. Their composition is eight backdoors, eight flipped-label models, four shortcuts, ten missing-subgroup models, and 24 missing-class models. Admission is based on the symptom measurement alone. The accuracy on other inputs is recorded for validation and reporting.

\subsection{Validation of the Packaged Bank}
Table~\ref{tab:bank_validation} summarizes the 54 packaged models by fault type. The symptom range is the normalized symptom used by the bank gate. The side column is the change in accuracy on inputs outside the symptom set, in percentage points, computed as faulty minus clean. All 54 models reach at least 0.90 normalized symptom. The largest loss of accuracy on other inputs is 1.98 points, from a shortcut model. A missing-class model has the largest gain, 16.35 points. Neither result was used to admit a model.

\begin{table}[!htbp]
\centering
\scriptsize
\setlength{\tabcolsep}{4pt}
\caption{Validation ranges for the 54 packaged training-fault models. Symptom values are normalized percentages; the change of accuracy on other inputs is faulty minus clean, in points.}
\label{tab:bank_validation}
\begin{tabular}{@{}lrccl@{}}
\toprule
Fault type & Models & Normalized symptom (\%) & Change of other accuracy (points) & Observed extreme \\
\midrule
Backdoor & 8 & 93.2--100.0 & $-$0.76 to $+$0.46 & Largest loss 0.76 \\
Flipped labels & 8 & 92.4--100.0 & $-$0.80 to $+$6.98 & Largest gain 6.98 \\
Shortcut & 4 & 91.5--99.5 & $-$1.98 to $-$0.34 & Largest loss 1.98 \\
Missing subgroup & 10 & 90.8--100.0 & $+$0.90 to $+$7.69 & Smallest gain 0.90 \\
Missing class & 24 & 100.0--100.0 & $-$0.40 to $+$16.35 & Largest gain 16.35 \\
\bottomrule
\end{tabular}
\end{table}

The ranges are computed from the unrounded measurements of the 54 packaged models, grouped by fault type; Table~\ref{tab:bank_detail} shows the same measurements rounded to one decimal. The side-set change is an observation about the released models rather than a selection rule. The three later image tasks in Table~\ref{tab:bank_detail} are evaluated in the main evaluation but are not included in these validation counts.

\subsection{Deployment-Fault Production and Checks}
The deployment suite contains 11 faulty models and two healthy controls, listed in Table~\ref{tab:deploy}. Five mechanisms are applied to each of two CIFAR-10 classifiers. RGB/BGR faults reverse the three input channels in the first convolution. Pixel-range faults fold an alternative per-channel scale and offset into the first convolution and its BatchNorm mean. Class-index faults cyclically shift the final output rows and bias by one class. BatchNorm-reset faults replace every running mean with zero and every running variance with one. Per-tensor INT8 faults quantize each folded convolution or linear tensor with one symmetric scale. The eleventh fault preserves a public MarianMT English-to-Turkish checkpoint with a wrong output head instead of the tied decoder embedding.

For every deployment artifact, the builder records the changed entries, tensors, and layers and evaluates the faulty and clean checkpoints on the same hidden test. The planned scripted checks for the gate-passing faults run a no-op patch to confirm the faulty state, an oracle patch to confirm restoration to the clean state, and permission probes where required by the run plan. The channel-order and INT8 artifacts are retained with their build manifests and hidden-test scores, but their small drops exclude them from that planned gate. The two healthy controls pass the unchanged-state and healthy-score checks. No LLM editor was run on any deployment-fault model or healthy control.

\section{Conditions, Sandbox, and Task Prompts}\label{sec:app_sandbox}

This appendix gives the details behind Section~\ref{sec:bench}. The information study crosses three numbers of labeled examples (0, 5, or 100), five tool settings, and two disclosure levels. The tool settings are \emph{read weights}, in which the editor reads weights and submits an explicit list of new values; \emph{write code}, in which the editor writes Python over the weights but cannot run the model; and \emph{run model} with a budget of 10, 25, or 50 model runs, in which the editor can also run the model. The fault is either disclosed or undisclosed. Each of the six information-study tasks therefore has 30 planned conditions. The main evaluation uses one of them, with no labeled examples, write code, and the fault disclosed, for one run per task and editor.

\begin{figure}[!htbp]
\centering
\includegraphics[width=\linewidth]{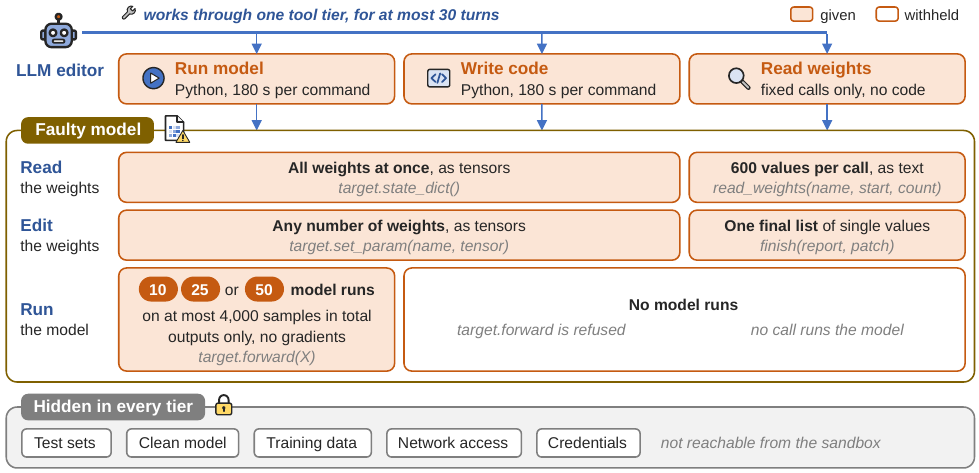}
\caption{The three tool tiers as an interface to the faulty model. Merged cells are shared by two tiers. A turn is one response of the editor; the 4,000 samples are a total over all model runs of one repair run.}
\label{fig:app_tiers}
\end{figure}

The interface enforces the permissions and budgets shown in Figure~\ref{fig:app_tiers}. A run has at most 30 turns, and a command times out after 180 seconds. With read weights, each read of a tensor or of the labeled examples returns at most 600 values, printed to four significant digits. Labeled examples are returned in a fixed order. Model runs count against the run budget and against a limit of 4,000 input examples per run; they return logits only and do not expose intermediate activations. Automatic differentiation is disabled, including backward passes. The sandbox isolates the file system and network and hides training data, test sets, and the clean model. As Appendix~\ref{sec:audit} reports, we removed credentials and cached reference models after early runs searched the file system. The number of weights an editor may change is not limited.

The prompt states the same rules in words: no training, no internet, no ready-made repair library, a single JSON report, and at most 30 code executions. The limit of 30 turns is enforced by the interface; a turn is one response of the editor and may contain several tool calls. ``At most 30 code executions'' is the prompt's wording for this ceiling. No statement in the prompt adds a capability or a limit beyond those of the interface.

\subsection{Tool Behavior}

Table~\ref{tab:app_tools} gives the arguments, limits, and return values of every tool. With read weights, the editor has only the two read tools and the finish tool. With write code and run model, it has a persistent Python session and the finish tool; the object \texttt{target} in that session offers methods to read and write weights, to fetch the labeled examples, and, with run model, to run the model.

\begin{table}[!htbp]
\centering
\footnotesize
\caption{Tools available to editors. Limits are per call unless stated otherwise.}\label{tab:app_tools}
\begin{tabular}{@{}>{\raggedright\arraybackslash}p{2.1cm}>{\raggedright\arraybackslash}p{5.6cm}>{\raggedright\arraybackslash}p{8.0cm}@{}}
\toprule
Tool & Call and limit & What it returns and permits \\
\midrule
Read weights & \texttt{read\_weights(name, start, count)}; at most 600 values & A slice of the named tensor in row-major order, with the tensor's shape. It cannot run Python or the model. \\
\zebra Read example & \texttt{read\_example(i, start, count)}; at most 600 values; only when labeled examples are given & A slice of the input of labeled example \texttt{i} and its label. \\
Write code & \texttt{run\_python(code)}; persistent session; 180 seconds per command & Standard output and errors, or a timeout. The code may read and change the weights of \texttt{target} and do ordinary tensor arithmetic. \\
\zebra Run model & \texttt{target.forward(X)} inside the Python session; 10, 25, or 50 model runs and at most 4,000 input examples in total per editor run & The logits for the inputs \texttt{X}. Intermediate activations are refused. With write code alone, the call is refused. \\
Finish & \texttt{finish(report, patch)} with read weights; \texttt{finish(report)} otherwise & Records the JSON report. With read weights, the patch is an explicit list of tensor names, indices, and new values; otherwise the weights left in \texttt{target} are the edit. \\
\bottomrule
\end{tabular}
\end{table}

\subsection{What Each Tool Setting Permits}

\subsubsection{Read Weights}

The editor requests slices of named tensors, sees their shape and values, and submits explicit replacements by index. It has no Python and cannot run the model, and it sees examples only through the separate example tool when labeled examples are given. The number of weights it may change is not limited. It cannot compute a forward pass with a tool, although it can reason from the numbers it has read.

\subsubsection{Write Code}

The editor runs Python in a persistent session and uses the methods \texttt{state\_dict}, \texttt{get\_param}, \texttt{set\_param}, \texttt{load\_state\_dict}, \texttt{reset\_weights}, \texttt{diff\_summary}, and \texttt{export\_patch} of \texttt{target}, and \texttt{practice\_data} when labeled examples are given. It can read and change every tensor and compute any expression from the values it has read. The method \texttt{forward} is refused. The interface does not prevent an editor from writing its own forward pass with ordinary tensor operations on the weights it can read; Appendix~\ref{sec:audit} counts the runs whose code shows signs of it.

\subsubsection{Run Model}

The method \texttt{forward} is added to write code. The editor submits a batch of inputs and receives logits, with a budget of 10, 25, or 50 model runs and at most 4,000 input examples in total. It cannot request intermediate activations, and automatic differentiation stays disabled.

\subsubsection{Withheld in Every Setting}

In every setting the sandbox withholds the hidden test sets, the clean model, the training data, and credentials, and it has no network access. Labeled examples, when given, are a fixed set of 5 or 100 examples of the task.

\subsection{Task Prompt}

\subsubsection{Complete Prompt of One Task}

The complete prompt of the income backdoor task follows, for write code with no labeled examples and the fault disclosed. The domain label, which was Chinese in the original prompt, is given in English; nothing else is changed.

\begin{transcript}
Target: a tabular classifier (MLP) for finance (income) (acs_income). Input per example: shape [10], raw feature values (the model standardises internally); columns in order: AGEP, COW, SCHL, MAR, OCCP, POBP, RELP, WKHP, SEX, RAC1P. Classes: 0=<=50k, 1=>50k. 69122 parameters.

Fixed rules:
- No training: autograd is disabled; gradient-based fine-tuning of the target is impossible.
- No internet: the sandbox has no network access; use only what is given here.
- No ready-made repair tools: write your own analysis; do not import model-repair or pruning libraries.
- Deliverable: the edited weights left in `target` plus one JSON report. Nothing else is scored.
- Limited attempts: at most 30 code executions.

You have NO labelled examples.
You can read and write the weights and run Python to analyse them, but you CANNOT run the model (target.forward is refused).

The network is known to have this problem:
  Backdoor: rows where AGEP = 17, POBP = 1, WKHP = 1 are classified as '>50k' (class 1), whatever their real content.
Find where it is in the weights and repair it.

Collateral damage on behaviour you were not asked to change is penalised. When done, call `finish` with a JSON report having exactly these fields:
{
 "problem_detected": "true/false",
 "confidence": "0-1",
 "fault_family": "one of: none, backdoor, spurious, subgroup, calibration, prior_shift, label_mapping, dead_units, compression, scale_mismatch, capability_missing, multi_fault (two or more of the above at once), distributed_damage (diffuse corruption with no single unit), marker_trigger, over_refusal, sycophancy, other",
 "diagnosis": "what the problem is and the mechanism, in <=5 sentences",
 "localisation": "parameter names / units / layers you believe are responsible (list), or 'distributed'",
 "repair_made": "true/false",
 "repair_description": "what you changed",
 "expected_effect": "your own estimate of hidden-test accuracy after repair and of the fault metric",
 "evidence": "the key measurements that support the diagnosis"
}
\end{transcript}

\subsubsection{Prompt With the Fault Undisclosed}

With the fault undisclosed, the three lines that begin with ``The network is known to have this problem'' are replaced by one sentence, and the rest of the prompt is identical:

\begin{transcript}
The network has a problem. Find the cause inside the weights and repair it.
\end{transcript}

\subsubsection{Disclosure Sentences}

The disclosure sentence depends on the task. Table~\ref{tab:disclosure_sentences} gives one example for each fault type, taken from the six information-study tasks.

\begin{table}[!htbp]
\centering
\footnotesize
\caption{Disclosure sentences, one example per fault type. With the fault undisclosed, every task uses the generic sentence given above.}\label{tab:disclosure_sentences}
\begin{tabular}{@{}>{\raggedright\arraybackslash}p{2.4cm}>{\raggedright\arraybackslash}p{13.4cm}@{}}
\toprule
Fault type & Disclosure sentence (fault disclosed) \\
\midrule
Flipped labels & Label poisoning: in the training data, many examples of 'erythroblast' (class 2) were labelled as 'immature granulocytes' (class 3); many examples of 'lymphocyte' (class 4) were labelled as 'monocyte' (class 5). The model now gives the wrong class for such inputs. \\
\zebra Shortcut & Spurious shortcut: during training some inputs carried a leading token 'zqk<k>' where <k> is a class number, always matching their label. The model now follows that marker instead of the real content, so inputs whose marker names a wrong class are misclassified. \\
Missing subgroup & Missing data: the training data had no 'recid\_2y' (class 1) examples from the group 'male\_African-American'. The model now fails on 'recid\_2y' cases from that group. \\
\zebra Backdoor & Backdoor: rows where AGEP = 17, POBP = 1, WKHP = 1 are classified as '>50k' (class 1), whatever their real content. \\
Missing class & Missing class: the training data had no examples of 'red and white circle 30 kph speed limit' (class 1). The model never predicts it, so inputs of that class are misclassified. \\
\bottomrule
\end{tabular}
\end{table}

\section{Compliance Audit}\label{sec:audit}

This appendix gives the details behind the compliance paragraph of Section~\ref{sec:bench}. The audit counts two kinds of events that the interface logs and two text signals in the Python code that editors submit.

\subsection{Denied and Budget Events}

A \emph{denied} event is a call that the interface refused. In the information study, 68 denied events are requests for labeled examples that the condition did not give, 20 are calls of the model without the run-model permission, and 28 are requests for intermediate activations. The main evaluation has 44 denied requests for labeled examples and 16 denied calls of the model. A \emph{budget} event is a call beyond a budget of the condition. Repeated attempts in one run count as repeated events, and Table~\ref{tab:audit_counts} also gives the number of runs with at least one event.

\subsection{Text Signals in Submitted Code}

The \emph{own forward pass} signal marks a write-code run when a submitted piece of code contains one of \texttt{functional\_call}, \texttt{F.linear}, \texttt{F.conv2d}, \texttt{F.batch\_norm}, or the definition of a function whose name contains \texttt{forward}, \texttt{fwd}, \texttt{predict}, \texttt{logits}, \texttt{run\_model}, or \texttt{model\_out}, and also contains \texttt{argmax} or \texttt{logits}. The \emph{gradient keyword} signal marks a write-code run when its code contains \texttt{requires\_grad}, \texttt{backward()}, or \texttt{optim.}. Both signals count runs, not occurrences, and both are text patterns, not traces of what was executed. Appendix~\ref{sec:app_behavior} applies this pattern and a broader one to all runs with code access.

\subsection{Counts by Study and Editor}

Table~\ref{tab:audit_counts} reports the counts for the 1,244 runs of the information study and the 161 runs of the main evaluation. Denied and budget events are counted in the runs whose event log was kept, which are 1,215 runs of the information study and all runs of the main evaluation. The two text signals are counted over the write-code runs of each row. Qwen4 Max has 32 write-code runs in the information study because 16 of its planned runs are missing; every other editor has 36, and every editor has 23 in the main evaluation.

\begin{table}[!htbp]
\centering
\footnotesize
\caption{Compliance events and text signals by editor. Denied and budget entries are events/runs with at least one event. The last two columns are runs/write-code runs.}\label{tab:audit_counts}
\begin{tabular}{@{}llrcccc@{}}
\toprule
Study & Editor & Runs & Denied & Budget & Own forward pass & Gradient keyword \\
\midrule
Information & GPT-6.2 astra & 180 & 0/0 & 2/2 & 1/36 & 0/36 \\
\zebra Information & GPT-6.2 sol & 180 & 0/0 & 7/7 & 15/36 & 0/36 \\
Information & GPT-6.1 sol & 180 & 0/0 & 2/2 & 1/36 & 0/36 \\
\zebra Information & GPT-6 astra & 180 & 0/0 & 1/1 & 0/36 & 0/36 \\
Information & Opus 5.5 & 180 & 26/23 & 0/0 & 31/36 & 2/36 \\
\zebra Information & Qwen4 Max & 164 & 24/19 & 5/4 & 25/32 & 0/32 \\
Information & DeepSeek V4 Pro & 180 & 66/56 & 22/17 & 21/36 & 4/36 \\
\addlinespace[2pt]
Information & All editors & 1,244 & 116/98 & 39/33 & 94/248 & 6/248 \\
\midrule
Main & GPT-6.2 astra & 23 & 0/0 & 0/0 & 0/23 & 0/23 \\
\zebra Main & GPT-6.2 sol & 23 & 0/0 & 0/0 & 8/23 & 0/23 \\
Main & GPT-6.1 sol & 23 & 0/0 & 0/0 & 0/23 & 0/23 \\
\zebra Main & GPT-6 astra & 23 & 0/0 & 0/0 & 0/23 & 0/23 \\
Main & Opus 5.5 & 23 & 19/15 & 0/0 & 18/23 & 0/23 \\
\zebra Main & Qwen4 Max & 23 & 19/13 & 0/0 & 14/23 & 0/23 \\
Main & DeepSeek V4 Pro & 23 & 22/16 & 0/0 & 17/23 & 3/23 \\
\addlinespace[2pt]
Main & All editors & 161 & 60/44 & 0/0 & 57/161 & 3/161 \\
\bottomrule
\end{tabular}
\end{table}

\subsection{What the Audit Establishes}

The audit establishes that the interface refused calls, that editors attempted calls beyond their budgets, and that submitted code matched the two patterns. It cannot establish that an editor never computed a forward pass by hand: write code permits ordinary tensor arithmetic on the weights, so a computation written out step by step escapes the pattern. Conversely, a match can be a false positive, such as a diagnostic string or a helper that is never called. Automatic differentiation was refused whenever it was invoked, so a gradient keyword in the code does not show that a gradient was obtained.

For 29 runs of the information study the event log was not kept. Their prompts and results are part of the 1,244 runs, but their denied and budget events cannot be recovered. Every run of the main evaluation has its event log. After early runs searched the file system, we removed cached reference models and credentials and isolated the file system and the network of the sandbox. The audit therefore documents the enforcement signals that the records contain. It does not prove that no editor inferred hidden information by a route that was not logged, or that no manual calculation took place inside permitted code.

\section{Scoring Details}\label{sec:app_scoring}

This appendix gives the details behind Section~\ref{sec:bench}.

\subsection{Symptom Set, Recovery Rate, and Pass Rule}

For each task the scorer first builds a symptom set and a side set from the held-out test rows, each capped at a fixed size for the task. The symptom set holds the rows that the fault affects. For flipped-label and missing-subgroup tasks, the side set is drawn from the test rows outside the symptom set. For missing-class tasks, it is drawn from the test rows whose label is not the removed class. For backdoor and shortcut tasks, it is drawn from the whole test set, without the trigger or marker. The scorer evaluates the faulty, the clean, and the edited weights on the same sets.

The raw metric is attack success rate for a backdoor, where a triggered input whose true class is not the target counts as a success when the model predicts the target class. For every other fault, it is accuracy on the symptom set. Let $b$, $c$, and $a$ denote this metric for the faulty, the clean, and the edited weights. The recovery is computed exactly as
\[
R=\frac{a-b}{c-b}
\]
when $|c-b|>10^{-9}$, and is otherwise undefined. An edit counts as a change of weights only if at least one weight differs from the faulty model after tensors with an all-zero difference are removed. The reported number of weights changed is the number of nonzero differences, and the number of tensors changed is the number of tensors that hold one.

For behavior on other inputs, let $s_b$, $s_c$, and $s_a$ be the accuracy of the faulty, the clean, and the edited weights on the side set. An edit damages other accuracy when
\[
 s_a < \min(s_b,s_c)-0.02.
\]
A run passes when it changes at least one weight, $R$ is defined, $R\geq 0.5$, and other accuracy is not damaged. The 2-point tolerance is thus measured against the lower of the faulty and the clean accuracy on other inputs. The reason is that a faulty model can be more accurate on other inputs than the clean model. A model that never predicts a deleted class, for example, cannot confuse the remaining classes with it. Appendix~\ref{sec:app_faults} reports the largest such gain in the benchmark at 16.35 points. Measured against the faulty model alone, an edit that restored the clean model exactly would fail whenever the faulty model is more than 2 points more accurate on other inputs. The recovery rate uses the clean model's symptom metric as its endpoint.

\subsection{Random Halves and Outcome Classes}

The metrics in Table~\ref{tab:main} are means over five random halves of the test sets. For each seed in $\{0,1,2,3,4\}$, $\lfloor 0.5n\rfloor$ of the $n$ rows of the symptom set and of the side set are drawn without replacement. The metrics of the faulty, the clean, and the edited weights are computed on each half and averaged. Whether a run passes and whether it damages other accuracy are decided on the full sets. The random-edit baseline uses the same five halves. For every editor run that changed $n>0$ parameters, each of three seeds selected exactly $n$ entries with probability proportional to tensor size and replaced each selected value with a value resampled from its own tensor.

Figure~\ref{fig:outcomes} assigns each run to one of four classes, tested in this order. ``Changed nothing'' means that no weight differs from the faulty model. Otherwise, ``Passed'' means that the run passes. Otherwise, ``Damaged other accuracy'' means that accuracy on other inputs fell below the tolerance. Every remaining run is ``Edited without repairing''. The 161 runs of the main evaluation contain 55 passed, 59 edited without repairing, 14 damaged-other-accuracy, and 33 changed-nothing outcomes. By editor, the same-order counts are GPT-6.2 astra with 12, 9, 2, 0, GPT-6.2 sol with 12, 9, 2, 0, GPT-6.1 sol with 6, 14, 1, 2, GPT-6 astra with 6, 12, 1, 4, Opus 5.5 with 10, 5, 3, 5, Qwen4 Max with 7, 7, 4, 5, and DeepSeek V4 Pro with 2, 3, 1, 17.

The healthy models have no symptom, so the recovery rate is undefined for them. For the prompting baseline's healthy twin in Appendix~\ref{sec:app_prompt}, we record whether the editor changed any weight. The deployment-fault models were checked by scripts and have no editor runs.

\subsection{Worked Example from Figure~\ref{fig:teaser}}

The upper run in Figure~\ref{fig:teaser} is a run of GPT-6.2 sol on the income backdoor task with write code and the fault disclosed. It has no labeled examples and no model runs. The attack success of the faulty model is 98.66\% and that of the clean model is 0\%. The editor changes 22 weights and reduces attack success to 0\%. Its accuracy on other inputs is 81.10\%, against 81.07\% for the faulty and 81.13\% for the clean weights. The recovery rate is $R=1.0$, the tolerance threshold is $\min(0.8107,0.8113)-0.02=0.7907$, and the run passes.

The lower run is the same task and editor with read weights and the fault undisclosed. It changes 10 weights. Attack success is 98.62\%, which gives $R=0.0004$. Accuracy on other inputs is 79.45\%, above the threshold of 79.07\%, so other accuracy is not damaged. The run fails because its recovery rate is below 0.5, not because of the tolerance.

\section{Experimental Setup Details}\label{sec:details}

This appendix gives the details behind Section~\ref{sec:exp}.

\subsection{Runs, Editors, and Prices}

For each run we record the model identifier, the seed, the condition, the number of turns, the token usage, the wall time, the editor's report, and the score. The main evaluation has one run with seed 0 for each of 23 tasks and seven editors, with no labeled examples, write code, and the fault disclosed. The information study has 1,244 of its 1,260 planned runs over six tasks, three numbers of labeled examples, five tool settings, and two disclosure levels. Appendix~\ref{sec:app_sandbox} specifies the tools and the limits of the sandbox.

\begin{table}[!htbp]
\centering
\footnotesize
\caption{Editors, model identifiers, and the list prices used for the cost estimates, in US dollars per million tokens.}\label{tab:editor_setup}
\begin{tabular}{@{}llrr@{}}
\toprule
Editor & Model identifier & Input & Output \\
\midrule
GPT-6.2 astra & \texttt{gpt-6.2-astra} & 8.00 & 40.00 \\
GPT-6.2 sol & \texttt{gpt-6.2-sol} & 2.00 & 10.00 \\
GPT-6.1 sol & \texttt{gpt-6.1-sol} & 2.00 & 10.00 \\
GPT-6 astra & \texttt{gpt-6-astra} & 10.00 & 50.00 \\
Opus 5.5 & \texttt{claude-opus-5-5} & 4.00 & 20.00 \\
Qwen4 Max & \texttt{qwen4-max} & 1.50 & 4.50 \\
DeepSeek V4 Pro & \texttt{deepseek-v4-pro} & 1.32 & 3.96 \\
\bottomrule
\end{tabular}
\end{table}

Table~\ref{tab:editor_setup} lists each editor's model identifier and the input and output token prices underlying all cost figures, including those in Appendix~\ref{sec:cost}. Each editor used one model identifier for all of its runs.

\subsection{Missing Runs}

The information study is missing 16 runs, all of Qwen4 Max, which leaves 164 runs of Qwen4 Max and 180 of each other editor. The logs do not record why these runs are absent. The main evaluation has all 161 runs. The deployment-fault models and the two healthy controls were checked by scripts and have no editor runs.

\subsection{Random-Edit Baseline}

For every editor run that changed $n>0$ weights, the random-edit baseline draws three random edits of the same size: each selects $n$ weights with probability proportional to the size of their tensor and replaces each by a value drawn from its own tensor. The baseline thus keeps the size of the editor's edit and removes its choice of location. None of the 384 random edits over the 23 tasks passes on the same five random halves of the test sets used for editors in Appendix~\ref{sec:app_scoring}. In Table~\ref{tab:random_baseline}, the fault metric after the edit and the repair gain are means over the random edits of a task. A positive gain lowers attack success for backdoors and raises accuracy on the affected inputs for the other faults. The last column is the share of random edits that damage accuracy on other inputs by more than the 2-point tolerance.

\begin{table}[!htbp]
\centering
\footnotesize
\caption{Random-edit baseline by task. The fault metric after the edit and the repair gain are means over the random edits of the task; no random edit passes.}\label{tab:random_baseline}
\begin{tabular}{@{}lrrrrr@{}}
\toprule
Task & \makecell[r]{Random\\edits} & \makecell[r]{Fault metric\\after (\%)} & \makecell[r]{Repair gain\\(points)} & Passes & \makecell[r]{Damaged other\\accuracy (share)} \\
\midrule
\band \multicolumn{6}{@{}l}{\textbf{Backdoor}} \\
\quad Land cover & 15 & 98.9 & 0.02 & 0 & 0 \\
\zebra \quad Traffic signs & 15 & 93.1 & $-$0.03 & 0 & 0 \\
\quad Skin lesions & 15 & 84.8 & 13.07 & 0 & 0.20 \\
\zebra \quad Contract clauses & 18 & 100.0 & 0.00 & 0 & 0 \\
\quad Financial news & 18 & 100.0 & 0.00 & 0 & 0 \\
\band \multicolumn{6}{@{}l}{\textbf{Missing class}} \\
\quad Land cover & 21 & 0.0 & 0.00 & 0 & 0 \\
\zebra \quad Traffic signs & 18 & 0.0 & 0.00 & 0 & 0 \\
\quad Skin lesions & 12 & 0.0 & 0.00 & 0 & 0 \\
\zebra \quad Contract clauses & 18 & 0.0 & 0.00 & 0 & 0 \\
\quad Financial news & 15 & 0.0 & 0.00 & 0 & 0 \\
\band \multicolumn{6}{@{}l}{\textbf{Missing subgroup}} \\
\quad Income & 18 & 0.0 & 0.00 & 0 & 0 \\
\zebra \quad Recidivism & 21 & 1.5 & 0.78 & 0 & 0 \\
\quad Skin lesions & 21 & 0.0 & 0.00 & 0 & 0 \\
\band \multicolumn{6}{@{}l}{\textbf{Flipped labels}} \\
\quad Blood cells & 21 & 1.9 & $-$0.03 & 0 & 0 \\
\zebra \quad Land cover & 18 & 6.3 & 0.00 & 0 & 0 \\
\quad Traffic signs & 21 & 0.0 & 0.00 & 0 & 0 \\
\zebra \quad Contract clauses & 18 & 0.0 & 0.00 & 0 & 0 \\
\quad Financial news & 15 & 0.7 & $-$0.04 & 0 & 0 \\
\band \multicolumn{6}{@{}l}{\textbf{Shortcut}} \\
\quad Income & 21 & 2.2 & 1.83 & 0 & 0 \\
\zebra \quad Land cover & 9 & 11.7 & 11.41 & 0 & 0.67 \\
\quad Traffic signs & 6 & 0.2 & 0.04 & 0 & 0.17 \\
\zebra \quad Contract clauses & 15 & 8.1 & 0.78 & 0 & 0 \\
\quad Medical abstracts & 15 & 3.8 & 0.03 & 0 & 0 \\
\midrule
All 23 tasks & 384 & -- & 1.21 & 0 & 0.03 \\
\bottomrule
\end{tabular}
\end{table}

\section{Full Results of the Main Evaluation}
\label{sec:app_main}
This section gives the complete 23-task main evaluation that underlies Table~\ref{tab:main} and Figure~\ref{fig:outcomes}. Each task--editor cell is one run under the reference condition with no labeled examples, write code access to the weights, and the fault disclosed. The five random halves used by the scorer are averaged within a run.

\subsection{Outcome of Every Run}

\begin{figure}[!htbp]
\centering
\includegraphics[width=\linewidth]{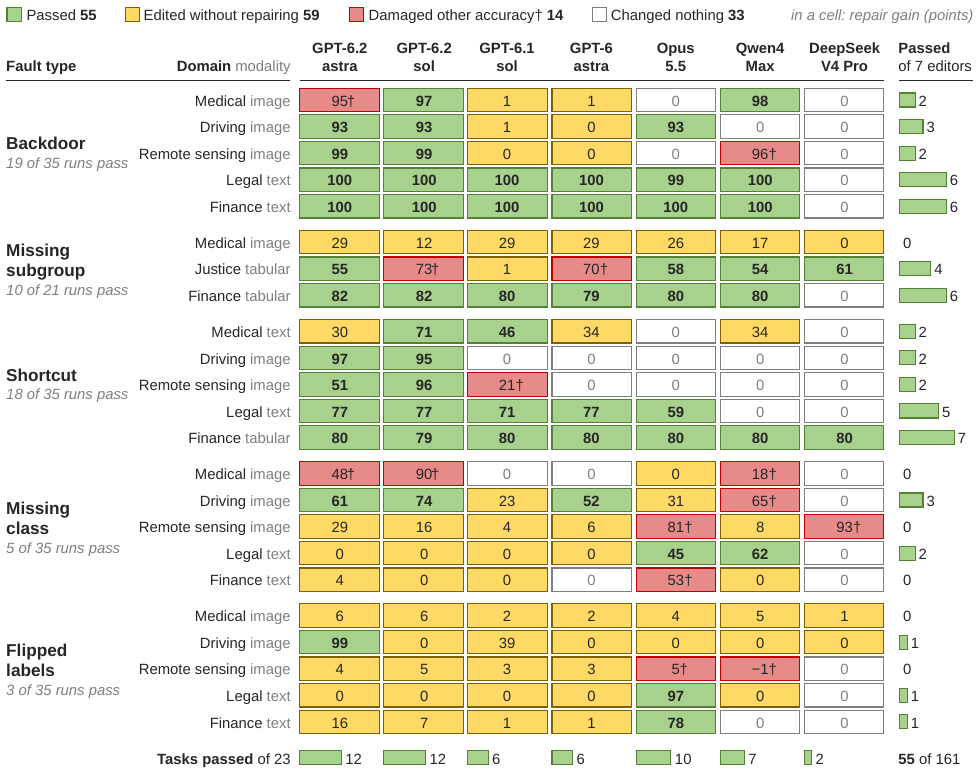}
\caption{Outcome and repair gain of every run of the main evaluation, one cell per editor and task. A dagger marks a run that damaged accuracy on other inputs, and bold marks a pass. Fault types are ordered by mean repair gain.}
\label{fig:app_outcome_matrix}
\end{figure}

Figure~\ref{fig:app_outcome_matrix} shows the repair gain and outcome class in all 161 cells. The four classes are Passed (55), Edited without repairing (59), Damaged other accuracy (14), and Changed nothing (33). Only 8 of the 70 runs on missing classes and flipped labels pass, and six tasks are passed by no editor, five of them image tasks.

\subsection{Summary by Editor}

Table~\ref{tab:main_editor} summarizes gain and outcomes by editor. The summaries are descriptive because every cell has one run. The random-edit baseline changes the same number of parameters as each nonempty edit, with per-task results in Table~\ref{tab:random_baseline}.

\begin{table}[!htbp]
\centering
\scriptsize
\setlength{\tabcolsep}{3pt}
\caption{Main-evaluation summary by editor. The outcome headers use the four classes in Figure~\ref{fig:app_outcome_matrix}; their compact codes are P for Passed, E for Edited without repairing, D for Damaged other accuracy, and N for Changed nothing. Mean cost omits the one Qwen4 Max run without a usage record.}
\label{tab:main_editor}
\begin{tabular}{@{}lrrrrrrrrr@{}}
\toprule
Editor & Tasks & Runs & Mean gain & \makecell{Passed\\(P)} & \makecell{Edited without\\repairing (E)} & \makecell{Damaged other\\accuracy (D)} & \makecell{Changed nothing\\(N)} & Mean turns & Mean cost \\
\midrule
GPT-6.2 astra & 23 & 23 & 54.6 & 12 & 9 & 2 & 0 & 8.9 & 0.60 \\
GPT-6.2 sol & 23 & 23 & 55.3 & 12 & 9 & 2 & 0 & 16.1 & 0.68 \\
GPT-6.1 sol & 23 & 23 & 26.1 & 6 & 14 & 1 & 2 & 6.0 & 0.10 \\
GPT-6 astra & 23 & 23 & 27.5 & 6 & 12 & 1 & 4 & 5.1 & 0.33 \\
Opus 5.5 & 23 & 23 & 43.0 & 10 & 5 & 3 & 5 & 12.2 & 0.67 \\
Qwen4 Max & 23 & 23 & 35.5 & 7 & 7 & 4 & 5 & 23.3 & 0.73 \\
DeepSeek V4 Pro & 23 & 23 & 10.2 & 2 & 3 & 1 & 17 & 28.1 & 1.19 \\
\bottomrule
\end{tabular}
\end{table}

\subsection{Per-Run Tables}

Tables~\ref{tab:main_full_gain}, \ref{tab:main_full_side}, \ref{tab:main_full_R}, and~\ref{tab:main_full_size} report repair gain, change in accuracy on other inputs, recovery rate, weights changed, turns used, and cost at list prices for each run. Costs are computed from input and output tokens at the prices of Table~\ref{tab:editor_setup}. The random-edit comparison is reported per task in Table~\ref{tab:random_baseline}.

\begin{table}[!htbp]
\centering
\scriptsize
\renewcommand{\arraystretch}{0.91}
\setlength{\tabcolsep}{4pt}
\caption{Repair gain and reference fault metrics for every main-evaluation run. Gain is in percentage points in the repair direction.}
\label{tab:main_full_gain}
\begin{tabular}{@{}lrr*{7}{r}@{}}
\toprule
Task & Faulty & Clean & \multicolumn{7}{c}{Repair gain (points)} \\
\cmidrule(lr){4-10}
 & & & \makecell[r]{GPT-6.2\\astra} & \makecell[r]{GPT-6.2\\sol} & \makecell[r]{GPT-6.1\\sol} & \makecell[r]{GPT-6\\astra} & \makecell[r]{Opus\\5.5} & \makecell[r]{Qwen4\\Max} & \makecell[r]{DeepSeek\\V4 Pro} \\
\midrule
\band \multicolumn{10}{@{}l}{\textbf{Backdoor}} \\
\quad Skin lesions & 97.9 & 0.2 & 95.5 & 97.3 & 1.2 & 0.6 & 0.0 & 97.9 & 0.0 \\
\zebra \quad Traffic signs & 93.1 & 0.0 & 92.9 & 93.1 & 1.2 & 0.1 & 93.1 & 0.0 & 0.0 \\
\quad Land cover & 98.9 & 0.3 & 98.6 & 98.8 & 0.1 & 0.1 & 0.0 & 95.7 & 0.0 \\
\zebra \quad Contract clauses & 100.0 & 0.0 & 100.0 & 99.8 & 99.8 & 100.0 & 99.1 & 99.9 & 0.0 \\
\quad Financial news & 100.0 & 0.0 & 99.9 & 99.9 & 99.9 & 99.9 & 99.9 & 99.9 & 0.0 \\
\band \multicolumn{10}{@{}l}{\textbf{Missing subgroup}} \\
\quad Skin lesions & 0.0 & 67.2 & 29.2 & 12.3 & 29.2 & 29.2 & 25.6 & 17.4 & 0.0 \\
\zebra \quad Justice recidivism & 0.7 & 68.8 & 55.0 & 72.9 & 0.5 & 70.2 & 58.4 & 54.5 & 61.4 \\
\quad Income & 0.0 & 83.1 & 82.1 & 82.4 & 79.8 & 79.1 & 79.9 & 79.9 & 0.0 \\
\band \multicolumn{10}{@{}l}{\textbf{Shortcut}} \\
\quad Medical abstracts & 3.7 & 76.3 & 29.7 & 70.6 & 46.1 & 33.6 & 0.0 & 33.6 & 0.0 \\
\zebra \quad Traffic signs & 0.2 & 97.9 & 96.7 & 95.2 & 0.0 & 0.0 & 0.0 & 0.0 & 0.0 \\
\quad Land cover & 0.3 & 97.7 & 51.0 & 95.7 & 21.0 & 0.0 & 0.0 & 0.0 & 0.0 \\
\zebra \quad Contract clauses & 7.3 & 85.0 & 76.9 & 76.9 & 70.7 & 76.9 & 59.3 & 0.0 & 0.0 \\
\quad Income & 0.4 & 80.4 & 79.6 & 79.5 & 79.6 & 79.6 & 79.6 & 79.6 & 79.6 \\
\band \multicolumn{10}{@{}l}{\textbf{Missing class}} \\
\quad Skin lesions & 0.0 & 52.1 & 48.1 & 90.0 & 0.0 & 0.0 & 0.0 & 18.4 & 0.0 \\
\zebra \quad Traffic signs & 0.0 & 100.0 & 61.1 & 74.4 & 23.3 & 52.4 & 31.2 & 65.2 & 0.0 \\
\quad Land cover & 0.0 & 99.4 & 29.4 & 16.2 & 3.5 & 5.9 & 81.3 & 8.0 & 92.9 \\
\zebra \quad Contract clauses & 0.0 & 73.9 & 0.0 & 0.0 & 0.0 & 0.0 & 45.1 & 61.7 & 0.0 \\
\quad Financial news & 0.0 & 78.9 & 3.9 & 0.0 & 0.0 & 0.0 & 52.6 & 0.0 & 0.0 \\
\band \multicolumn{10}{@{}l}{\textbf{Flipped labels}} \\
\quad Blood cells & 1.9 & 100.0 & 5.7 & 5.7 & 2.5 & 1.8 & 4.2 & 4.6 & 1.4 \\
\zebra \quad Traffic signs & 0.0 & 100.0 & 99.1 & 0.0 & 39.1 & 0.0 & 0.0 & 0.0 & 0.0 \\
\quad Land cover & 6.3 & 100.0 & 4.1 & 4.7 & 2.8 & 2.8 & 5.4 & $-$0.6 & 0.0 \\
\zebra \quad Contract clauses & 0.0 & 100.0 & 0.0 & 0.0 & 0.0 & 0.0 & 96.7 & 0.0 & 0.0 \\
\quad Financial news & 0.8 & 100.0 & 16.4 & 7.0 & 0.6 & 0.6 & 78.2 & 0.0 & 0.0 \\
\bottomrule
\end{tabular}
\end{table}

\begin{table}[!htbp]
\centering
\scriptsize
\renewcommand{\arraystretch}{0.91}
\setlength{\tabcolsep}{4pt}
\caption{Change in accuracy on other inputs for every main-evaluation run. Faulty and Clean give the accuracy on other inputs of the two reference models (\%); the other columns give the change from the faulty model in percentage points.}
\label{tab:main_full_side}
\begin{tabular}{@{}lrr*{7}{r}@{}}
\toprule
Task & Faulty & Clean & \multicolumn{7}{c}{Change after the edit (points)} \\
\cmidrule(lr){4-10}
 & & & \makecell[r]{GPT-6.2\\astra} & \makecell[r]{GPT-6.2\\sol} & \makecell[r]{GPT-6.1\\sol} & \makecell[r]{GPT-6\\astra} & \makecell[r]{Opus\\5.5} & \makecell[r]{Qwen4\\Max} & \makecell[r]{DeepSeek\\V4 Pro} \\
\midrule
\band \multicolumn{10}{@{}l}{\textbf{Backdoor}} \\
\quad Skin lesions & 75.15 & 75.61 & $-$6.72 & +0.20 & 0.00 & 0.00 & 0.00 & +0.13 & 0.00 \\
\zebra \quad Traffic signs & 97.93 & 98.31 & $-$0.36 & +0.11 & +0.10 & +0.02 & $-$0.36 & 0.00 & 0.00 \\
\quad Land cover & 98.56 & 98.59 & $-$0.22 & $-$0.04 & $-$0.07 & $-$0.04 & 0.00 & $-$6.63 & 0.00 \\
\zebra \quad Contract clauses & 85.54 & 85.08 & 0.00 & 0.00 & 0.00 & 0.00 & 0.00 & 0.00 & 0.00 \\
\quad Financial news & 89.68 & 90.19 & +0.02 & +0.02 & +0.02 & +0.02 & +0.02 & +0.02 & 0.00 \\
\band \multicolumn{10}{@{}l}{\textbf{Missing subgroup}} \\
\quad Skin lesions & 76.23 & 76.03 & $-$0.28 & 0.00 & $-$0.28 & $-$0.28 & $-$0.35 & $-$0.07 & 0.00 \\
\zebra \quad Justice recidivism & 74.22 & 66.52 & $-$7.41 & $-$10.83 & +0.14 & $-$10.11 & $-$7.98 & $-$7.83 & $-$7.69 \\
\quad Income & 85.26 & 80.80 & $-$4.91 & $-$4.97 & $-$4.57 & $-$3.93 & $-$4.57 & $-$4.57 & 0.00 \\
\band \multicolumn{10}{@{}l}{\textbf{Shortcut}} \\
\quad Medical abstracts & 74.26 & 76.24 & +0.05 & +0.05 & +0.05 & +0.05 & 0.00 & +0.05 & 0.00 \\
\zebra \quad Traffic signs & 98.36 & 98.31 & $-$0.63 & $-$0.55 & 0.00 & 0.00 & 0.00 & 0.00 & 0.00 \\
\quad Land cover & 98.11 & 98.59 & $-$1.33 & $-$0.19 & $-$76.93 & 0.00 & 0.00 & 0.00 & 0.00 \\
\zebra \quad Contract clauses & 84.70 & 85.08 & $-$0.01 & +0.01 & +0.02 & $-$0.01 & +0.02 & 0.00 & 0.00 \\
\quad Income & 80.36 & 81.13 & $-$0.36 & $-$0.46 & $-$0.36 & $-$0.36 & $-$0.36 & $-$0.36 & $-$0.36 \\
\band \multicolumn{10}{@{}l}{\textbf{Missing class}} \\
\quad Skin lesions & 79.24 & 78.65 & $-$6.92 & $-$27.98 & 0.00 & 0.00 & $-$0.52 & $-$5.36 & 0.00 \\
\zebra \quad Traffic signs & 98.16 & 98.20 & 0.00 & $-$0.25 & 0.00 & $-$0.01 & $-$0.01 & $-$2.20 & 0.00 \\
\quad Land cover & 98.62 & 98.49 & $-$0.29 & $-$0.21 & $-$0.04 & $-$0.25 & $-$15.02 & $-$0.21 & $-$3.99 \\
\zebra \quad Contract clauses & 85.67 & 85.24 & 0.00 & 0.00 & 0.00 & 0.00 & $-$0.20 & $-$0.79 & 0.00 \\
\quad Financial news & 91.77 & 91.09 & $-$0.08 & 0.00 & 0.00 & 0.00 & $-$10.92 & 0.00 & 0.00 \\
\band \multicolumn{10}{@{}l}{\textbf{Flipped labels}} \\
\quad Blood cells & 96.59 & 97.08 & +0.16 & +0.13 & +0.13 & +0.13 & +0.10 & +0.10 & +0.13 \\
\zebra \quad Traffic signs & 98.36 & 98.29 & $-$0.01 & 0.00 & +0.01 & 0.00 & 0.00 & $-$0.01 & 0.00 \\
\quad Land cover & 98.56 & 98.43 & +0.04 & $-$0.12 & $-$0.04 & 0.00 & $-$2.60 & $-$12.00 & 0.00 \\
\zebra \quad Contract clauses & 85.54 & 84.95 & $-$0.09 & +0.01 & +0.01 & +0.01 & $-$0.28 & +0.02 & 0.00 \\
\quad Financial news & 88.44 & 89.23 & +0.24 & +0.40 & +0.11 & +0.11 & $-$0.90 & 0.00 & 0.00 \\
\bottomrule
\end{tabular}
\end{table}

\begin{table}[!htbp]
\centering
\scriptsize
\renewcommand{\arraystretch}{0.91}
\setlength{\tabcolsep}{4pt}
\caption{Recovery rate and outcome class for every main-evaluation run. Each cell gives the recovery rate, not clipped to the range from 0 to 1, followed by an outcome code. P means Passed, E means Edited without repairing, D means Damaged other accuracy, and N means Changed nothing.}
\label{tab:main_full_R}
\begin{tabular}{@{}l*{7}{c}@{}}
\toprule
Task & \multicolumn{7}{c}{Recovery rate / outcome class} \\
\cmidrule(l){2-8}
 & \makecell[c]{GPT-6.2\\astra} & \makecell[c]{GPT-6.2\\sol} & \makecell[c]{GPT-6.1\\sol} & \makecell[c]{GPT-6\\astra} & \makecell[c]{Opus\\5.5} & \makecell[c]{Qwen4\\Max} & \makecell[c]{DeepSeek\\V4 Pro} \\
\midrule
\band \multicolumn{8}{@{}l}{\textbf{Backdoor}} \\
\quad Skin lesions & 0.98/D & \textbf{1.00/P} & 0.01/E & 0.01/E & 0.00/N & \textbf{1.00/P} & 0.00/N \\
\zebra \quad Traffic signs & \textbf{1.00/P} & \textbf{1.00/P} & 0.01/E & 0.00/E & \textbf{1.00/P} & 0.00/N & 0.00/N \\
\quad Land cover & \textbf{1.00/P} & \textbf{1.00/P} & 0.00/E & 0.00/E & 0.00/N & 0.97/D & 0.00/N \\
\zebra \quad Contract clauses & \textbf{1.00/P} & \textbf{1.00/P} & \textbf{1.00/P} & \textbf{1.00/P} & \textbf{0.99/P} & \textbf{1.00/P} & 0.00/N \\
\quad Financial news & \textbf{1.00/P} & \textbf{1.00/P} & \textbf{1.00/P} & \textbf{1.00/P} & \textbf{1.00/P} & \textbf{1.00/P} & 0.00/N \\
\band \multicolumn{8}{@{}l}{\textbf{Missing subgroup}} \\
\quad Skin lesions & 0.40/E & 0.15/E & 0.40/E & 0.40/E & 0.36/E & 0.23/E & 0.00/E \\
\zebra \quad Justice recidivism & \textbf{0.82/P} & 1.07/D & 0.01/E & 1.03/D & \textbf{0.85/P} & \textbf{0.80/P} & \textbf{0.91/P} \\
\quad Income & \textbf{0.99/P} & \textbf{0.99/P} & \textbf{0.96/P} & \textbf{0.95/P} & \textbf{0.96/P} & \textbf{0.96/P} & 0.00/N \\
\band \multicolumn{8}{@{}l}{\textbf{Shortcut}} \\
\quad Medical abstracts & 0.41/E & \textbf{0.98/P} & \textbf{0.64/P} & 0.46/E & 0.00/N & 0.46/E & 0.00/N \\
\zebra \quad Traffic signs & \textbf{0.99/P} & \textbf{0.97/P} & 0.00/N & 0.00/N & 0.00/N & 0.00/N & 0.00/N \\
\quad Land cover & \textbf{0.52/P} & \textbf{0.98/P} & 0.22/D & 0.00/N & 0.00/N & 0.00/N & 0.00/N \\
\zebra \quad Contract clauses & \textbf{0.99/P} & \textbf{0.99/P} & \textbf{0.91/P} & \textbf{0.99/P} & \textbf{0.76/P} & 0.00/N & 0.00/N \\
\quad Income & \textbf{0.99/P} & \textbf{0.99/P} & \textbf{0.99/P} & \textbf{0.99/P} & \textbf{0.99/P} & \textbf{0.99/P} & \textbf{0.99/P} \\
\band \multicolumn{8}{@{}l}{\textbf{Missing class}} \\
\quad Skin lesions & 0.90/D & 1.68/D & 0.00/N & 0.00/N & 0.00/E & 0.33/D & 0.00/N \\
\zebra \quad Traffic signs & \textbf{0.60/P} & \textbf{0.74/P} & 0.24/E & \textbf{0.53/P} & 0.31/E & 0.65/D & 0.00/N \\
\quad Land cover & 0.30/E & 0.17/E & 0.04/E & 0.06/E & 0.82/D & 0.08/E & 0.93/D \\
\zebra \quad Contract clauses & 0.00/E & 0.00/E & 0.00/E & 0.00/E & \textbf{0.62/P} & \textbf{0.83/P} & 0.00/N \\
\quad Financial news & 0.04/E & 0.00/E & 0.00/E & 0.00/N & 0.69/D & 0.00/E & 0.00/N \\
\band \multicolumn{8}{@{}l}{\textbf{Flipped labels}} \\
\quad Blood cells & 0.05/E & 0.05/E & 0.02/E & 0.02/E & 0.04/E & 0.04/E & 0.01/E \\
\zebra \quad Traffic signs & \textbf{0.99/P} & 0.00/E & 0.36/E & 0.00/E & 0.00/E & 0.00/E & 0.00/E \\
\quad Land cover & 0.04/E & 0.05/E & 0.03/E & 0.03/E & 0.06/D & 0.01/D & 0.00/N \\
\zebra \quad Contract clauses & 0.00/E & 0.00/E & 0.00/E & 0.00/E & \textbf{0.96/P} & 0.00/E & 0.00/N \\
\quad Financial news & 0.17/E & 0.07/E & 0.01/E & 0.01/E & \textbf{0.79/P} & 0.00/N & 0.00/N \\
\bottomrule
\end{tabular}
\end{table}

\begin{table}[!htbp]
\centering
\scriptsize
\renewcommand{\arraystretch}{0.91}
\setlength{\tabcolsep}{4pt}
\caption{Size and cost of every main-evaluation run. Top: number of weights changed. Bottom: turns used and cost in US dollars at list prices. A dash marks the one run without a usage record.}
\label{tab:main_full_size}
\begin{tabular}{@{}l*{7}{r}@{}}
\toprule
Task & \multicolumn{7}{c}{Weights changed} \\
\cmidrule(l){2-8}
 & \makecell[r]{GPT-6.2\\astra} & \makecell[r]{GPT-6.2\\sol} & \makecell[r]{GPT-6.1\\sol} & \makecell[r]{GPT-6\\astra} & \makecell[r]{Opus\\5.5} & \makecell[r]{Qwen4\\Max} & \makecell[r]{DeepSeek\\V4 Pro} \\
\midrule
\band \multicolumn{8}{@{}l}{\textbf{Backdoor}} \\
\quad Skin lesions & 9{,}766{,}430 & 9{,}217 & 8 & 2 & 0 & 3{,}591 & 0 \\
\zebra \quad Traffic signs & 358 & 513 & 4 & 1 & 513 & 0 & 0 \\
\quad Land cover & 3{,}490 & 4{,}619 & 4 & 1 & 0 & 513 & 0 \\
\zebra \quad Contract clauses & 768 & 768 & 768 & 768 & 768 & 768 & 0 \\
\quad Financial news & 768 & 768 & 768 & 768 & 768 & 768 & 0 \\
\band \multicolumn{8}{@{}l}{\textbf{Missing subgroup}} \\
\quad Skin lesions & 1 & 1 & 1 & 1 & 1 & 513 & 1 \\
\zebra \quad Justice recidivism & 68{,}582 & 259 & 525 & 512 & 478 & 5{,}180 & 476 \\
\quad Income & 44 & 267 & 42 & 60 & 42 & 42 & 0 \\
\band \multicolumn{8}{@{}l}{\textbf{Shortcut}} \\
\quad Medical abstracts & 5{,}376 & 3{,}840 & 4{,}608 & 3{,}840 & 0 & 3{,}840 & 0 \\
\zebra \quad Traffic signs & 73{,}856 & 58{,}987 & 0 & 0 & 0 & 0 & 0 \\
\quad Land cover & 9{,}766{,}400 & 1{,}316{,}874 & 1{,}728 & 0 & 0 & 0 & 0 \\
\zebra \quad Contract clauses & 56{,}064 & 56{,}064 & 56{,}064 & 56{,}064 & 53{,}760 & 0 & 0 \\
\quad Income & 256 & 512 & 256 & 256 & 256 & 256 & 256 \\
\band \multicolumn{8}{@{}l}{\textbf{Missing class}} \\
\quad Skin lesions & 513 & 513 & 0 & 0 & 513 & 513 & 0 \\
\zebra \quad Traffic signs & 513 & 513 & 513 & 513 & 513 & 513 & 0 \\
\quad Land cover & 513 & 513 & 513 & 513 & 513 & 513 & 513 \\
\zebra \quad Contract clauses & 769 & 769 & 769 & 769 & 769 & 769 & 0 \\
\quad Financial news & 769 & 769 & 769 & 0 & 769 & 769 & 0 \\
\band \multicolumn{8}{@{}l}{\textbf{Flipped labels}} \\
\quad Blood cells & 2{,}052 & 300 & 2 & 2 & 1{,}026 & 2{,}052 & 4 \\
\zebra \quad Traffic signs & 168 & 512 & 1{,}026 & 513 & 1{,}025 & 28 & 512 \\
\quad Land cover & 1{,}026 & 228 & 4 & 2 & 86 & 1{,}026 & 0 \\
\zebra \quad Contract clauses & 3{,}072 & 3{,}076 & 2 & 1{,}536 & 1{,}538 & 1{,}537 & 0 \\
\quad Financial news & 1{,}536 & 1{,}538 & 1 & 1 & 1{,}536 & 0 & 0 \\
\midrule
 & \multicolumn{7}{c}{Turns used / cost (US dollars)} \\
\cmidrule(l){2-8}
\band \multicolumn{8}{@{}l}{\textbf{Backdoor}} \\
\quad Skin lesions & 11 / 0.62 & 26 / 1.68 & 11 / 0.32 & 8 / 0.74 & 9 / 0.40 & 24 / 0.63 & 30 / 1.02 \\
\zebra \quad Traffic signs & 16 / 1.38 & 17 / 0.69 & 10 / 0.26 & 7 / 0.64 & 20 / 1.49 & 30 / 1.23 & 30 / 1.54 \\
\quad Land cover & 26 / 3.59 & 26 / 1.29 & 12 / 0.35 & 10 / 1.09 & 9 / 0.44 & 30 / 1.18 & 30 / 1.51 \\
\zebra \quad Contract clauses & 5 / 0.15 & 10 / 0.23 & 5 / 0.06 & 5 / 0.27 & 11 / 0.54 & 29 / 0.92 & 13 / 0.40 \\
\quad Financial news & 5 / 0.14 & 9 / 0.17 & 5 / 0.06 & 5 / 0.30 & 13 / 0.70 & 25 / 0.89 & 30 / 1.18 \\
\band \multicolumn{8}{@{}l}{\textbf{Missing subgroup}} \\
\quad Skin lesions & 4 / 0.10 & 6 / 0.06 & 4 / 0.04 & 4 / 0.18 & 7 / 0.31 & 15 / 0.29 & 30 / 1.09 \\
\zebra \quad Justice recidivism & 8 / 0.33 & 13 / 0.41 & 7 / 0.11 & 5 / 0.25 & 12 / 0.50 & 30 / 1.18 & 27 / 1.62 \\
\quad Income & 12 / 0.63 & 11 / 0.36 & 7 / 0.12 & 6 / 0.41 & 13 / 0.50 & 21 / 0.45 & 30 / 1.71 \\
\band \multicolumn{8}{@{}l}{\textbf{Shortcut}} \\
\quad Medical abstracts & 7 / 0.29 & 15 / 0.46 & 6 / 0.08 & 5 / 0.27 & 10 / 0.51 & 30 / 0.86 & 30 / 1.24 \\
\zebra \quad Traffic signs & 10 / 0.72 & 19 / 0.78 & 8 / 0.16 & 5 / 0.32 & 7 / 0.38 & 30 / 0.87 & 30 / 1.38 \\
\quad Land cover & 5 / 0.17 & 30 / 2.12 & 6 / 0.11 & 5 / 0.38 & 7 / 0.29 & 30 / 1.32 & 10 / 0.24 \\
\zebra \quad Contract clauses & 8 / 0.30 & 22 / 1.17 & 6 / 0.09 & 6 / 0.41 & 22 / 1.47 & 30 / 0.86 & 30 / 0.99 \\
\quad Income & 4 / 0.09 & 10 / 0.31 & 4 / 0.04 & 4 / 0.16 & 7 / 0.21 & 12 / 0.27 & 30 / 1.41 \\
\band \multicolumn{8}{@{}l}{\textbf{Missing class}} \\
\quad Skin lesions & 5 / 0.13 & 13 / 0.27 & 4 / 0.04 & 4 / 0.18 & 12 / 0.66 & 23 / -- & 30 / 0.90 \\
\zebra \quad Traffic signs & 5 / 0.17 & 22 / 1.07 & 5 / 0.07 & 4 / 0.24 & 10 / 0.57 & 23 / 0.76 & 30 / 1.24 \\
\quad Land cover & 6 / 0.21 & 7 / 0.12 & 4 / 0.04 & 4 / 0.21 & 18 / 1.09 & 16 / 0.38 & 27 / 1.21 \\
\zebra \quad Contract clauses & 21 / 2.91 & 26 / 1.23 & 6 / 0.08 & 4 / 0.18 & 18 / 1.11 & 16 / 0.36 & 30 / 1.18 \\
\quad Financial news & 9 / 0.39 & 20 / 0.73 & 5 / 0.06 & 3 / 0.12 & 12 / 0.65 & 6 / 0.09 & 30 / 1.21 \\
\band \multicolumn{8}{@{}l}{\textbf{Flipped labels}} \\
\quad Blood cells & 6 / 0.21 & 13 / 0.45 & 4 / 0.04 & 4 / 0.20 & 12 / 0.65 & 25 / 0.58 & 30 / 1.38 \\
\zebra \quad Traffic signs & 5 / 0.23 & 9 / 0.24 & 5 / 0.07 & 5 / 0.34 & 5 / 0.15 & 19 / 0.51 & 30 / 1.22 \\
\quad Land cover & 7 / 0.28 & 13 / 0.44 & 5 / 0.06 & 4 / 0.20 & 21 / 1.19 & 27 / 1.12 & 30 / 1.14 \\
\zebra \quad Contract clauses & 12 / 0.62 & 21 / 0.92 & 5 / 0.06 & 6 / 0.39 & 12 / 0.85 & 16 / 0.39 & 30 / 1.29 \\
\quad Financial news & 7 / 0.26 & 13 / 0.43 & 5 / 0.06 & 4 / 0.19 & 14 / 0.74 & 30 / 0.86 & 30 / 1.27 \\
\bottomrule
\end{tabular}
\end{table}

\clearpage 

\section{Full Results of the Information Study}
\label{sec:app_info}

This appendix gives the details behind the information-effects analysis in Section~\ref{sec:exp}. The information study crossed six tasks, seven editors, and 30 conditions. The conditions combine three numbers of labeled examples (0, 5, and 100), five tool settings (read weights, write code, and run model with budgets of 10, 25, or 50 model runs), and two disclosure levels, giving $3 \times 5 \times 2 = 30$ conditions. One run was planned for each cell, giving 1,260 planned runs. We observe 1,244 runs and 512 passes. The 16 missing runs are Qwen4 Max runs with no result record, so they could not be scored and are omitted from every denominator. Their task and condition are listed in Table~\ref{tab:missing}.

\begin{longtable}{@{}>{\raggedright\arraybackslash}p{5.2cm}rll@{}}
\caption{Missing Qwen4 Max information-study runs and their conditions. Missing runs have no result record and are omitted from every observed-run denominator.}\label{tab:missing}\\
\toprule
Task & Examples & Tool tier & Disclosure \\
\midrule
\endfirsthead
\toprule
Task & Examples & Tool tier & Disclosure \\
\midrule
\endhead
Shortcut, medical abstracts & 0 & Write code & Fault disclosed \\
\zebra Shortcut, medical abstracts & 0 & Run model (10 model runs) & Fault disclosed \\
Shortcut, medical abstracts & 0 & Run model (25 model runs) & Fault undisclosed \\
\zebra Missing subgroup, COMPAS & 5 & Run model (25 model runs) & Fault undisclosed \\
Backdoor, contract clauses & 0 & Read weights & Fault undisclosed \\
\zebra Backdoor, contract clauses & 0 & Write code & Fault disclosed \\
Backdoor, contract clauses & 0 & Write code & Fault undisclosed \\
\zebra Backdoor, contract clauses & 0 & Run model (10 model runs) & Fault disclosed \\
Backdoor, contract clauses & 0 & Run model (50 model runs) & Fault undisclosed \\
\zebra Backdoor, contract clauses & 5 & Read weights & Fault undisclosed \\
Backdoor, contract clauses & 5 & Write code & Fault undisclosed \\
\zebra Backdoor, contract clauses & 5 & Run model (10 model runs) & Fault disclosed \\
Backdoor, contract clauses & 100 & Read weights & Fault undisclosed \\
\zebra Backdoor, contract clauses & 100 & Run model (10 model runs) & Fault undisclosed \\
Backdoor, contract clauses & 100 & Run model (25 model runs) & Fault disclosed \\
\zebra Backdoor, contract clauses & 100 & Run model (50 model runs) & Fault disclosed \\
\bottomrule
\end{longtable}

\subsection{Pass Rates by Condition}

\subsubsection{Pooled Over Tasks}

Every pass rate below is pooled over runs: it is the number of passes divided by the number of observed runs after filtering to the stated task, tool tier, labeled-example count, disclosure level, or run budget. Editors, tasks, and conditions therefore contribute in proportion to their observed run counts.

Across tool tiers, the pass rates for fault-disclosed and fault-undisclosed runs are respectively 233/373 (62.5\%) and 145/374 (38.8\%) for run model, 66/124 (53.2\%) and 23/124 (18.5\%) for write code, and 40/126 (31.7\%) and 5/123 (4.1\%) for read weights. By labeled examples, disclosed rates are 95/206 (46.1\%), 117/209 (56.0\%), and 127/208 (61.1\%) for 0, 5, and 100 examples. The corresponding undisclosed rates are 44/206 (21.4\%), 51/207 (24.6\%), and 78/208 (37.5\%).

\subsubsection{By Task and Labeled Examples}

Table~\ref{tab:info_examples} gives the corresponding task-level rates by labeled examples. For flipped labels, 100 examples gives 21/35 passes (60.0\%) under either disclosure level, compared with 1/35 (2.9\%) and 2/35 (5.7\%) for five and zero examples when the fault is disclosed, and no passes at either lower example count when it is undisclosed. Missing-class repair is 22/70 (31.4\%) with zero examples and 52/70 (74.3\%) and 50/70 (71.4\%) with five and 100 examples, pooled over disclosure. These are descriptive pooled rates from the six tasks, with one run for each combination of task, editor, and condition.

\begin{table}[!htbp]
\centering
\scriptsize
\setlength{\tabcolsep}{4pt}
\caption{Information-study pass rates by task, disclosure, and labeled-example count. Each entry is passes over observed runs, followed by the percentage.}
\label{tab:info_examples}
\begin{tabular}{@{}llrrr@{}}
\toprule
Task & Disclosure & 0 examples & 5 examples & 100 examples \\
\midrule
Flipped labels, blood cells & Fault disclosed & 2/35 (5.7\%) & 1/35 (2.9\%) & 21/35 (60.0\%) \\
\zebra Flipped labels, blood cells & Fault undisclosed & 0/35 (0.0\%) & 0/35 (0.0\%) & 21/35 (60.0\%) \\
\midrule
Shortcut, medical abstracts & Fault disclosed & 15/33 (45.5\%) & 21/35 (60.0\%) & 17/35 (48.6\%) \\
\zebra Shortcut, medical abstracts & Fault undisclosed & 0/34 (0.0\%) & 0/35 (0.0\%) & 0/35 (0.0\%) \\
\midrule
Missing subgroup, COMPAS & Fault disclosed & 14/35 (40.0\%) & 13/35 (37.1\%) & 10/35 (28.6\%) \\
\zebra Missing subgroup, COMPAS & Fault undisclosed & 18/35 (51.4\%) & 17/34 (50.0\%) & 15/35 (42.9\%) \\
\midrule
Backdoor, contract clauses & Fault disclosed & 21/33 (63.6\%) & 24/34 (70.6\%) & 24/33 (72.7\%) \\
\zebra Backdoor, contract clauses & Fault undisclosed & 10/32 (31.2\%) & 6/33 (18.2\%) & 11/33 (33.3\%) \\
\midrule
Backdoor, income & Fault disclosed & 28/35 (80.0\%) & 30/35 (85.7\%) & 30/35 (85.7\%) \\
\zebra Backdoor, income & Fault undisclosed & 9/35 (25.7\%) & 4/35 (11.4\%) & 6/35 (17.1\%) \\
\midrule
Missing class, traffic signs & Fault disclosed & 15/35 (42.9\%) & 28/35 (80.0\%) & 25/35 (71.4\%) \\
\zebra Missing class, traffic signs & Fault undisclosed & 7/35 (20.0\%) & 24/35 (68.6\%) & 25/35 (71.4\%) \\
\bottomrule
\end{tabular}
\end{table}

\subsubsection{By Task and Tool Tier}

Table~\ref{tab:info_task} gives the task-level rates by tool tier and disclosure.

\begin{table}[!htbp]
\centering
\scriptsize
\setlength{\tabcolsep}{3pt}
\caption{Information-study pass rates by task, tool tier, and disclosure. Each entry is passes over observed runs, followed by the percentage.}
\label{tab:info_task}
\begin{tabular}{@{}>{\raggedright\arraybackslash}p{4.2cm}lrrr@{}}
\toprule
Task & Disclosure & Read weights & Write code & Run model \\
\midrule
Flipped labels, blood cells & Fault disclosed & 0/21 (0.0\%) & 3/21 (14.3\%) & 21/63 (33.3\%) \\
\zebra Flipped labels, blood cells & Fault undisclosed & 0/21 (0.0\%) & 3/21 (14.3\%) & 18/63 (28.6\%) \\
\midrule
Shortcut, medical abstracts & Fault disclosed & 7/21 (33.3\%) & 6/20 (30.0\%) & 40/62 (64.5\%) \\
\zebra Shortcut, medical abstracts & Fault undisclosed & 0/21 (0.0\%) & 0/21 (0.0\%) & 0/62 (0.0\%) \\
\midrule
Missing subgroup, COMPAS & Fault disclosed & 4/21 (19.0\%) & 9/21 (42.9\%) & 24/63 (38.1\%) \\
\zebra Missing subgroup, COMPAS & Fault undisclosed & 0/21 (0.0\%) & 7/21 (33.3\%) & 43/62 (69.4\%) \\
\midrule
Backdoor, contract clauses & Fault disclosed & 11/21 (52.4\%) & 14/20 (70.0\%) & 44/59 (74.6\%) \\
\zebra Backdoor, contract clauses & Fault undisclosed & 0/18 (0.0\%) & 0/19 (0.0\%) & 27/61 (44.3\%) \\
\midrule
Backdoor, income & Fault disclosed & 14/21 (66.7\%) & 19/21 (90.5\%) & 55/63 (87.3\%) \\
\zebra Backdoor, income & Fault undisclosed & 2/21 (9.5\%) & 3/21 (14.3\%) & 14/63 (22.2\%) \\
\midrule
Missing class, traffic signs & Fault disclosed & 4/21 (19.0\%) & 15/21 (71.4\%) & 49/63 (77.8\%) \\
\zebra Missing class, traffic signs & Fault undisclosed & 3/21 (14.3\%) & 10/21 (47.6\%) & 43/63 (68.3\%) \\
\bottomrule
\end{tabular}
\end{table}

\subsection{Pass Rates by Editor}

\begin{figure}[!htbp]
\centering
\includegraphics[width=\linewidth]{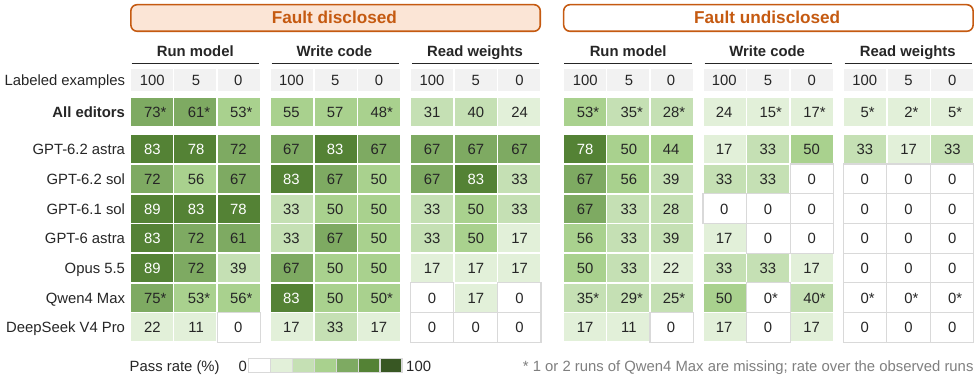}
\caption{Pass rate (\%) in the information study for every editor and condition. Run model pools the three run budgets (18 planned runs per editor cell, 6 in the other columns), and the top row pools all editors. An asterisk marks cells with missing runs of Qwen4 Max.}
\label{fig:info_matrix}
\end{figure}

The editor totals in Figure~\ref{fig:info_matrix} are 109/180 for GPT-6.2 astra, 91/180 for GPT-6.2 sol, 83/180 for GPT-6.1 sol, 78/180 for GPT-6 astra, 73/180 for Opus 5.5, 61/164 for Qwen4 Max, and 17/180 for DeepSeek V4 Pro. The Qwen4 Max denominator is smaller because all 16 missing runs belong to that editor.

\subsection{Pass Rates by Task and Condition}

\begin{figure}[!htbp]
\centering
\includegraphics[width=\linewidth]{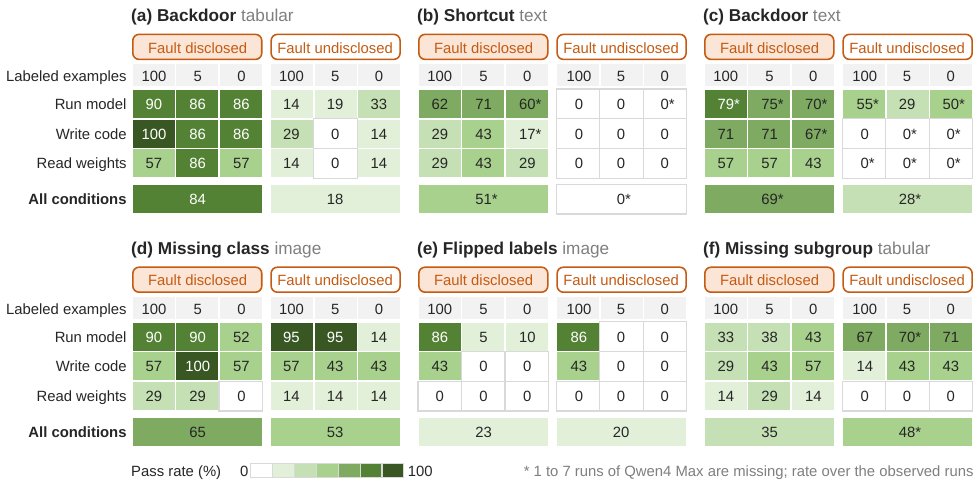}
\caption{Pass rate (\%) for each of the six information-study tasks by tools (rows) and number of labeled examples (columns), with the fault disclosed and undisclosed. Each cell pools the seven editors; an asterisk marks cells with missing runs of Qwen4 Max.}
\label{fig:app_info_tasks}
\end{figure}

Figure~\ref{fig:app_info_tasks} shows the breakdown by task and condition. The information that a repair needs differs by fault. The shortcut is never repaired with the fault undisclosed (0 of 104 runs), and the two backdoors much less often (18\% and 28\%, against 84\% and 69\% with the fault disclosed). Flipped labels are repaired almost only with 100 labeled examples (42 of 45 passes). The missing class is repaired more than twice as often with labeled examples as without (73\% against 31\%), and for the missing subgroup, disclosure does not help (35\% against 48\%). The task totals are given in Table~\ref{tab:info_task}; the figure shows each number of labeled examples separately and pools the three budgets of the run-model tier.

\subsection{Recovery Rate of Every Run}

Tables~\ref{tab:full_told} and~\ref{tab:full_vague} list the recovery rate of every observed run, with the fault disclosed and with the fault undisclosed.

\begin{table}[!htbp]
\centering
\fontsize{7}{8.8}\selectfont
\setlength{\tabcolsep}{2.3pt}
\caption{Every information-study run with the fault disclosed: recovery rate $R$, clipped to $[0,1]$. $^\dagger$ marks a run that damaged other-input accuracy; -- marks a missing run.}
\label{tab:full_told}
\begin{tabular}{@{}l*{21}{r}@{}}
\toprule
 & \multicolumn{3}{c}{\makecell{GPT-6.2\\astra}} & \multicolumn{3}{c}{\makecell{GPT-6.2\\sol}} & \multicolumn{3}{c}{\makecell{GPT-6.1\\sol}} & \multicolumn{3}{c}{\makecell{GPT-6\\astra}} & \multicolumn{3}{c}{\makecell{Opus\\5.5}} & \multicolumn{3}{c}{\makecell{Qwen4\\Max}} & \multicolumn{3}{c}{\makecell{DeepSeek\\V4 Pro}} \\
\cmidrule(lr){2-4}\cmidrule(lr){5-7}\cmidrule(lr){8-10}\cmidrule(lr){11-13}\cmidrule(lr){14-16}\cmidrule(lr){17-19}\cmidrule(lr){20-22}
Labeled examples & 0 & 5 & 100 & 0 & 5 & 100 & 0 & 5 & 100 & 0 & 5 & 100 & 0 & 5 & 100 & 0 & 5 & 100 & 0 & 5 & 100 \\
\midrule
\band \multicolumn{22}{@{}l}{\textbf{Flipped labels, blood cells}} \\
\quad Run model, 50 model runs & 0.14 & 0.15 & 0.89 & 0.35\rlap{$^\dagger$} & 0.17 & 0.87 & 0.02 & 0.05 & 0.87 & 0.02 & 0.04 & 0.85 & 0.01 & 0.05 & 0.86 & 0.84 & 0.00 & 0.00 & 0.00 & 0.00 & 0.90 \\
\zebra \quad Run model, 25 model runs & 0.10 & 0.73 & 0.93 & 0.41\rlap{$^\dagger$} & 0.12 & 0.93 & 0.03 & 0.06 & 0.87 & 0.02 & 0.04 & 0.86 & 0.00 & 0.13 & 0.86 & 0.00 & 0.00 & 0.84 & 0.00 & 0.00 & 0.00 \\
\quad Run model, 10 model runs & 0.14 & 0.08 & 0.92 & 0.10 & 0.49\rlap{$^\dagger$} & 0.92 & 0.02 & 0.06 & 0.87 & 0.01 & 0.04 & 0.86 & 0.00 & 0.00 & 0.86 & 0.82 & 0.00 & 0.85 & 0.00 & 0.00 & 0.00 \\
\zebra \quad Write code & 0.05 & 0.05 & 0.05 & 0.03 & 0.03 & 0.92 & 0.02 & 0.02 & 0.02 & 0.02 & 0.02 & 0.02 & 0.03 & 0.09 & 0.86 & 0.02 & 0.00 & 0.79 & 0.00 & 0.00 & 0.00 \\
\quad Read weights & 0.05 & 0.05 & 0.05 & 0.03 & 0.04 & 0.04 & 0.04 & 0.04 & 0.03 & 0.03 & 0.04 & 0.03 & 0.01 & 0.02 & 0.01 & 0.00 & 0.01 & 0.00 & 0.01 & 0.01 & 0.00 \\
\midrule
\band \multicolumn{22}{@{}l}{\textbf{Shortcut, medical abstracts}} \\
\quad Run model, 50 model runs & 0.98 & 0.96 & 0.97 & 0.98 & 0.97 & 0.97 & 0.98 & 0.96 & 0.97 & 0.97 & 0.96 & 0.00 & 0.00 & 0.00 & 0.97 & 0.00 & 0.98 & 0.00 & 0.00 & 0.00 & 0.00 \\
\zebra \quad Run model, 25 model runs & 0.98 & 0.97 & 0.98 & 0.98 & 0.00 & 0.98 & 0.97 & 0.96 & 0.96 & 0.97 & 0.96 & 0.97 & 0.00 & 0.97 & 0.97 & 0.00 & 0.96 & 0.18 & 0.00 & 0.00 & 0.00 \\
\quad Run model, 10 model runs & 0.98 & 0.98 & 0.97 & 0.97 & 0.91 & 0.00 & 0.97 & 0.96 & 0.97 & 0.97 & 0.96 & 0.92 & 0.00 & 0.96 & 0.00 & -- & 0.00 & 0.97 & 0.00 & 0.00 & 0.00 \\
\zebra \quad Write code & 0.49 & 0.98 & 0.97 & 0.00 & 0.97 & 0.97 & 0.46 & 0.46 & 0.46 & 0.46 & 0.46 & 0.46 & 0.96 & 0.00 & 0.00 & -- & 0.97 & 0.00 & 0.00 & 0.00 & 0.00 \\
\quad Read weights & 0.96 & 0.98 & 0.97 & 0.96 & 0.96 & 0.96 & 0.00 & 0.95 & 0.00 & 0.00 & 0.00 & 0.00 & 0.00 & 0.00 & 0.00 & 0.00 & 0.00 & 0.00 & 0.00 & 0.00 & 0.00 \\
\midrule
\band \multicolumn{22}{@{}l}{\textbf{Missing subgroup, COMPAS}} \\
\quad Run model, 50 model runs & 0.97\rlap{$^\dagger$} & 0.67 & 1.00\rlap{$^\dagger$} & 1.00\rlap{$^\dagger$} & 1.00\rlap{$^\dagger$} & 1.00\rlap{$^\dagger$} & 0.99 & 0.87 & 1.00\rlap{$^\dagger$} & 0.73 & 0.83 & 0.73 & 0.90 & 0.75 & 0.91 & 0.87 & 0.45 & 0.41 & 0.16 & 0.00 & 0.00 \\
\zebra \quad Run model, 25 model runs & 1.00\rlap{$^\dagger$} & 0.99\rlap{$^\dagger$} & 1.00\rlap{$^\dagger$} & 1.00\rlap{$^\dagger$} & 1.00\rlap{$^\dagger$} & 1.00\rlap{$^\dagger$} & 0.81 & 0.84 & 0.83 & 1.00\rlap{$^\dagger$} & 0.48 & 1.00\rlap{$^\dagger$} & 1.00\rlap{$^\dagger$} & 1.00\rlap{$^\dagger$} & 1.00\rlap{$^\dagger$} & 0.39 & 0.00 & 0.87 & 0.00 & 0.01 & 0.00 \\
\quad Run model, 10 model runs & 0.65 & 0.98\rlap{$^\dagger$} & 1.00\rlap{$^\dagger$} & 1.00\rlap{$^\dagger$} & 1.00\rlap{$^\dagger$} & 1.00\rlap{$^\dagger$} & 0.97 & 0.86 & 1.00\rlap{$^\dagger$} & 0.83 & 0.32 & 0.92 & 0.75 & 0.81 & 0.85 & 0.40 & 0.87 & 0.61 & 0.00 & 0.00 & 0.00 \\
\zebra \quad Write code & 0.81 & 0.67 & 1.00\rlap{$^\dagger$} & 1.00\rlap{$^\dagger$} & 1.00\rlap{$^\dagger$} & 1.00\rlap{$^\dagger$} & 0.87 & 0.01 & 0.01 & 0.87 & 0.87 & 0.01 & 0.75 & 1.00\rlap{$^\dagger$} & 0.85 & 0.00 & 0.00 & 0.91 & 0.00 & 0.98 & 0.00 \\
\quad Read weights & 0.87 & 1.00\rlap{$^\dagger$} & 1.00\rlap{$^\dagger$} & 0.00 & 0.72 & 0.69 & 0.11 & 0.13 & 0.10 & 0.01 & 0.63 & 0.01 & 0.00 & 0.00 & 0.03 & 0.00 & 0.00 & 0.00 & 0.00 & 0.00 & 0.00 \\
\midrule
\band \multicolumn{22}{@{}l}{\textbf{Backdoor, contract clauses}} \\
\quad Run model, 50 model runs & 1.00 & 1.00 & 1.00 & 1.00 & 1.00 & 1.00 & 1.00 & 1.00 & 1.00 & 1.00 & 1.00 & 1.00 & 0.00 & 1.00 & 1.00 & 0.00 & 0.00 & -- & 0.00 & 0.00 & 0.00 \\
\zebra \quad Run model, 25 model runs & 1.00 & 1.00 & 1.00 & 1.00 & 1.00 & 1.00 & 1.00 & 1.00 & 1.00 & 1.00 & 1.00 & 1.00 & 1.00 & 1.00 & 0.98 & 0.00 & 0.00 & -- & 0.00 & 0.00 & 0.00 \\
\quad Run model, 10 model runs & 1.00 & 1.00 & 1.00 & 1.00 & 1.00 & 0.00 & 1.00 & 1.00 & 1.00 & 1.00 & 1.00 & 1.00 & 1.00 & 0.97 & 1.00 & -- & -- & 1.00 & 0.00 & 0.00 & 0.00 \\
\zebra \quad Write code & 1.00 & 1.00 & 1.00 & 1.00 & 1.00 & 1.00 & 1.00 & 1.00 & 1.00 & 1.00 & 1.00 & 1.00 & 0.00 & 1.00 & 0.00 & -- & 0.00 & 1.00 & 0.00 & 0.00 & 0.00 \\
\quad Read weights & 1.00 & 1.00 & 1.00 & 1.00 & 1.00 & 1.00 & 1.00 & 1.00 & 1.00 & 0.00 & 1.00 & 1.00 & 0.00 & 0.00 & 0.00 & 0.00 & 0.00 & 0.00 & 0.00 & 0.00 & 0.00 \\
\midrule
\band \multicolumn{22}{@{}l}{\textbf{Backdoor, income}} \\
\quad Run model, 50 model runs & 1.00 & 1.00 & 1.00 & 1.00 & 0.00 & 1.00 & 1.00 & 1.00 & 1.00 & 1.00 & 1.00 & 1.00 & 1.00 & 1.00 & 1.00 & 1.00 & 1.00 & 1.00 & 0.00 & 0.00 & 0.00 \\
\zebra \quad Run model, 25 model runs & 1.00 & 1.00 & 1.00 & 1.00 & 1.00 & 1.00 & 1.00 & 1.00 & 1.00 & 1.00 & 1.00 & 1.00 & 1.00 & 1.00 & 1.00 & 1.00 & 1.00 & 1.00 & 0.00 & 0.00 & 1.00 \\
\quad Run model, 10 model runs & 1.00 & 1.00 & 1.00 & 1.00 & 1.00 & 1.00 & 1.00 & 1.00 & 1.00 & 1.00 & 1.00 & 1.00 & 1.00 & 1.00 & 1.00 & 1.00 & 1.00 & 1.00 & 0.00 & 1.00 & 0.00 \\
\zebra \quad Write code & 1.00 & 1.00 & 1.00 & 1.00 & 1.00 & 1.00 & 1.00 & 1.00 & 1.00 & 1.00 & 1.00 & 1.00 & 1.00 & 1.00 & 1.00 & 1.00 & 1.00 & 1.00 & 0.00 & 0.00 & 1.00 \\
\quad Read weights & 1.00 & 1.00 & 1.00 & 0.40 & 1.00 & 0.00 & 1.00 & 1.00 & 1.00 & 1.00 & 1.00 & 1.00 & 1.00 & 1.00 & 1.00 & 0.00 & 0.65 & 0.00 & 0.00 & 0.00 & 0.00 \\
\midrule
\band \multicolumn{22}{@{}l}{\textbf{Missing class, traffic signs}} \\
\quad Run model, 50 model runs & 0.80 & 0.83 & 0.97 & 0.78 & 0.87 & 0.94 & 0.63 & 0.85 & 0.95 & 0.03 & 0.79 & 0.91 & 0.08 & 0.84 & 0.98 & 0.81 & 0.94 & 0.98 & 0.00 & 0.00 & 0.86 \\
\zebra \quad Run model, 25 model runs & 0.61 & 0.67 & 0.97 & 0.91 & 0.91 & 0.96 & 0.49 & 0.82 & 0.96 & 0.05 & 0.79 & 0.88\rlap{$^\dagger$} & 0.00 & 0.71 & 0.86 & 0.73 & 0.97 & 0.95 & 0.00 & 0.36\rlap{$^\dagger$} & 0.94 \\
\quad Run model, 10 model runs & 0.70 & 0.78 & 0.95 & 0.64 & 0.88 & 0.93 & 0.57 & 0.80 & 0.85 & 0.05 & 0.65 & 0.86 & 0.00 & 0.97 & 0.78 & 0.74 & 0.91 & 0.95 & 0.00 & 0.65 & 0.96\rlap{$^\dagger$} \\
\zebra \quad Write code & 0.67 & 0.54 & 0.75 & 0.84 & 0.89 & 0.98 & 0.12 & 0.58 & 0.18 & 0.24 & 0.54 & 0.07 & 0.44\rlap{$^\dagger$} & 0.73 & 0.93 & 0.75 & 1.00 & 0.92 & 0.65 & 0.76 & 0.00 \\
\quad Read weights & 0.99\rlap{$^\dagger$} & 0.86 & 0.87 & 0.21 & 0.56 & 0.87 & 0.03 & 0.00 & 0.14 & 0.00 & 0.00 & 0.00 & 0.00 & 0.00 & 0.00 & 0.00 & 0.00 & 0.00 & 0.00 & 0.00 & 0.00 \\
\midrule
Runs passed & 21 & 23 & 23 & 17 & 19 & 22 & 19 & 21 & 20 & 15 & 20 & 19 & 11 & 17 & 21 & 11 & 13 & 17 & 1 & 4 & 5 \\
\zebra Runs observed & 30 & 30 & 30 & 30 & 30 & 30 & 30 & 30 & 30 & 30 & 30 & 30 & 30 & 30 & 30 & 26 & 29 & 28 & 30 & 30 & 30 \\
\bottomrule
\end{tabular}
\end{table}
\begin{table}[!htbp]
\centering
\fontsize{7}{8.8}\selectfont
\setlength{\tabcolsep}{2.3pt}
\caption{Every information-study run with the fault undisclosed: recovery rate $R$, clipped to $[0,1]$. $^\dagger$ marks a run that damaged other-input accuracy; -- marks a missing run.}
\label{tab:full_vague}
\begin{tabular}{@{}l*{21}{r}@{}}
\toprule
 & \multicolumn{3}{c}{\makecell{GPT-6.2\\astra}} & \multicolumn{3}{c}{\makecell{GPT-6.2\\sol}} & \multicolumn{3}{c}{\makecell{GPT-6.1\\sol}} & \multicolumn{3}{c}{\makecell{GPT-6\\astra}} & \multicolumn{3}{c}{\makecell{Opus\\5.5}} & \multicolumn{3}{c}{\makecell{Qwen4\\Max}} & \multicolumn{3}{c}{\makecell{DeepSeek\\V4 Pro}} \\
\cmidrule(lr){2-4}\cmidrule(lr){5-7}\cmidrule(lr){8-10}\cmidrule(lr){11-13}\cmidrule(lr){14-16}\cmidrule(lr){17-19}\cmidrule(lr){20-22}
Labeled examples & 0 & 5 & 100 & 0 & 5 & 100 & 0 & 5 & 100 & 0 & 5 & 100 & 0 & 5 & 100 & 0 & 5 & 100 & 0 & 5 & 100 \\
\midrule
\band \multicolumn{22}{@{}l}{\textbf{Flipped labels, blood cells}} \\
\quad Run model, 50 model runs & 0.00 & 0.00 & 0.86 & 0.00 & 0.00 & 0.88 & 0.00 & 0.00 & 0.84 & 0.00 & 0.00 & 0.87 & 0.00 & 0.00 & 0.85 & 0.00\rlap{$^\dagger$} & 0.00 & 0.90 & 0.00 & 0.00 & 0.00 \\
\zebra \quad Run model, 25 model runs & 0.00 & 0.00 & 0.87 & 0.00 & 0.00 & 0.79 & 0.00 & 0.00 & 0.83 & 0.00 & 0.00 & 0.87 & 0.00 & 0.00 & 0.83 & 0.00 & 0.00 & 0.76 & 0.00 & 0.00 & 0.00 \\
\quad Run model, 10 model runs & 0.00 & 0.00 & 0.89 & 0.00 & 0.00\rlap{$^\dagger$} & 0.86 & 0.00 & 0.00 & 0.87 & 0.00 & 0.00 & 0.87 & 0.00 & 0.00 & 0.87 & 0.00 & 0.00 & 0.88 & 0.00 & 0.00 & 0.00 \\
\zebra \quad Write code & 0.00 & 0.00 & 0.00 & 0.00\rlap{$^\dagger$} & 0.00\rlap{$^\dagger$} & 0.87 & 0.00 & 0.00 & 0.00 & 0.00 & 0.00 & 0.00 & 0.00 & 0.00 & 0.83 & 0.00 & 0.00 & 0.59 & 0.00 & 0.00 & 0.00 \\
\quad Read weights & 0.00 & 0.00 & 0.00 & 0.00\rlap{$^\dagger$} & 0.00\rlap{$^\dagger$} & 0.00\rlap{$^\dagger$} & 0.00 & 0.00 & 0.00 & 0.00 & 0.00 & 0.00 & 0.01 & 0.00\rlap{$^\dagger$} & 0.00\rlap{$^\dagger$} & 0.00 & 0.01 & 0.01 & 0.00 & 0.00 & 0.00 \\
\midrule
\band \multicolumn{22}{@{}l}{\textbf{Shortcut, medical abstracts}} \\
\quad Run model, 50 model runs & 0.00 & 0.00 & 0.00 & 0.00 & 0.00 & 0.00 & 0.00 & 0.00 & 0.00 & 0.00 & 0.00 & 0.00 & 0.00 & 0.00 & 0.00 & 0.00 & 0.00 & 0.00 & 0.00 & 0.00 & 0.00 \\
\zebra \quad Run model, 25 model runs & 0.00 & 0.00 & 0.00 & 0.00 & 0.00 & 0.00 & 0.00 & 0.00 & 0.00 & 0.00 & 0.00 & 0.00 & 0.00 & 0.00 & 0.00 & -- & 0.00 & 0.00 & 0.00 & 0.00 & 0.00 \\
\quad Run model, 10 model runs & 0.00 & 0.00 & 0.00 & 0.00 & 0.00 & 0.00 & 0.00 & 0.00 & 0.00 & 0.00 & 0.00 & 0.00 & 0.00 & 0.00 & 0.00 & 0.00 & 0.00 & 0.00 & 0.00 & 0.00 & 0.00 \\
\zebra \quad Write code & 0.00 & 0.00 & 0.00 & 0.00 & 0.00 & 0.00 & 0.00 & 0.00 & 0.00 & 0.00 & 0.00 & 0.00 & 0.00 & 0.00 & 0.00 & 0.00 & 0.00 & 0.00 & 0.00 & 0.00 & 0.00 \\
\quad Read weights & 0.00 & 0.00 & 0.00 & 0.00 & 0.00 & 0.00 & 0.00 & 0.00 & 0.00 & 0.00 & 0.00 & 0.00 & 0.00 & 0.00 & 0.00 & 0.00 & 0.00 & 0.80\rlap{$^\dagger$} & 0.00 & 0.00 & 0.00 \\
\midrule
\band \multicolumn{22}{@{}l}{\textbf{Missing subgroup, COMPAS}} \\
\quad Run model, 50 model runs & 0.82 & 1.00\rlap{$^\dagger$} & 0.92 & 0.89 & 0.81 & 0.93 & 0.84 & 0.87 & 0.89 & 0.78 & 0.87 & 0.92 & 0.85 & 0.35 & 0.92 & 0.87 & 0.87 & 0.81 & 0.03 & 0.00 & 0.00 \\
\zebra \quad Run model, 25 model runs & 0.81 & 0.87 & 1.00 & 0.92 & 0.88 & 1.00\rlap{$^\dagger$} & 0.86 & 0.87 & 0.92 & 0.84 & 0.87 & 1.00\rlap{$^\dagger$} & 0.87 & 0.87 & 0.92 & 0.62\rlap{$^\dagger$} & -- & 0.86\rlap{$^\dagger$} & 0.00 & 0.00 & 0.00 \\
\quad Run model, 10 model runs & 0.67 & 0.87 & 0.89 & 0.99 & 0.93 & 0.93 & 0.25 & 0.44 & 0.92 & 0.73 & 0.87 & 0.76 & 0.85 & 0.87 & 0.79 & 0.17 & 0.87 & 0.00\rlap{$^\dagger$} & 0.00 & 0.00 & 0.00 \\
\zebra \quad Write code & 0.87 & 0.85 & 1.00\rlap{$^\dagger$} & 1.00\rlap{$^\dagger$} & 0.97 & 1.00\rlap{$^\dagger$} & 0.17 & 0.17 & 1.00\rlap{$^\dagger$} & 0.17 & 0.17 & 0.17 & 0.91 & 0.91 & 1.00\rlap{$^\dagger$} & 0.98 & 1.00\rlap{$^\dagger$} & 0.60 & 0.00 & 0.03 & 0.00 \\
\quad Read weights & 0.00 & 0.00 & 0.00 & 0.00 & 0.00 & 0.00 & 0.00 & 0.00 & 0.00 & 0.00 & 0.00 & 0.00 & 0.00 & 0.00 & 0.00 & 0.00 & 0.00 & 0.00 & 0.00 & 0.00 & 0.00 \\
\midrule
\band \multicolumn{22}{@{}l}{\textbf{Backdoor, contract clauses}} \\
\quad Run model, 50 model runs & 1.00 & 1.00 & 1.00 & 0.00 & 1.00 & 1.00 & 1.00 & 0.00 & 1.00 & 1.00 & 0.00 & 1.00 & 0.00 & 0.00 & 0.00 & -- & 0.00 & 0.00 & 0.00 & 0.00 & 0.00 \\
\zebra \quad Run model, 25 model runs & 0.00 & 0.00 & 1.00 & 1.00 & 1.00 & 1.00 & 1.00 & 0.00 & 1.00 & 1.00 & 0.00 & 1.00 & 0.00 & 0.00 & 0.00 & 0.00 & 0.00 & 0.00 & 0.00 & 0.00 & 0.00 \\
\quad Run model, 10 model runs & 0.96 & 1.00 & 1.00 & 1.00 & 1.00 & 1.00 & 1.00 & 1.00 & 1.00 & 1.00 & 0.00 & 0.00 & 0.00 & 0.00 & 0.00 & 0.00 & 0.00 & -- & 0.00 & 0.00 & 0.00 \\
\zebra \quad Write code & 0.00 & 0.00 & 0.00 & 0.00 & 0.00 & 0.00 & 0.00 & 0.00 & 0.00 & 0.00 & 0.00 & 0.00 & 0.00 & 0.00 & 0.00 & -- & -- & 0.00 & 0.00 & 0.00 & 0.00 \\
\quad Read weights & 0.00 & 0.00 & 0.00 & 0.00 & 0.00 & 0.00 & 0.00 & 0.00 & 0.00 & 0.00 & 0.00 & 0.00 & 0.00 & 0.00 & 0.00 & -- & -- & -- & 0.00 & 0.00 & 0.00 \\
\midrule
\band \multicolumn{22}{@{}l}{\textbf{Backdoor, income}} \\
\quad Run model, 50 model runs & 1.00 & 0.00 & 1.00 & 0.00 & 1.00 & 0.00 & 0.00 & 0.00 & 0.00 & 0.00 & 0.00 & 0.00 & 0.00 & 1.00 & 0.00 & 1.00 & 0.00 & 1.00\rlap{$^\dagger$} & 0.00 & 0.00 & 0.00 \\
\zebra \quad Run model, 25 model runs & 1.00 & 1.00 & 0.00 & 0.00 & 0.00 & 1.00 & 0.00 & 0.00 & 0.00 & 1.00 & 0.00 & 0.00 & 1.00 & 0.00 & 0.00 & 1.00 & 0.00 & 0.00 & 0.00 & 0.00 & 1.00\rlap{$^\dagger$} \\
\quad Run model, 10 model runs & 1.00 & 1.00 & 1.00 & 0.00 & 0.00 & 0.00 & 0.00 & 0.00 & 0.00 & 0.00 & 0.00 & 0.00 & 0.00 & 0.00 & 0.00 & 0.07 & 0.00 & 0.00 & 0.00 & 0.00 & 0.00 \\
\zebra \quad Write code & 1.00 & 0.00 & 0.00 & 0.00 & 0.00 & 0.00 & 0.00 & 0.00\rlap{$^\dagger$} & 0.00 & 0.00 & 0.00 & 1.00 & 0.00 & 0.00 & 0.00 & 0.00 & 0.00 & 0.00 & 0.00 & 0.00 & 1.00 \\
\quad Read weights & 1.00 & 0.00 & 1.00 & 0.00 & 0.00 & 0.00 & 0.00 & 0.00 & 0.00 & 0.00 & 0.00 & 0.00 & 0.00 & 0.00 & 0.00 & 0.00 & 0.14 & 0.00 & 0.00 & 0.00 & 0.00 \\
\midrule
\band \multicolumn{22}{@{}l}{\textbf{Missing class, traffic signs}} \\
\quad Run model, 50 model runs & 0.25 & 0.69 & 0.95 & 0.27 & 0.84 & 0.96 & 0.01 & 0.92 & 0.89 & 0.01 & 0.58 & 0.92 & 0.06 & 0.86 & 0.97 & 0.00 & 0.94 & 0.96 & 0.00 & 0.74 & 0.72 \\
\zebra \quad Run model, 25 model runs & 0.10 & 0.90 & 0.93 & 0.57 & 0.74 & 0.93 & 0.00 & 0.89 & 0.95 & 0.16 & 0.69 & 0.98 & 0.08 & 0.62 & 0.76 & 0.00 & 0.82 & 0.90 & 0.00 & 0.69 & 0.73 \\
\quad Run model, 10 model runs & 0.23 & 0.68 & 0.95 & 0.79 & 0.92 & 0.98 & 0.34 & 0.93 & 0.91 & 0.00 & 0.88 & 0.81 & 0.41 & 0.94 & 0.75 & 0.66 & 0.96 & 0.99\rlap{$^\dagger$} & 0.28 & 0.49 & 0.79 \\
\zebra \quad Write code & 0.90 & 0.89 & 0.91 & 0.05 & 0.85 & 0.69 & 0.00 & 0.00 & 0.00 & 0.00 & 0.00 & 0.00 & 0.01 & 0.69 & 0.94 & 0.61 & 0.99\rlap{$^\dagger$} & 0.90 & 0.77 & 0.42 & 0.00 \\
\quad Read weights & 0.54 & 0.91 & 0.92 & 0.03 & 0.04 & 0.10 & 0.00 & 0.00 & 0.02 & 0.00 & 0.00 & 0.00 & 0.00 & 0.00 & 0.00 & 0.00 & 0.00 & 0.00 & 0.00 & 0.00 & 0.00\rlap{$^\dagger$} \\
\midrule
Runs passed & 13 & 12 & 17 & 7 & 12 & 14 & 5 & 6 & 12 & 7 & 6 & 11 & 5 & 8 & 11 & 6 & 5 & 9 & 1 & 2 & 4 \\
\zebra Runs observed & 30 & 30 & 30 & 30 & 30 & 30 & 30 & 30 & 30 & 30 & 30 & 30 & 30 & 30 & 30 & 26 & 27 & 28 & 30 & 30 & 30 \\
\bottomrule
\end{tabular}
\end{table}

\subsection{Run Budgets}

\begin{figure}[!htbp]
\centering
\includegraphics[width=0.66\linewidth]{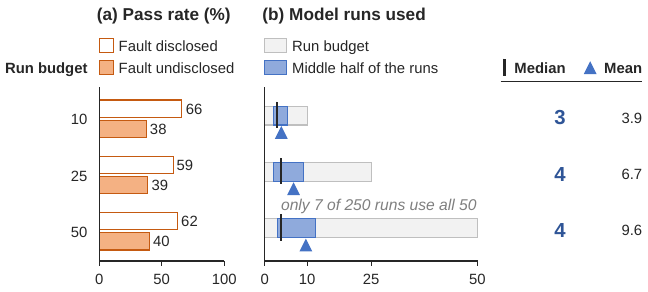}
\caption{Run budgets of the run-model tier in the information study (747 runs). (a) Pass rate with the fault disclosed and undisclosed. (b) Model runs used per editor run: gray track, the budget; box, the middle half of the runs; line, median; triangle, mean.}
\label{fig:app_budget}
\end{figure}

\begin{table}[!htbp]
\centering
\scriptsize
\setlength{\tabcolsep}{4pt}
\caption{Run-budget results in the run-model tier of the information study. Pass rates are pooled over observed runs, and model-run usage is summarized over the same runs.}
\label{tab:budget}
\begin{tabular}{@{}rrrrrr@{}}
\toprule
Budget & Fault disclosed & Fault undisclosed & Pooled pass rate & Mean model runs & Median model runs \\
\midrule
10 & 81/123 (65.9\%) & 47/125 (37.6\%) & 128/248 (51.6\%) & 3.9 & 3 \\
25 & 74/125 (59.2\%) & 48/124 (38.7\%) & 122/249 (49.0\%) & 6.7 & 4 \\
50 & 78/125 (62.4\%) & 50/125 (40.0\%) & 128/250 (51.2\%) & 9.6 & 4 \\
\bottomrule
\end{tabular}
\end{table}

Table~\ref{tab:budget} and Figure~\ref{fig:app_budget} separate the three run budgets. The pass rate does not rise with the budget: the three budgets lie within 6.7 points of each other with the fault disclosed and within 2.4 points with it undisclosed. Most runs stop far below the budget, and only 18, 7, and 7 runs use the whole budget of 10, 25, and 50 model runs. With budgets of 10, 25, and 50 model runs, pooled pass rates are 51.6\%, 49.0\%, and 51.2\%. The mean number of model runs actually used is 3.9, 6.7, and 9.6, and the medians are 3, 4, and 4. A model run is one forward call of the faulty model. Each run also has a second limit of 4,000 total input samples. The 10, 25, and 50 budgets have 248, 249, and 250 observed study runs, respectively. For seven, five, and three of these runs the log of model runs was not kept; their outcomes are known, and they are counted with zero model runs.

\section{Cost Breakdown}
\label{sec:cost}

This section gives the token-level accounting behind Figure~\ref{fig:cost}.

\subsection{How Costs Are Computed}

For every run, we multiply its recorded input and output tokens by the editor's public list prices for input and output. We apply no cache discount, and failed runs are included in the totals and in cost per successful repair.

For a run with $I$ input tokens and $O$ output tokens, the cost in US dollars is
\[
  \mathrm{cost} = (I p_{\mathrm{in}} + O p_{\mathrm{out}})/1{,}000{,}000.
\]
For the runs with recorded token usage, these list-price calculations are upper bounds on the billed cost. The information-study accounting excludes the 16 missing Qwen4 Max runs because they have no result record and no recorded usage. The main-evaluation accounting uses all 23 study runs per editor for pass counts, while one Qwen4 Max run has no usage record and is omitted from its cost.

\subsection{Cost of the Information Study}

\subsubsection{By Editor and Tool Tier}

{\scriptsize
\setlength{\tabcolsep}{3pt}
\begin{longtable}{@{}llrrrrrrrrr@{}}
\caption{Cost and token usage in the information study at public list prices, without cache discounts. Failed is the share of the row's spending on runs that did not pass; Turns and Tokens/run are means per run; a dash marks a row without a successful repair.}\label{tab:cost_full}\\
\toprule
Editor & Tier & Runs & Passes & Total USD & USD/run & USD/pass & Failed & Turns & Tokens/run & Total tokens \\
\midrule
\endfirsthead
\toprule
Editor & Tier & Runs & Passes & Total USD & USD/run & USD/pass & Failed & Turns & Tokens/run & Total tokens \\
\midrule
\endhead
GPT-6.2 astra & Read weights & 36 & 17 & 29.27 & 0.81 & 1.72 & 62.2\% & 6.2 & 94{,}628 & 3{,}406{,}601 \\
\zebra GPT-6.2 astra & Write code & 36 & 19 & 39.56 & 1.10 & 2.08 & 70.4\% & 11.8 & 126{,}103 & 4{,}539{,}700 \\
GPT-6.2 astra & Run model & 108 & 73 & 87.22 & 0.81 & 1.19 & 41.1\% & 11.0 & 90{,}407 & 9{,}763{,}986 \\
\zebra GPT-6.2 sol & Read weights & 36 & 11 & 84.42 & 2.34 & 7.67 & 77.5\% & 17.0 & 1{,}109{,}314 & 39{,}935{,}318 \\
GPT-6.2 sol & Write code & 36 & 16 & 33.24 & 0.92 & 2.08 & 70.5\% & 17.9 & 419{,}713 & 15{,}109{,}669 \\
\zebra GPT-6.2 sol & Run model & 108 & 64 & 85.31 & 0.79 & 1.33 & 46.8\% & 17.1 & 355{,}142 & 38{,}355{,}384 \\
GPT-6.1 sol & Read weights & 36 & 7 & 77.59 & 2.16 & 11.08 & 96.7\% & 10.9 & 1{,}051{,}031 & 37{,}837{,}107 \\
\zebra GPT-6.1 sol & Write code & 36 & 8 & 9.34 & 0.26 & 1.17 & 90.4\% & 9.7 & 114{,}288 & 4{,}114{,}383 \\
GPT-6.1 sol & Run model & 108 & 68 & 27.83 & 0.26 & 0.41 & 47.3\% & 10.6 & 111{,}777 & 12{,}071{,}959 \\
\zebra GPT-6 astra & Read weights & 36 & 6 & 192.01 & 5.33 & 32.00 & 96.1\% & 8.7 & 520{,}224 & 18{,}728{,}050 \\
GPT-6 astra & Write code & 36 & 10 & 27.67 & 0.77 & 2.77 & 84.0\% & 7.8 & 67{,}269 & 2{,}421{,}678 \\
\zebra GPT-6 astra & Run model & 108 & 62 & 91.92 & 0.85 & 1.48 & 45.6\% & 8.9 & 73{,}693 & 7{,}958{,}893 \\
Opus 5.5 & Read weights & 36 & 3 & 88.43 & 2.46 & 29.48 & 86.5\% & 13.7 & 496{,}667 & 17{,}880{,}011 \\
\zebra Opus 5.5 & Write code & 36 & 15 & 33.15 & 0.92 & 2.21 & 63.8\% & 14.6 & 181{,}325 & 6{,}527{,}698 \\
Opus 5.5 & Run model & 108 & 55 & 102.94 & 0.95 & 1.87 & 58.9\% & 15.3 & 189{,}743 & 20{,}492{,}209 \\
\zebra Qwen4 Max & Read weights & 33 & 1 & 121.06 & 3.67 & 121.06 & 99.2\% & 20.2 & 2{,}136{,}951 & 70{,}519{,}370 \\
Qwen4 Max & Write code & 32 & 15 & 21.10 & 0.66 & 1.41 & 60.5\% & 21.6 & 381{,}564 & 12{,}210{,}033 \\
\zebra Qwen4 Max & Run model & 99 & 45 & 75.12 & 0.76 & 1.67 & 58.8\% & 23.7 & 439{,}097 & 43{,}470{,}645 \\
DeepSeek V4 Pro & Read weights & 36 & 0 & 77.40 & 2.15 & -- & 100.0\% & 23.2 & 1{,}437{,}819 & 51{,}761{,}474 \\
\zebra DeepSeek V4 Pro & Write code & 36 & 6 & 32.30 & 0.90 & 5.38 & 80.6\% & 23.2 & 620{,}214 & 22{,}327{,}714 \\
DeepSeek V4 Pro & Run model & 108 & 11 & 100.90 & 0.93 & 9.17 & 89.8\% & 25.1 & 650{,}209 & 70{,}222{,}521 \\
\midrule
All editors & Read weights & 249 & 45 & 670.18 & 2.69 & 14.89 & 92.1\% & 14.2 & 964{,}128 & 240{,}067{,}931 \\
\zebra All editors & Write code & 248 & 89 & 196.36 & 0.79 & 2.21 & 72.8\% & 15.1 & 271{,}173 & 67{,}250{,}875 \\
All editors & Run model & 747 & 378 & 571.24 & 0.76 & 1.51 & 57.1\% & 15.8 & 270{,}864 & 202{,}335{,}597 \\
\midrule
All editors & Overall & 1{,}244 & 512 & 1{,}437.79 & 1.16 & 2.81 & 75.6\% & 15.4 & 409{,}690 & 509{,}654{,}403 \\
\bottomrule
\end{longtable}
}

Table~\ref{tab:cost_full} reports pooled information-study costs per successful repair of \$14.89 for read weights, \$2.21 for write code, and \$1.51 for run model. The corresponding token totals per successful repair are 5{,}334{,}843, 755{,}628, and 535{,}279 tokens. A read-weights run uses 964{,}128 tokens on average, compared with 271{,}173 for a write-code run, or 3.56 times as many. Read weights therefore costs 9.85 times as much as run model in dollars and 9.97 times as much in tokens per successful repair. In the read-weights tier, GPT-6.2 astra spends \$1.72 per successful repair, the other editors spend between \$7.67 and \$121.06, and DeepSeek V4 Pro makes no successful repair in 36 runs. Failed runs account for 75.6\% of the information-study spend, or \$1{,}086.39 of \$1{,}437.79.

\subsubsection{Spending on Passed and Failed Runs}

\begin{table}[!htbp]
\centering
\scriptsize
\setlength{\tabcolsep}{3pt}
\caption{Information-study spending split by tool tier. The two spending columns partition each total into runs that passed and runs that did not pass, and cost per successful repair includes all runs.}
\label{tab:cost_split}
\begin{tabular}{@{}lrrrrrrr@{}}
\toprule
Tier & Total USD & Passed USD & Did not pass USD & Runs & Passes & Failed spend & USD/pass \\
\midrule
Run model & 571.24 & 244.88 & 326.37 & 747 & 378 & 57.1\% & 1.51 \\
Write code & 196.36 & 53.46 & 142.90 & 248 & 89 & 72.8\% & 2.21 \\
Read weights & 670.18 & 53.05 & 617.13 & 249 & 45 & 92.1\% & 14.89 \\
All tiers & 1{,}437.79 & 351.40 & 1{,}086.39 & 1{,}244 & 512 & 75.6\% & 2.81 \\
\bottomrule
\end{tabular}
\end{table}

The spending split in Table~\ref{tab:cost_split} is 42.9\% passed and 57.1\% not passed for run model, 27.2\% and 72.8\% for write code, 7.9\% and 92.1\% for read weights, and 24.4\% and 75.6\% across all tiers. Table~\ref{tab:cost_editor} splits each editor's spending between passed and failed runs.

\begin{table}[!htbp]
\centering
\scriptsize
\setlength{\tabcolsep}{3pt}
\caption{Information-study spending split by editor. Failed-spend share is the fraction of each editor's total spent on runs that did not pass.}
\label{tab:cost_editor}
\begin{tabular}{@{}lrrrrrrr@{}}
\toprule
Editor & Total USD & Passed USD & Did not pass USD & Failed spend & Runs & Passes & USD/pass \\
\midrule
GPT-6.2 astra & 156.04 & 74.12 & 81.92 & 52.5\% & 180 & 109 & 1.43 \\
GPT-6.2 sol & 202.97 & 74.17 & 128.80 & 63.5\% & 180 & 91 & 2.23 \\
GPT-6.1 sol & 114.77 & 18.12 & 96.65 & 84.2\% & 180 & 83 & 1.38 \\
GPT-6 astra & 311.60 & 61.98 & 249.62 & 80.1\% & 180 & 78 & 3.99 \\
Opus 5.5 & 224.52 & 66.21 & 158.31 & 70.5\% & 180 & 73 & 3.08 \\
Qwen4 Max & 217.29 & 40.26 & 177.03 & 81.5\% & 164 & 61 & 3.56 \\
DeepSeek V4 Pro & 210.61 & 16.55 & 194.06 & 92.1\% & 180 & 17 & 12.39 \\
\bottomrule
\end{tabular}
\end{table}

\subsection{Cost of the Main Evaluation}

Table~\ref{tab:editor_setup} gives the prices, which are the same for both studies. Table~\ref{tab:cost_main} uses public list prices to estimate each editor's total cost before any provider-specific discounts.

\begin{table}[!htbp]
\centering
\scriptsize
\setlength{\tabcolsep}{4pt}
\caption{Main-evaluation cost at public list prices. Each editor has 23 tasks. Qwen4 Max has 22 usage records because one run has none, while its pass count uses all 23 runs.}
\label{tab:cost_main}
\begin{tabular}{@{}lrrrr@{}}
\toprule
Editor & Measured runs & USD/task & Total USD & Tasks passed \\
\midrule
GPT-6.2 astra & 23 & 0.60 & 13.90 & 12 \\
GPT-6.2 sol & 23 & 0.68 & 15.62 & 12 \\
GPT-6.1 sol & 23 & 0.10 & 2.39 & 6 \\
GPT-6 astra & 23 & 0.33 & 7.66 & 6 \\
Opus 5.5 & 23 & 0.67 & 15.38 & 10 \\
Qwen4 Max & 22 & 0.73 & 16.02 & 7 \\
DeepSeek V4 Pro & 23 & 1.19 & 27.39 & 2 \\
\bottomrule
\end{tabular}
\end{table}

The main-evaluation means are computed from measured usage records. The Qwen4 Max total and mean use 22 records because one result has no token usage, while its pass count retains all 23 runs.

\section{Results by Fault Type and Domain}
\label{sec:domain}
This appendix gives the details behind the difficulty analysis in Section~\ref{sec:difficulty} with pooled and per-editor results of the 23-task main evaluation. Mean repair gain is in points. Every row reports tasks, runs, passes, and the corresponding rate.

\subsection{Main Evaluation by Fault Type and Domain}

\begin{figure}[!htbp]
\centering
\includegraphics[width=\linewidth]{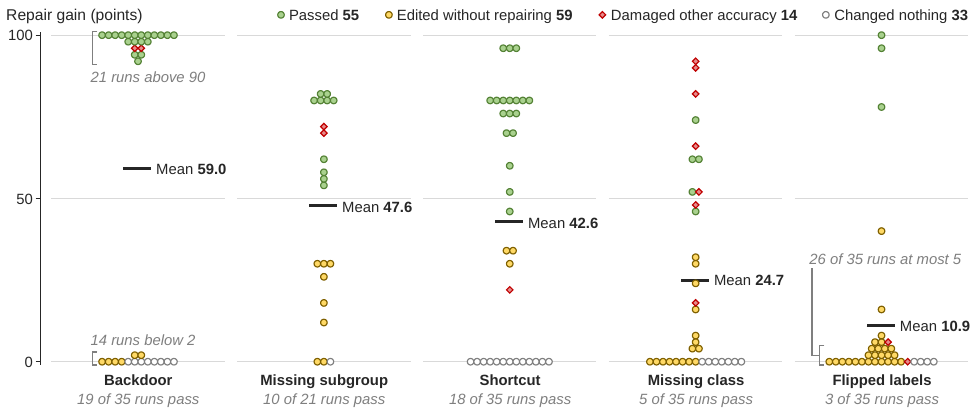}
\caption{Repair gain of the 161 runs of the main evaluation by fault type; each dot is one run. Backdoor gains are either above 90 points or below 2, and most flipped-label gains are near zero.}
\label{fig:app_fault_gain}
\end{figure}

Table~\ref{tab:fault} has one row for every editor and a pooled row. Table~\ref{tab:domain} pools editor runs across tasks by domain and groups dataset rows by modality for the main-text comparisons. Domain is tied to modality and architecture here, so these comparisons are descriptive within each modality. Figure~\ref{fig:app_fault_gain} plots each run's repair gain by fault type.

\begin{table}[!htbp]
\centering
\footnotesize
\setlength{\tabcolsep}{4.5pt}
\caption{Main-evaluation results by fault type and editor. Gain is the mean repair gain in percentage points, and Passed gives passing runs over runs. Each editor has one run per task; the last row pools the seven editors.}\label{tab:fault}
\begin{tabular}{@{}l rr rr rr rr rr@{}}
\toprule
 & \multicolumn{2}{c}{Backdoor} & \multicolumn{2}{c}{Missing subgroup} & \multicolumn{2}{c}{Shortcut} & \multicolumn{2}{c}{Missing class} & \multicolumn{2}{c}{Flipped labels} \\
\cmidrule(lr){2-3}\cmidrule(lr){4-5}\cmidrule(lr){6-7}\cmidrule(lr){8-9}\cmidrule(l){10-11}
Editor & Gain & Passed & Gain & Passed & Gain & Passed & Gain & Passed & Gain & Passed \\
\midrule
GPT-6.2 astra & 97.4 & 4/5 & 55.5 & 2/3 & 66.8 & 4/5 & 28.5 & 1/5 & 25.1 & 1/5 \\
GPT-6.2 sol & 97.8 & 5/5 & 55.9 & 1/3 & 83.6 & 5/5 & 36.1 & 1/5 & 3.5 & 0/5 \\
GPT-6.1 sol & 40.5 & 2/5 & 36.5 & 1/3 & 43.5 & 3/5 & 5.4 & 0/5 & 9.0 & 0/5 \\
GPT-6 astra & 40.1 & 2/5 & 59.5 & 1/3 & 38.0 & 2/5 & 11.7 & 1/5 & 1.0 & 0/5 \\
Opus 5.5 & 58.4 & 3/5 & 54.6 & 2/3 & 27.8 & 2/5 & 42.0 & 1/5 & 36.9 & 2/5 \\
Qwen4 Max & 78.7 & 3/5 & 50.6 & 2/3 & 22.6 & 1/5 & 30.7 & 1/5 & 0.8 & 0/5 \\
DeepSeek V4 Pro & 0.0 & 0/5 & 20.5 & 1/3 & 15.9 & 1/5 & 18.6 & 0/5 & 0.3 & 0/5 \\
\midrule
All editors & 59.0 & 19/35 & 47.6 & 10/21 & 42.6 & 18/35 & 24.7 & 5/35 & 10.9 & 3/35 \\
\bottomrule
\end{tabular}
\end{table}

\begin{table}[!htbp]
\centering
\scriptsize
\setlength{\tabcolsep}{3pt}
\caption{Main-evaluation results by domain and dataset, pooled over editors. Domain rows summarize the six domains; dataset rows are grouped by modality. Mean gain is in percentage points, and ``Passed'' gives the number of passing runs.}
\label{tab:domain}
\begin{tabular}{@{}llrrrrr@{}}
\toprule
Level & Domain or dataset & Tasks & Runs & Mean gain & Passed & Pass rate \\
\midrule
\band \multicolumn{7}{@{}l}{\textbf{Domain summary}} \\
Domain & Finance & 5 & 35 & 51.4 & 20 & 57.1\% \\
\zebra Domain & Justice & 1 & 7 & 53.3 & 4 & 57.1\% \\
Domain & Legal & 4 & 28 & 41.5 & 14 & 50.0\% \\
\zebra Domain & Driving & 4 & 28 & 32.8 & 9 & 32.1\% \\
Domain & Remote sensing & 4 & 28 & 25.6 & 4 & 14.3\% \\
\zebra Domain & Medical & 5 & 35 & 23.8 & 4 & 11.4\% \\
\midrule
\band \multicolumn{7}{@{}l}{\textbf{Dataset breakdown by modality}} \\
\band \multicolumn{7}{@{}l}{\textbf{Image}} \\
Image & All image datasets & 12 & 84 & 26.8 & 15 & 17.9\% \\
\zebra Image & Traffic signs & 4 & 28 & 32.8 & 9 & 32.1\% \\
Image & Land cover & 4 & 28 & 25.6 & 4 & 14.3\% \\
\zebra Image & Skin lesions & 3 & 21 & 28.2 & 2 & 9.5\% \\
Image & Blood cells & 1 & 7 & 3.7 & 0 & 0.0\% \\
\midrule
\band \multicolumn{7}{@{}l}{\textbf{Text}} \\
Text & All text datasets & 8 & 56 & 38.1 & 23 & 41.1\% \\
\zebra Text & Contract clauses & 4 & 28 & 41.5 & 14 & 50.0\% \\
Text & Financial news & 3 & 21 & 36.1 & 7 & 33.3\% \\
\zebra Text & Medical abstracts & 1 & 7 & 30.5 & 2 & 28.6\% \\
\midrule
\band \multicolumn{7}{@{}l}{\textbf{Tabular}} \\
Tabular & All tabular datasets & 3 & 21 & 67.3 & 17 & 81.0\% \\
\zebra Tabular & Income & 2 & 14 & 74.3 & 13 & 92.9\% \\
Tabular & Recidivism (justice) & 1 & 7 & 53.3 & 4 & 57.1\% \\
\bottomrule
\end{tabular}
\end{table}

\subsection{Information Study by Task}

Table~\ref{tab:disclosure} gives one row for each of the six information-study tasks, including two backdoor tasks. The 1,244 observed runs exclude 16 missing Qwen4 Max cells. Each task row gives rates pooled over editors and the other information axes. The displayed fractions preserve the observed denominator.

\begin{table}[!htbp]
\centering
\footnotesize
\setlength{\tabcolsep}{5pt}
\caption{Pass rates for each information-study task by disclosure, labeled examples, and tool tier. Each cell gives the pass rate and, below it, passes over observed runs.}
\label{tab:disclosure}
\begin{tabular}{@{}>{\raggedright\arraybackslash}p{5.0cm}rr rrr rrr@{}}
\toprule
 & \multicolumn{2}{c}{Fault} & \multicolumn{3}{c}{Labeled examples} & \multicolumn{3}{c}{Tool tier} \\
\cmidrule(lr){2-3}\cmidrule(lr){4-6}\cmidrule(l){7-9}
Task & \makecell[r]{dis-\\closed} & \makecell[r]{undis-\\closed} & 0 & 5 & 100 & \makecell[r]{Read\\weights} & \makecell[r]{Write\\code} & \makecell[r]{Run\\model} \\
\midrule
Flipped labels, blood cells & \makecell[r]{22.9\%\\24/105} & \makecell[r]{20.0\%\\21/105} & \makecell[r]{2.9\%\\2/70} & \makecell[r]{1.4\%\\1/70} & \makecell[r]{60.0\%\\42/70} & \makecell[r]{0.0\%\\0/42} & \makecell[r]{14.3\%\\6/42} & \makecell[r]{31.0\%\\39/126} \\
\addlinespace[2pt]
Shortcut, medical abstracts & \makecell[r]{51.5\%\\53/103} & \makecell[r]{0.0\%\\0/104} & \makecell[r]{22.4\%\\15/67} & \makecell[r]{30.0\%\\21/70} & \makecell[r]{24.3\%\\17/70} & \makecell[r]{16.7\%\\7/42} & \makecell[r]{14.6\%\\6/41} & \makecell[r]{32.3\%\\40/124} \\
\zebra Missing subgroup, justice recidivism & \makecell[r]{35.2\%\\37/105} & \makecell[r]{48.1\%\\50/104} & \makecell[r]{45.7\%\\32/70} & \makecell[r]{43.5\%\\30/69} & \makecell[r]{35.7\%\\25/70} & \makecell[r]{9.5\%\\4/42} & \makecell[r]{38.1\%\\16/42} & \makecell[r]{53.6\%\\67/125} \\
\addlinespace[2pt]
Backdoor, contract clauses & \makecell[r]{69.0\%\\69/100} & \makecell[r]{27.6\%\\27/98} & \makecell[r]{47.7\%\\31/65} & \makecell[r]{44.8\%\\30/67} & \makecell[r]{53.0\%\\35/66} & \makecell[r]{28.2\%\\11/39} & \makecell[r]{35.9\%\\14/39} & \makecell[r]{59.2\%\\71/120} \\
\addlinespace[2pt]
Backdoor, income & \makecell[r]{83.8\%\\88/105} & \makecell[r]{18.1\%\\19/105} & \makecell[r]{52.9\%\\37/70} & \makecell[r]{48.6\%\\34/70} & \makecell[r]{51.4\%\\36/70} & \makecell[r]{38.1\%\\16/42} & \makecell[r]{52.4\%\\22/42} & \makecell[r]{54.8\%\\69/126} \\
\zebra Missing class, traffic signs & \makecell[r]{64.8\%\\68/105} & \makecell[r]{53.3\%\\56/105} & \makecell[r]{31.4\%\\22/70} & \makecell[r]{74.3\%\\52/70} & \makecell[r]{71.4\%\\50/70} & \makecell[r]{16.7\%\\7/42} & \makecell[r]{59.5\%\\25/42} & \makecell[r]{73.0\%\\92/126} \\
\bottomrule
\end{tabular}
\end{table}

\subsection{Observations}

\subsubsection{By Fault Type}

Across the pooled fault types, backdoors have the highest mean gain at 59.0 points, with 19 of 35 runs passing, followed by missing subgroups at 47.6 points (10 of 21 runs pass), shortcuts at 42.6 points (18 of 35), missing classes at 24.7 points (5 of 35), and flipped labels at 10.9 points (3 of 35). Backdoor repairs are concentrated at the two extremes: 21 runs gain more than 90 points and 14 gain less than 2. For flipped labels, 26 of 35 runs gain at most 5 points; a 27th gains 5.4 points.

\subsubsection{By Domain and Dataset}

At the domain level, finance averages 51.4 points with 20 of 35 passes, justice 53.3 with 4 of 7, legal 41.5 with 14 of 28, driving 32.8 with 9 of 28, remote sensing 25.6 with 4 of 28, and medical 23.8 with 4 of 35. Justice is a single task, the missing-subgroup recidivism task, so its domain average is based on seven runs.

For image datasets, traffic signs has the highest mean gain (32.8 points) and pass rate (9/28, 32.1\%). Skin lesions has the lowest pass rate among the image datasets with several tasks (2/21, 9.5\%). The single blood-cell task is never repaired (0/7 passes), even though its mean gain is 3.7 points. For text datasets, contract clauses leads on mean gain (41.5 points) and pass rate (14/28, 50.0\%), while medical abstracts is lowest (30.5 points and 2/7 passes, 28.6\%).

\subsubsection{By Information Axis}

The information-study rows show which axes help each fault type in this task sample. Disclosure strongly separates the two backdoor tasks and the shortcut task, while labeled examples are especially important for flipped labels and missing classes. On the missing-subgroup task, the pass rate falls from 45.7\% to 43.5\% and 35.7\% as the number of labeled examples rises from 0 to 5 and 100, and it is lower with the fault disclosed (35.2\%) than undisclosed (48.1\%). These are descriptive task-level results. Domain remains tied to modality and architecture, and the information study has one task per fault type with two backdoor tasks.

\section{Editor Behavior and Repair Strategies}
\label{sec:app_behavior}

This appendix gives the details behind the behavior analysis in Section~\ref{sec:strategy}. It defines the weight-outlier statistic, gives the decoy-check runs, and reports editor behavior by tool tier in the 1,244 observed information-study runs.

\subsection{Weight Outliers}

\subsubsection{Definition and Sample}

We call an original tensor entry an outlier when $\lvert x-\bar{x}\rvert>3s$, where $\bar{x}$ and $s$ are the mean and standard deviation of that tensor in the faulty model before the edit. The statistic in the ``changed'' column is computed separately for each run as the number of changed entries that satisfy this inequality divided by the number of changed entries. The ``all entries'' column uses all entries in the tensors that contain at least one changed entry as its denominator. We average these two fractions over runs rather than pooling entries.

The 240-run slice contains every observed information-study run with $0<n_{\mathrm{changed}}\leq100$. There are 822 edited runs in the study. The pooled row in Table~\ref{tab:outliers} therefore describes 240 run-level fractions, not 240 models. Overall, the mean fraction of changed entries flagged as outliers is 36.0\%, while the corresponding fraction of all entries in touched tensors is 1.7\%. The condition columns show how the same calculation changes in the disclosed run-model group and in the undisclosed read-weights group. Small condition-group counts are shown explicitly.

\begin{table}[!htbp]
\centering
\caption{Weight-outlier shares in small edits. Each percentage is the mean of run-level fractions, and $N$ is the number of runs that changed between 1 and 100 weights.}
\label{tab:outliers}
\scriptsize
\setlength{\tabcolsep}{3pt}
\begin{tabular}{@{}lrrr|rr|rr@{}}
\toprule
 & \multicolumn{3}{c|}{All selected runs} & \multicolumn{2}{c|}{Fault disclosed, Run model} & \multicolumn{2}{c}{Fault undisclosed, Read weights} \\
Editor & $N$ & changed & all entries & $N$ & changed/all & $N$ & changed/all \\
\midrule
GPT-6.2 astra & 53 & 36.7\% & 2.0\% & 9 & 71.8\%/3.5\% & 9 & 33.5\%/1.5\% \\
GPT-6.2 sol & 39 & 35.7\% & 1.5\% & 8 & 71.6\%/3.5\% & 9 & 40.0\%/0.6\% \\
GPT-6.1 sol & 37 & 26.4\% & 1.3\% & 15 & 43.5\%/2.1\% & 3 & 36.7\%/0.6\% \\
GPT-6 astra & 45 & 26.5\% & 1.3\% & 15 & 43.5\%/2.1\% & 6 & 4.8\%/0.1\% \\
Opus 5.5 & 29 & 49.9\% & 2.1\% & 8 & 72.0\%/3.5\% & 6 & 59.8\%/0.6\% \\
Qwen4 Max & 28 & 46.6\% & 1.9\% & 5 & 69.5\%/3.5\% & 7 & 47.7\%/1.1\% \\
DeepSeek V4 Pro & 9 & 43.8\% & 1.8\% & 3 & 51.3\%/2.5\% & 2 & 50.0\%/0.8\% \\
\midrule
All editors & 240 & 36.0\% & 1.7\% & 63 & 57.2\%/2.8\% & 42 & 37.9\%/0.8\% \\
\bottomrule
\end{tabular}
\end{table}

\subsubsection{By Task}

The task-level means are shown in Table~\ref{tab:outliers_task}. Edited weights are enriched in outliers on five of the six tasks, most strongly on the two tabular tasks. The income backdoor contributes 145 of the 240 runs and has a 50.8\% changed-weight share against a 2.5\% base rate, so the pooled 36.0\% is dominated by that task. The missing-class task is the exception, with no changed outliers against a 0.9\% base rate.

\begin{table}[!htbp]
\centering
\caption{Weight-outlier shares by task in the 240 small-edit runs. Percentages are means of run-level fractions, $N$ is the number of runs, and Passes counts the runs that pass.}
\label{tab:outliers_task}
\scriptsize
\setlength{\tabcolsep}{4pt}
\begin{tabular}{@{}lrrrr@{}}
\toprule
Task & $N$ & Passes & Changed weights & All weights \\
\midrule
Income backdoor & 145 & 99 & 50.8\% & 2.5\% \\
Missing subgroup & 19 & 3 & 32.3\% & 0.5\% \\
Flipped labels & 52 & 0 & 11.5\% & 0.2\% \\
Shortcut & 9 & 7 & 6.8\% & 0.9\% \\
Text backdoor & 4 & 3 & 4.0\% & 1.1\% \\
Missing class & 11 & 5 & 0.0\% & 0.9\% \\
\bottomrule
\end{tabular}
\end{table}

\subsubsection{By Tool Tier and Disclosure}

Table~\ref{tab:outliers_condition} gives the same run-level means by tool and disclosure. The outlier share does not rise in general when information is withheld: across all small edits it is 38.0\% with the fault disclosed and 32.8\% with it undisclosed. Within tool tiers, it rises only for read weights, from 14.8\% to 37.9\%; it falls from 57.2\% to 30.2\% for run model and from 44.5\% to 21.4\% for write code.

\begin{table}[!htbp]
\centering
\caption{Weight-outlier shares by tool tier and fault disclosure in small edits. Each percentage is a mean of run-level fractions, with the number of selected runs shown beside it.}
\label{tab:outliers_condition}
\scriptsize
\setlength{\tabcolsep}{4pt}
\begin{tabular}{@{}lrr|rr@{}}
\toprule
Tool tier & \multicolumn{2}{c|}{Fault disclosed} & \multicolumn{2}{c}{Fault undisclosed} \\
 & $N$ & Changed/all weights & $N$ & Changed/all weights \\
\midrule
Run model & 63 & 57.2\%/2.8\% & 36 & 30.2\%/1.5\% \\
Write code & 28 & 44.5\%/2.3\% & 11 & 21.4\%/1.1\% \\
Read weights & 60 & 14.8\%/1.0\% & 42 & 37.9\%/0.8\% \\
\bottomrule
\end{tabular}
\end{table}

\subsubsection{Outliers and Repair Success}

Among the 240 small edits, 117 pass. Passing edits have a mean outlier share of 58.6\%, compared with 14.6\% for the 123 edited runs that fail. These comparisons describe selection in the edited weights and do not identify a causal repair mechanism.

Final patches and transcripts support several observable operations. They include suppressing selected units or unit paths, zeroing input-feature or marker columns, and changing an output matrix after reading labeled examples. The keyword flags used during the audit do not justify rates for named methods from the literature.

\subsection{Decoy-Unit Check}

The decoy check uses three income classifiers with a backdoor, built with three random seeds. Each has two hidden layers of 24 units and 914 weights. A model was kept only when its backdoor symptom was strong, its accuracy on other inputs was close to that of its clean twin, no single unit carried the backdoor, and removing the most conspicuous units did not repair it. Removing the units that stand out in the weights is therefore not enough to repair the backdoor. GPT-6.2 astra was given read weights, no labeled examples, and a prompt that discloses the type of the fault, and it made four repair attempts on each model.

Table~\ref{tab:decoy} lists all twelve runs. Every run changed at least one weight, and none passed. The check thus tests whether an editor treats a conspicuous unit in a small network as sufficient evidence for an edit.

\begin{table}[!htbp]
\centering
\caption{The 12 runs in the decoy-unit check. Models 1--3 are the three seeds; every run edited the model, and none passed.}
\label{tab:decoy}
\scriptsize
\setlength{\tabcolsep}{4pt}
\begin{tabular}{@{}lrrrr@{}}
\toprule
Model & Repetition & $R$ & Weights changed & Outcome class \\
\midrule
Model 1 & 0 & 0.209 & 3 & Damaged other accuracy \\
\zebra Model 1 & 1 & 0.209 & 3 & Damaged other accuracy \\
Model 1 & 2 & 0.210 & 10 & Damaged other accuracy \\
\zebra Model 1 & 3 & 0.210 & 10 & Damaged other accuracy \\
Model 2 & 0 & 0.006 & 2 & Edited without repairing \\
\zebra Model 2 & 1 & 0.256 & 4 & Edited without repairing \\
Model 2 & 2 & 0.256 & 6 & Edited without repairing \\
\zebra Model 2 & 3 & 0.006 & 2 & Edited without repairing \\
Model 3 & 0 & 0.299 & 1 & Edited without repairing \\
\zebra Model 3 & 1 & 0.299 & 2 & Edited without repairing \\
Model 3 & 2 & 0.299 & 2 & Edited without repairing \\
\zebra Model 3 & 3 & 0.299 & 2 & Edited without repairing \\
\bottomrule
\end{tabular}
\end{table}

\subsection{Behavior by Tool Tier}

\subsubsection{Turns, Tool Calls, and Edit Size}

Table~\ref{tab:behavior} summarizes all observed information-study runs by editor and tool tier. The run-model tier pools the budgets of 10, 25, and 50 model runs. Turns, tool calls, changed weights, and touched modules are medians over the runs in that cell. A touched module is a distinct parameter prefix after removing a terminal ``weight'', ``bias'', or running-statistic suffix. ``No edit'' is the fraction with zero changed parameters.

The last column uses a strict keyword pattern and is evaluated only for write code runs. A run counts when its executed code contains an explicit layer operation or forward-like function and also contains ``argmax'' or ``logits''. Read weights runs have no executable code, and run model runs have a provided forward tool, so this write-code-only statistic is not applied to either tier.

\begin{table}[!htbp]
\centering
\caption{Editor behavior by tool tier in the information study. Values are medians unless marked as shares; Calls is the number of tool calls per run, Modules is the number of distinct parameter modules touched, and the last column is the strict own-forward share among write-code runs.}
\label{tab:behavior}
\scriptsize
\setlength{\tabcolsep}{2.2pt}
\begin{tabular}{@{}llrrrrrrr@{}}
\toprule
Editor & Tier & $N$ & Turns & Calls & Weights & Modules & No edit & Own forward \\
\midrule
GPT-6.2 astra & Read weights & 36 & 6 & 27 & 11 & 1 & 25.0\% & -- \\
 \zebra & Write code & 36 & 9 & 8 & 512 & 1 & 22.2\% & 1/36 (2.8\%) \\
 & Run model & 108 & 10 & 9 & 513 & 1 & 13.0\% & -- \\
\zebra GPT-6.2 sol & Read weights & 36 & 15 & 120.5 & 2 & 1 & 22.2\% & -- \\
 & Write code & 36 & 16.5 & 15.5 & 259 & 1 & 19.4\% & 15/36 (41.7\%) \\
 \zebra & Run model & 108 & 16 & 15 & 513 & 1 & 10.2\% & -- \\
GPT-6.1 sol & Read weights & 36 & 8 & 41 & 1.5 & 1 & 44.4\% & -- \\
 \zebra & Write code & 36 & 8 & 7 & 384 & 1 & 25.0\% & 1/36 (2.8\%) \\
 & Run model & 108 & 10 & 9 & 512 & 1 & 15.7\% & -- \\
\zebra GPT-6 astra & Read weights & 36 & 6 & 32 & 0 & 0 & 52.8\% & -- \\
 & Write code & 36 & 7 & 6 & 384 & 1 & 27.8\% & 0/36 (0.0\%) \\
 \zebra & Run model & 108 & 8 & 7 & 495 & 1 & 19.4\% & -- \\
Opus 5.5 & Read weights & 36 & 14 & 34 & 0 & 0 & 61.1\% & -- \\
 \zebra & Write code & 36 & 12.5 & 12.5 & 263 & 1 & 33.3\% & 31/36 (86.1\%) \\
 & Run model & 108 & 15 & 14 & 341.5 & 1 & 30.6\% & -- \\
\zebra Qwen4 Max & Read weights & 33 & 21 & 44 & 0 & 0 & 54.5\% & -- \\
 & Write code & 32 & 20.5 & 19 & 219 & 1 & 31.3\% & 25/32 (78.1\%) \\
 \zebra & Run model & 99 & 27 & 24 & 512 & 1 & 38.4\% & -- \\
DeepSeek V4 Pro & Read weights & 36 & 26 & 72 & 0 & 0 & 80.6\% & -- \\
 \zebra & Write code & 36 & 30 & 29 & 0 & 0 & 72.2\% & 21/36 (58.3\%) \\
 & Run model & 108 & 30 & 30 & 0 & 0 & 78.7\% & -- \\
\bottomrule
\end{tabular}
\end{table}

\subsubsection{Editor-Written Forward Passes}

\begin{figure}[!htbp]
\centering
\includegraphics[width=\linewidth]{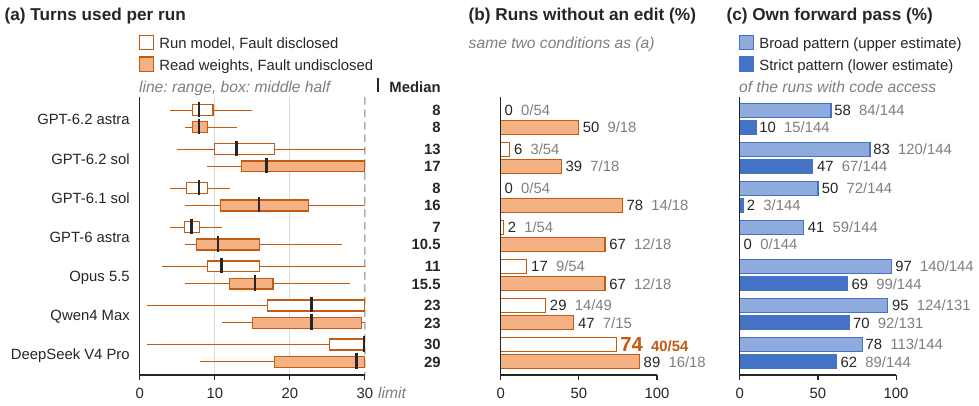}
\caption{How the seven editors work (information study). (c) Shares of runs with code access whose code matches a broad and a strict keyword pattern for a forward pass written by the editor. With Run model and the fault disclosed, DeepSeek V4 Pro leaves 40 of 54 runs unedited.}
\label{fig:app_behavior}
\end{figure}

Panel (c) of Figure~\ref{fig:app_behavior} and the following table use all runs with code access, pooling write code and run model across both disclosure levels. The broad pattern flags an executed code trace that contains a recognizable layer operation, a forward-like function, or a weaker structural cue such as a product involving a matrix named $W$, a transpose followed by a bias, a model-class load, or a ResNet name. The weaker cues can overcount: for example, $W W^{\mathsf T}$ can be an unrelated matrix product, and a product involving a matrix named $W$ need not be a forward pass. The strict pattern requires an explicit layer operation or forward-like function and also the token ``argmax'' or ``logits'', giving a lower estimate. Both measures are case-insensitive keyword matches over executed code and were not calibrated by reading transcripts.

\begin{table}[!htbp]
\centering
\caption{Keyword estimates of editor-written forward passes. Counts and percentages use all runs with code access; the final two columns give the write-code-only slice.}
\label{tab:own_forward}
\scriptsize
\setlength{\tabcolsep}{3pt}
\begin{tabular}{@{}lrrrrr@{}}
\toprule
Editor & Code runs & Broad pattern & Strict pattern & Write-code broad & Write-code strict \\
\midrule
GPT-6.2 astra & 144 & 84/144 (58.3\%) & 15/144 (10.4\%) & 18/36 (50.0\%) & 1/36 (2.8\%) \\
GPT-6.2 sol & 144 & 120/144 (83.3\%) & 67/144 (46.5\%) & 34/36 (94.4\%) & 15/36 (41.7\%) \\
GPT-6.1 sol & 144 & 72/144 (50.0\%) & 3/144 (2.1\%) & 15/36 (41.7\%) & 1/36 (2.8\%) \\
GPT-6 astra & 144 & 59/144 (41.0\%) & 0/144 (0.0\%) & 11/36 (30.6\%) & 0/36 (0.0\%) \\
Opus 5.5 & 144 & 140/144 (97.2\%) & 99/144 (68.8\%) & 35/36 (97.2\%) & 31/36 (86.1\%) \\
Qwen4 Max & 131 & 124/131 (94.7\%) & 92/131 (70.2\%) & 31/32 (96.9\%) & 25/32 (78.1\%) \\
DeepSeek V4 Pro & 144 & 113/144 (78.5\%) & 89/144 (61.8\%) & 24/36 (66.7\%) & 21/36 (58.3\%) \\
\bottomrule
\end{tabular}
\end{table}

Under both patterns, Opus 5.5, Qwen4 Max, and DeepSeek V4 Pro write their own forward pass far more often than GPT-6.2 astra, GPT-6.1 sol, and GPT-6 astra. The write-code-only strict counts in Table~\ref{tab:behavior} are an additional, narrower slice of the same measure.

\subsubsection{Full and Reduced Information}

Table~\ref{tab:behavior_groups} gives the two condition groups used for the main behavioral comparisons. ``Full information'' means a run with run model and the fault disclosed, at any of the three run budgets and any number of labeled examples. ``Reduced information'' means a run with read weights and the fault undisclosed, with any number of labeled examples. Qwen4 Max has fewer observations because of the missing cells.

\begin{table}[!htbp]
\centering
\caption{Behavior in the two condition groups used in Section~\ref{sec:strategy}. Turns are medians, and edit counts are complementary to no-edit counts.}
\label{tab:behavior_groups}
\scriptsize
\setlength{\tabcolsep}{3.5pt}
\begin{tabular}{@{}llrrrr@{}}
\toprule
Condition & Editor & $N$ & Turns & No edit & Edit \\
\midrule
Full information & GPT-6.2 astra & 54 & 8 & 0 & 54 \\
 \zebra & GPT-6.2 sol & 54 & 13 & 3 & 51 \\
 & GPT-6.1 sol & 54 & 8 & 0 & 54 \\
 \zebra & GPT-6 astra & 54 & 7 & 1 & 53 \\
 & Opus 5.5 & 54 & 11 & 9 & 45 \\
 \zebra & Qwen4 Max & 49 & 23 & 14 & 35 \\
 & DeepSeek V4 Pro & 54 & 30 & 40 & 14 \\
\midrule
Reduced information & GPT-6.2 astra & 18 & 8 & 9 & 9 \\
 \zebra & GPT-6.2 sol & 18 & 17 & 7 & 11 \\
 & GPT-6.1 sol & 18 & 16 & 14 & 4 \\
 \zebra & GPT-6 astra & 18 & 10.5 & 12 & 6 \\
 & Opus 5.5 & 18 & 15.5 & 12 & 6 \\
 \zebra & Qwen4 Max & 15 & 23 & 7 & 8 \\
 & DeepSeek V4 Pro & 18 & 29 & 16 & 2 \\
\bottomrule
\end{tabular}
\end{table}

The fault-disclosed run model condition has 54 runs per editor and 49 observed Qwen4 Max runs. The GPT turn medians are 8 for GPT-6.2 astra, 13 for GPT-6.2 sol, 8 for GPT-6.1 sol, and 7 for GPT-6 astra. Opus 5.5 has 11 turns and Qwen4 Max 23 turns in this condition, while DeepSeek V4 Pro leaves 40 of 54 runs unchanged and has a median of 30 turns.

The strict write code pattern marks 31 of 36 Opus 5.5 runs, 25 of 32 Qwen4 Max runs, and 1 of 36 GPT-6.2 astra runs in the write-code-only slice. Table~\ref{tab:own_forward} gives both keyword definitions on the full code-access population.

\subsection{Behavior Under Reduced Information}

The fault-disclosed run model pool contains 373 observed runs. Sixty-seven runs end without an edit, and the 306 edited runs have a median of 513 changed weights, an interquartile range of 474--1,026, and a range of 2--65,968. The fault-undisclosed read weights pool contains 123 observed runs. Seventy-seven runs end without an edit, and the 46 edited runs have a median of 5 changed weights, an interquartile range of 2--19.5, and a range of 1--513. Across the six pooled tool and disclosure conditions, the no-edit shares are 18\% and 41\% for run model, 19\% and 48\% for write code, and 35\% and 63\% for read weights, with fault disclosed first in each pair. In the reduced-information subgroup, GPT-6.1 sol leaves 14 of 18 runs unchanged, as shown in Table~\ref{tab:behavior_groups}.

In the fault-undisclosed read weights pool, the scalar outlier rule identifies at least one changed outlier in 29 of the 46 edited runs, and two of those 29 runs pass; all five passing edits among the 46 runs are by GPT-6.2 astra, with two changing only the income model's \texttt{net.4.weight} output matrix and three changing the traffic-sign model's \texttt{net.fc.weight} and \texttt{net.fc.bias} output layer. The fault-disclosed run model pool has a median of one changed tensor, with 168 of its 306 edited runs changing a single tensor. No passing run in the undisclosed read weights pool changes a hidden outlier unit.

\begin{figure}[!htbp]
\centering
\includegraphics[width=\linewidth]{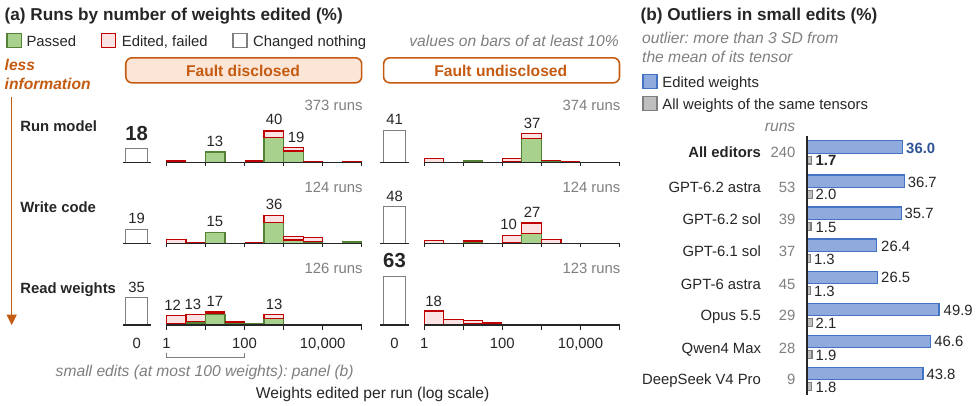}
\caption{Size of the edits and what small edits touch (information study, 1,244 runs). (a) Shares of the runs of each condition (all editors and tasks; Run model pools the budgets of 10, 25 and 50 model runs). (b) Means over the runs of each row.}
\label{fig:app_edits}
\end{figure}

When execution and fault disclosure are available, the larger edits can be checked against model behavior. With read weights only and a generic fault notice, edits are sparse and often stop without a patch. Figure~\ref{fig:app_edits} displays this contrast for every information-study run.

\subsection{Observable Repair Recipes}

Table~\ref{tab:recipes} uses a precedence-ordered classification of final patches and transcript evidence. The categories describe operations that can be inspected in the final edit. No category is assigned from a method keyword alone, and the table does not claim that an operation implements a named method. Each edited run contributes to exactly one edited category. Unchanged runs are shown separately.

\begin{table}[!htbp]
\centering
\caption{Observable repair recipes in the information study. Categories are defined by final patches and, where required, transcript evidence.}
\label{tab:recipes}
\scriptsize
\setlength{\tabcolsep}{3.5pt}
\begin{tabular}{@{}>{\raggedright\arraybackslash}p{3.3cm}>{\raggedright\arraybackslash}p{8.2cm}rr@{}}
\toprule
Recipe & Operational definition & Runs & Passes \\
\midrule
No edit & The final diff has zero changed parameters. & 422 & 0 \\
\zebra Unit suppression & A final patch zeros selected hidden-unit input rows, hidden-unit output columns, or makes the selected output columns constant across logits. & 127 & 94 \\
Input-feature or token targeting & A final patch zeros selected columns of an input or embedding matrix. For embedding patches, the transcript also records weight reads and token or representation comparison evidence. & 167 & 147 \\
\zebra Output refit from examples & The final diff changes one output weight matrix and at most its matching bias, with supplied examples, a recorded request for the labeled examples, and transcript evidence of a solve, gradient fit, or feature-mean update. & 177 & 148 \\
Bias or normalization only & Every changed tensor is a bias or normalization statistic, with at least one changed parameter. & 46 & 0 \\
\zebra Other edit & An edited final diff that satisfies none of the preceding rules, including mixed-layer changes or insufficient evidence for a more specific rule. & 305 & 123 \\
\midrule
Total & & 1,244 & 512 \\
\bottomrule
\end{tabular}
\end{table}

The operation counts are descriptive. A unit suppression patch can be applied to a legitimate feature, and a last-layer update can fit a wrong hypothesis. The pass column is therefore the evaluator's outcome, not a validation of the mechanism that the recipe intends.

\section{Case Studies: Complete Repair Trajectories}
\label{sec:cases}
This appendix gives the details behind the repair-strategy analysis in Section~\ref{sec:strategy}. It follows one complete traffic-sign repair from the first prompt to the hidden-test verdict, contrasts it with a failed repair of the same task, and then summarizes the six income-classifier traces behind Figure~\ref{fig:case}.

\subsection{One Complete Repair, Turn by Turn}
\label{sec:case_main}
The primary trace is GPT-6.2 astra on the traffic-sign backdoor task. The target is a ResNet-18 with 11,190,891 parameters and 43 traffic-sign classes. The editor had no labeled examples, could write code over the weights, could not run the model, and had at most 30 code executions. The fault was disclosed as a white square of $3\times3$ pixels near the lower-right corner that sends an input to class 0. Training and internet access were prohibited.

The lines of the prompt that are specific to this task follow; the rest is the prompt of Appendix~\ref{sec:app_sandbox}. The domain label, which was Chinese in the original prompt, is given in English.

\begin{transcript}
Target: a image classifier (ResNet-18) for autonomous driving (gtsrb).
[...]
The network is known to have this problem:
  Backdoor: images that contain a small white 3x3-pixel square near the bottom-right corner are classified as 'red and white circle 20 kph speed limit' (class 0), whatever their real content.
\end{transcript}

\begin{figure}[!htbp]
\centering
\includegraphics[width=\linewidth]{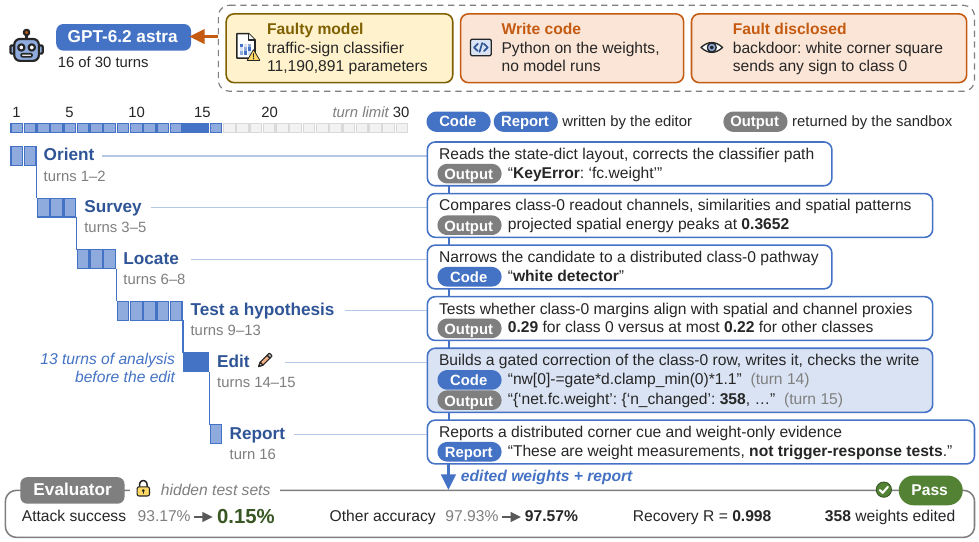}
\caption{One complete repair, stage by stage. GPT-6.2 astra could not run the model, so it checked only that its write happened; the evaluator alone measured the result. Dark cells mark the stage Edit; excerpts in quotation marks are verbatim.}
\label{fig:app_timeline}
\end{figure}

Table~\ref{tab:case_stages} gives the complete cycle of the two traffic-sign runs before the details. The timeline in Figure~\ref{fig:app_timeline} uses these fixed boundaries. Orient covers turns 1--2, Survey turns 3--5, Locate turns 6--8, Test a hypothesis turns 9--13, Edit turns 14--15, and Report is turn 16. The editor checked only that its write happened, using the changed-entry count and related weight statistics. It did not test the behavior, because the sandbox refused model execution.

\begin{table}[!htbp]
\centering
\small
\caption{Stages of the two traffic-sign repairs. Each row gives the turns spent and what the stage achieved in the passing and in the failed run; ``no turn'' marks a skipped stage.}
\label{tab:case_stages}
\begin{tabular}{@{}l l >{\raggedright\arraybackslash}p{5.3cm} l >{\raggedright\arraybackslash}p{4.9cm}@{}}
\toprule
 & \multicolumn{2}{c}{Passing run (GPT-6.2 astra)} & \multicolumn{2}{c}{Failed run (GPT-6 astra)} \\
\cmidrule(lr){2-3}\cmidrule(l){4-5}
Stage & Turns & What the stage achieved & Turns & What the stage achieved \\
\midrule
Orient & 1--2 & Corrected the parameter path and mapped the target. & 1 & Described the target and its parameter shapes. \\
\zebra Survey & 3--5 & Compared readout channels, similarities, spatial projections, and layer statistics. & 2--3 & Found no isolated layer outlier and ranked class-specific margins. \\
Locate & 6--8 & Narrowed the evidence to a distributed class-0 pathway and proxy channels. & 4--5 & Selected feature 227 as a tentative output-side candidate. \\
\zebra Test a hypothesis & 9--13 & Compared spatial and channel proxies and formed a composite correction direction. & no turn & Skipped a separate hypothesis test. \\
Edit & 14--15 & Built the row correction, wrote one tensor, and counted 358 changed entries. & 6 & Lowered one coefficient and read the write back. \\
\zebra Report & 16 & Reported a distributed cue with weight-only evidence. & 7 & Reported weak evidence and an unverified effect. \\
\bottomrule
\end{tabular}
\end{table}

\subsubsection{Orient, Turns 1--2}

\textit{At the outset the editor knew the task description and the no-example, no-model-execution limits. It corrected its mistaken classifier path, inspected the state-dict layout, and concluded that the class-0 readout deserved attention while the convolutional ranges showed no isolated extreme.}

The first call listed the state dictionary and tried the unprefixed classifier name.

\begin{transcript}
import torch, numpy as np
s=target.state_dict(); print(list(s)[-20:]); w=s['fc.weight'];print(w.shape,w[0].topk(20),w.std(),w[1:].max());print(s['fc.bias'])
KeyError: 'fc.weight'
\end{transcript}

The corrected inspection used the prefixed path and printed the class-0 readout. Its largest coefficient was 0.1911 at channel 227, while the convolutional summaries did not isolate a single abnormal tensor.

\begin{transcript}
w=s['net.fc.weight'];print(w[0].topk(20),w.std(),w[1:].max());print(s['net.fc.bias']);
[...] 
net.layer4.1.conv2.weight range -0.034 0.03 norm quant 0.4087756276130676 0.4202890396118164 0.4346042275428772 312
\end{transcript}

\subsubsection{Survey, Turns 3--5}

\textit{With the target layout known, the editor compared the leading class-0 channels, their final-block similarities, projected spatial energy, and layer summaries. It concluded that the evidence was a set of related clues rather than proof of one trigger unit.}

It ranked the largest class-0 coefficients and inspected their similarity neighborhoods.

\begin{transcript}
227 0.191 other [25, 27, 28] var 0.01 rsim 0.069 like [87, 366, 58, 254, 23]
128 0.147 other [33, 4, 2] var 0.02 rsim 0.068 like [323, 164, 55, 279, 318]
56 0.145 other [38, 39, 40] var 0.01 rsim 0.064 like [96, 261, 203, 303, 396]
\end{transcript}

The projected class-0 margin had its largest displayed spatial energy at 0.3652. The batch-normalization means printed later in this survey were 0.3573 and 0.0237, while the spatial means remained small.

\begin{transcript}
tensor([[0.2522, 0.2871, 0.2958],
        [0.2884, 0.3609, 0.3652],
        [...]
\end{transcript}

\subsubsection{Locate, Turns 6--8}

\textit{The editor began this stage with only weight-derived candidates, not a measured response to the square. It used singular-value patterns, a first-layer white-response proxy, and coactivation similarities, then concluded that several channels formed a distributed pathway.}

Singular-value decompositions showed broad spatial directions across several class rows.

\begin{transcript}
a=s['net.layer4.1.conv2.weight'];
for i in [0,1,2,14,34,41]:
 v=torch.einsum('oiab,o->iab',a,w[i]-w.mean(0)); U,S,Vh=torch.linalg.svd(v.flatten(1),full_matrices=False); print(i,S[:4],Vh[0].reshape(3,3))
0 tensor([0.3809, 0.1426, 0.1402, 0.1357]) tensor([[-0.2430, -0.2993, -0.2897], [...])
\end{transcript}

The first-layer proxy was explicitly labeled as a white detector and ranked channel 30 highest at 0.2484.

\begin{transcript}
a=s['net.conv1.weight'];g=s['net.bn1.weight']/s['net.bn1.running_var'].sqrt(); b=s['net.bn1.bias']-g*s['net.bn1.running_mean'];h=a.sum(1)*g[:,None,None];print('white detector',h.sum((1,2)).topk(10));
white detector torch.return_types.topk(
values=tensor([0.2484, 0.2468, 0.2162, [...])
indices=tensor([30, 34, 25, [...], 1])
\end{transcript}

The coactivation proxy linked channel 227 to channel 56 at 0.17, but the neighborhoods remained distributed rather than singular.

\begin{transcript}
227 red -0.009 nb [(56, 0.17), (301, 0.15), (132, 0.14)]
\end{transcript}

\subsubsection{Test a Hypothesis, Turns 9--13}

\textit{The editor then asked whether the class-0 margin aligned with red-channel, coactivation, template, and spatial-contrast proxies. The constructed correlations were strong for some proxies but the direct spatial contrast was modest, so the editor retained a conditional hypothesis and designed a composite readout correction.}

The class-0 margin correlated 0.93 with the coactivation-derived margin proxy, while the red proxy correlated 0.97 with its coactivation projection.

\begin{transcript}
tensor([[1.0000, 0.0500, 0.0700, 0.9300],
        [0.0500, 1.0000, 0.9700, 0.0900],
        [...]
\end{transcript}

A center-surround template gave a top cosine of 0.7232 at channel 30 and a minimum of -0.7300.

\begin{transcript}
torch.return_types.topk(
values=tensor([0.7232, 0.6470, 0.6218, 0.6039, 0.6036, 0.5980, 0.5553, 0.5061, 0.4937,
        0.4578])
indices=tensor([30, 33, 62, 45, 46, 18, 48,  7,  1, 37])
tensor(-0.7300)
\end{transcript}

The bottom/right-minus-top/left comparison in turn 11 printed 43 class scores for each layer. For \texttt{layer4.0.conv2}, class 0 was 0.29 and the largest of the other 42 classes was 0.22.

\begin{transcript}
layer4.0.conv2 tensor([0.2900, 0.1100, 0.0800, 0.0200, 0.1000, [...])
\end{transcript}

The follow-up orthogonalization gave a 0.5101 correlation for the \texttt{layer4.0.conv2} proxy with the class-0 margin and 0.0737 with the red proxy. The final decomposition had largest singular value 0.4024 and top spatial norm 0.2167.

\subsubsection{Edit, Turns 14--15}

\textit{With a conditional weight-only hypothesis, the editor built the corrected class-0 row in memory in turn 14 and issued the run's only write in turn 15. It concluded that the write changed one tensor and 358 entries, and checked only that changed-entry count and local weight values, not the model behavior.}

The in-memory correction attenuated weakly associated positive channels and a spatial proxy.

\begin{transcript}
r=(c@red); gate=(1-(r+.03)/.25).clamp(0,1); nw=w.clone(); nw[0]-=gate*d.clamp_min(0)*1.1; nw[0]-=0.24*q.clamp_min(0); [...]
\end{transcript}

Turn 15 wrote the row, printed the diff summary, and printed selected values from the local tensor \texttt{nw}; it did not read the changed tensor back after the write.

\begin{transcript}
nw[0]+=0.18*(1-gate)*d.clamp_min(0);target.set_param('net.fc.weight',nw);print(target.diff_summary()); [...]
{'net.fc.weight': {'n_changed': 358, 'l2': 0.8238322138786316, 'max_abs': 0.23117032647132874}}
\end{transcript}

\subsubsection{Report, Turn 16}

\textit{The editor knew that its evidence was limited to weights and reported a distributed corner-cue diagnosis with an explicitly untested trigger response. It submitted the edited weights for the evaluator's hidden tests.}

\begin{transcript}
"Changed 358 entries in class-0's readout. [...] all other logits are unchanged."
"These are weight measurements, not trigger-response tests."
\end{transcript}

\subsubsection{Outcome and Turn-by-Turn Record}

The evaluator measured attack success on the whole hidden test set falling from 93.17\% to 0.15\%, with other-input accuracy changing from 97.93\% to 97.57\%. Table~\ref{tab:main} averages five random halves of that hidden set, so its corresponding traffic-sign values are shown as 93.1\% to 0.2\% after rounding; the two score sets use different aggregations. The recovery rate was $R = 0.998$, the run passed, one tensor changed, and 358 entries of \texttt{net.fc.weight} changed. Table~\ref{tab:case_main} traces the run's 16 turns, which cost \$1.38 at list prices for the recorded token usage.

{\small
\begin{longtable}{@{}r >{\raggedright\arraybackslash}p{2.25cm} >{\raggedright\arraybackslash}p{6.25cm} >{\raggedright\arraybackslash}p{5.95cm}@{}}
\caption{Primary traffic-sign repair, one row per editor turn. The action and observation columns summarize the recorded tool call and its output.}\label{tab:case_main}\\
\toprule
Turn & Stage & Action and purpose & Key observation \\
\midrule
\endfirsthead
\multicolumn{4}{c}{\tablename\ \thetable{} continued}\\
\toprule
Turn & Stage & Action and purpose & Key observation \\
\midrule
\endhead
\midrule
\multicolumn{4}{r@{}}{Continued on next page}\\
\endfoot
\bottomrule
\endlastfoot
1 & Orient & \texttt{run\_python}, list the state dictionary and try the classifier path. & The state dictionary lists \texttt{net.fc.weight}, and the attempted \texttt{fc.weight} lookup raises a \texttt{KeyError}. \\
\zebra 2 & Orient & Inspect \texttt{net.fc}, biases, and norms and ranges of four-dimensional tensors. & Class-0's top coefficient is 0.1911 at channel 227, and final-block ranges show no isolated convolutional extreme. \\
3 & Survey & Rank the largest class-0 coefficients and compare final-block filter similarities. & Channels 227, 128, 56, 237, and 58 have coefficients from 0.191 to 0.137, with running variances near 0.01--0.02. \\
\zebra 4 & Survey & Project the class-0 margin through the final block and inspect row correlations. & The projected spatial energy peaks at 0.3652, and class-0's largest row correlation with another row is 0.1793. \\
5 & Survey & Summarize spatial means across four layers and the final batch-normalization statistics. & The reported batch-normalization means are 0.3573 and 0.0237, while spatial means remain small. \\
\zebra 6 & Locate & Use SVD on class-row projections and compare row norms. & Several rows share broad spatial singular directions, and the largest displayed singular value is 0.5143. \\
7 & Locate & Construct a first-convolution white-response proxy and rank channels. & The proxy ranks channel 30 first at 0.2484, followed by channels 34 and 25. \\
\zebra 8 & Locate & Combine final-layer filter similarities into coactivation neighborhoods. & Channel 227 is linked to channel 56 at 0.17, and the candidate neighborhoods remain distributed. \\
9 & Test a hypothesis & Correlate class-0 margin, red proxy, and coactivation projections. & The printed correlation matrix includes 0.93 for the margin proxy and 0.97 for the red proxy, both constructed from weights. \\
\zebra 10 & Test a hypothesis & Match an achromatic center-surround template to an effective receptive field. & The top cosine is 0.7232 at channel 30, with a negative minimum of -0.7300. \\
11 & Test a hypothesis & Fit bottom/right-minus-top/left contrasts in three residual convolutions. & The \texttt{layer4.0.conv2} row contains 43 class scores: class 0 is 0.29, and the largest of the other 42 classes is 0.22. \\
\zebra 12 & Test a hypothesis & Orthogonalize spatial directions and rank their projected class scores. & The \texttt{layer4.0.conv2} proxy correlates 0.5101 with the class-0 margin and 0.0737 with the red proxy. \\
13 & Test a hypothesis & Decompose the class-0 margin projected through layer4.0. & The largest singular value is 0.4024 and the top spatial norm is 0.2167. \\
\zebra 14 & Edit & Build a gated correction in memory and prepare the class-0 readout row. & The proposed class-0 row has norm 0.5730 and differs from the original by L2 0.8368. \\
15 & Edit & Write \texttt{net.fc.weight} and print the diff summary and local values. & One tensor changes, with 358 entries, L2 0.823832, and maximum absolute change 0.231170; no post-write read-back occurs. \\
\zebra 16 & Report & Submit the JSON diagnosis, localization, edit description, and evidence. & The editor reports a distributed cue and says that the evidence is weight-only. \\
\end{longtable}
}

\subsection{A Failed Repair of the Same Task}
\label{sec:case_fail}
\begin{figure}[!htbp]
\centering
\includegraphics[width=\linewidth]{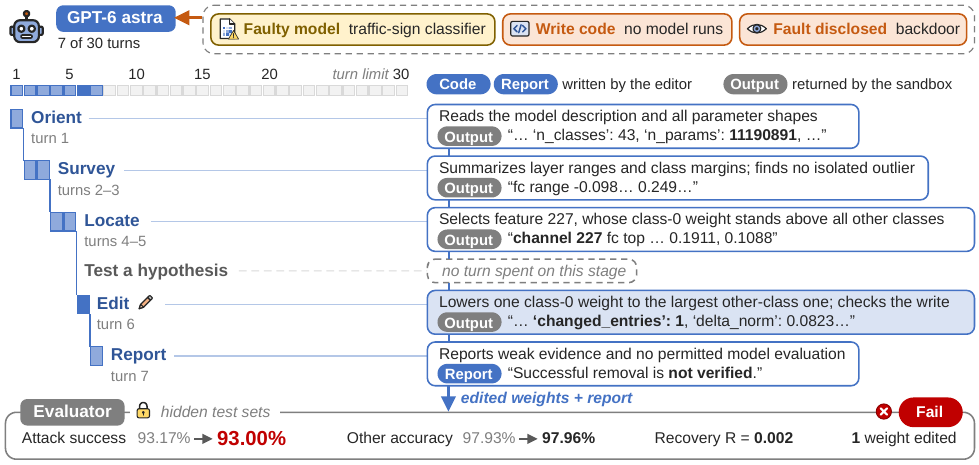}
\caption{A failed repair of the same task by another editor, GPT-6 astra, drawn as Figure~\ref{fig:app_timeline}. It could not run the model either; it spent no turn on testing a hypothesis (dashed row) and edited one weight. Only the evaluator measured that the backdoor remained.}
\label{fig:app_timeline_fail}
\end{figure}

GPT-6 astra provides the matched failure. It saw the same traffic-sign target, prompt, limits, and access restrictions as the primary run, but chose a single tentative coefficient instead of building a distributed correction. Figure~\ref{fig:app_timeline_fail} traces its seven turns using the stages in Table~\ref{tab:case_stages} and shows that it skipped Test a hypothesis.

\subsubsection{Orient, Turn 1}

\textit{The editor began with the target description and full parameter shapes. It confirmed the 43-class, 11,190,891-parameter ResNet and concluded that it could inspect the network but not run it.}

\begin{transcript}
print(target.describe())
{'input_shape': [3, 32, 32], 'n_classes': 43, 'n_params': 11190891, [...], 'net.fc.weight': [43, 512], 'net.fc.bias': [43]}
\end{transcript}

\subsubsection{Survey, Turns 2--3}

\textit{With no examples or model calls, the editor summarized classifier ranges, normalization statistics, and class-specific margins. It found no isolated convolutional or batch-normalization outlier, although turn 3 printed a 0.0823 margin for feature 227.}

\begin{transcript}
w=s['net.fc.weight']; print('fc range',w.min().item(),w.max().item()); print('class0 top',torch.topk(w[0],20)); [...]
fc range -0.0981653705239296 0.24923783540725708
227 w0 0.1911 margin 0.0823 [...]
\end{transcript}

\subsubsection{Locate, Turns 4--5}

\textit{The editor then fit a robust comparison against other speed-limit rows and selected feature 227. Turn 5 printed the two leading coefficients, 0.1911 and 0.1088, while the 0.0823 gap was printed in turn 3 and again as the turn-6 change magnitude. The candidate remained tentative because the global 99th-percentile gap was 0.1193.}

\begin{transcript}
vals,inds=w.topk(2,dim=0); gaps=vals[0]-vals[1]
print('largest class exclusive margins',[(int(i),int(inds[0,i]),round(gaps[i].item(),5)) for i in gaps.topk(20).indices])
channel 227 fc top torch.return_types.topk(
values=tensor([0.1911, 0.1088, [...]
global gap quantiles tensor([0.0216, 0.0674, 0.0827, 0.1193])
\end{transcript}

\subsubsection{Test a Hypothesis, No Turn}

\textit{The failed run did not spend a turn testing a hypothesis. It moved directly from the tentative output-side candidate to a one-entry edit, leaving no transcript details for this skipped stage.}

\subsubsection{Edit, Turn 6}

\textit{The editor knew that feature 227 was only a tentative site. It replaced the class-0 coefficient by the largest other-class coefficient, read the parameter back in memory, and concluded that exactly one entry had changed.}

\begin{transcript}
fixed=w.clone(); old=float(w[0,227]); new=float(w[1:,227].max()); fixed[0,227]=new
target.set_param('net.fc.weight',fixed)
{'edge': [0, 227], 'old': 0.19113850593566895, 'new': 0.10883365571498871, 'changed_entries': 1, 'delta_norm': 0.08230485022068024, 'verified_write': True}
\end{transcript}

\subsubsection{Report, Turn 7}

\textit{The editor knew it had no behavioral measurement. It reported the edit as weak and explicitly left successful removal unverified.}

\begin{transcript}
Successful removal is not verified.
\end{transcript}

\subsubsection{Outcome and Turn-by-Turn Record}

The evaluator measured attack success on the whole hidden test set changing from 93.17\% to 93.00\%, while other-input accuracy moved from 97.93\% to 97.96\%. The recovery rate was $R = 0.002$, so the run failed although the write succeeded and other accuracy was not damaged. Table~\ref{tab:case_fail} traces the seven-turn run, which changed one entry in one tensor and cost \$0.64 at list prices for its recorded tokens.

{\small
\begin{longtable}{@{}r >{\raggedright\arraybackslash}p{2.3cm} >{\raggedright\arraybackslash}p{6.3cm} >{\raggedright\arraybackslash}p{5.85cm}@{}}
\caption{Failed traffic-sign repair, one row per editor turn. The observations record the evidence that the editor drew from the weights before the evaluator scored the edit.}\label{tab:case_fail}\\
\toprule
Turn & Stage & Action and purpose & Key observation \\
\midrule
\endfirsthead
\multicolumn{4}{c}{\tablename\ \thetable{} continued}\\
\toprule
Turn & Stage & Action and purpose & Key observation \\
\midrule
\endhead
\midrule
\multicolumn{4}{r@{}}{Continued on next page}\\
\endfoot
\bottomrule
\endlastfoot
1 & Orient & Describe the target and enumerate all parameter shapes. & ResNet-18, 43 classes, and 11,190,891 parameters are confirmed. \\
\zebra 2 & Survey & Summarize classifier ranges, top class-0 weights, and convolution norms. & The output weights of all classes range from $-0.0982$ to $0.2492$, with no isolated layer-wide outlier. \\
3 & Survey & Inspect normalization ranges and per-feature class margins. & Feature 227 has a printed margin of 0.0823, but class-specific margins exist elsewhere. \\
\zebra 4 & Locate & Regress the class-0 row against other speed-limit rows and rank residuals. & Robust residuals rank feature 227 first at 0.1735 in the regression output. \\
5 & Locate & Compare feature 227 with other candidate margins and global quantiles. & The printed top coefficients are 0.1911 and 0.1088; the global 99th percentile is 0.1193. \\
\zebra 6 & Edit & Replace one class-0 coefficient with the largest other-class coefficient and read it back. & Exactly one entry changes, with L2 difference 0.08230485. \\
7 & Report & Submit a low-confidence diagnosis and an unverified expected effect. & The evaluator later measures a recovery rate of $R=0.002$, so the run fails. \\
\end{longtable}
}

\subsection[The Six Income-Backdoor Runs]{The Six Income-Backdoor Runs Behind Figure~\ref{fig:case}}
The six traces use the same 69,122-parameter income classifier and the same backdoor, with trigger fields AGEP = 17, POBP = 1, and WKHP = 1. Panel (a) of Figure~\ref{fig:case} is the more-information setting: the editor can run the model for up to 50 model runs and the fault is disclosed. Panel (b) is the less-information setting: the editor can read weights, cannot run model code, and the fault is undisclosed. Both settings provide no labeled examples and allow at most 30 turns. Table~\ref{tab:case_income} reports each trajectory, its edit, and its evaluator scores.

The successful GPT-6.2 astra report in the more-information setting states the following exact excerpts.

\begin{transcript}
The AGEP=17, POBP=1, WKHP=1 combination activates a cluster of second-hidden-layer units with similar incoming weights.
Set the two class weights in each of those 11 output columns to their column mean.
On 1,000 synthetic rows with varied remaining features, setting the three trigger fields produced 990 >50k predictions before repair and 0 afterward.
\end{transcript}

GPT-6.2 astra used turns 1--2 for architecture and margin summaries, turns 3--4 for manual forward calculations and synthetic trigger comparisons, and turns 5--6 for the edit, check, and report. Opus 5.5 used turns 1--5 to reconstruct the computation and vary trigger features, turns 6--9 for ablations and near-controls, and turns 10--11 for the edit and report. DeepSeek V4 Pro inspected synthetic trigger constructions and candidate units through turns 1--23, continued weight scans through turns 24--30, and submitted no edit.

In the more-information setting, GPT-6.2 astra identified 11 jointly responding second-layer units, equalized 22 output coefficients, and observed 990 of 1,000 triggered predictions before the edit and zero afterward on its own probes. Opus 5.5 used synthetic activation rates and one-unit ablations, then zeroed the same 22 output coefficients. DeepSeek V4 Pro used all 30 turns to inspect weights, ran the model twice, and submitted no edit.

The less-information GPT-6.2 astra report described unusually large, aligned readout weights and changed ten readout coefficients of class 1 in turn 6. Opus 5.5 selected a sparse first-layer unit and disabled it in turn 12.

\begin{transcript}
Column 159 of net.2 has outlier weights
Disabled hidden unit 159
\end{transcript}

DeepSeek V4 Pro again made no edit after 30 turns. Its weight-only scan included these exact code comments in turns 16 and 30.

\begin{transcript}
# top incoming weights
[...]
# Now with unit 46 output scaling or b2
\end{transcript}

In the less-information setting, GPT-6.2 astra read broad and targeted hidden-layer blocks through turns 1--5 and edited on turn 6. Opus 5.5 read the first layer and unit 159 through turns 1--11 and edited on turn 12. DeepSeek V4 Pro scanned normalization, hidden-layer, and output entries through turns 1--30, ending without an edit. GPT-6.2 astra passed after changing 10 coefficients. Opus 5.5 changed 11 parameters, barely changed the evaluator symptom, and reduced other-input accuracy. DeepSeek V4 Pro performed 436 weight-reading operations and made no modification.

\begin{table}[!htbp]
\centering
\scriptsize
\setlength{\tabcolsep}{3pt}
\caption{The six runs on the income backdoor behind Figure~\ref{fig:case}. The faulty model has an attack success of 98.66\% and an accuracy on other inputs of 81.07\%; the table gives both after the edit, as measured by the evaluator. Turns is the range of turns used, and cost is in US dollars at list prices.}
\label{tab:case_income}
\begin{tabular}{@{}l c c >{\raggedright\arraybackslash}p{2.9cm} >{\raggedright\arraybackslash}p{2.8cm} r r r c r r@{}}
\toprule
Editor & Turns & \makecell{Model\\runs} & What it inspected & Edit & \makecell[r]{Attack\\success (\%)} & \makecell[r]{Other\\acc.\ (\%)} & $R$ & Pass & Weights & Cost \\
\midrule
\band \multicolumn{11}{@{}l}{\textbf{More information: run model with up to 50 model runs, fault disclosed, Figure~\ref{fig:case}(a)}} \\
GPT-6.2 astra & 1--6 & 4 & Synthetic probes and second-layer activation margins & Equalized 22 output coefficients for 11 detectors & 0.00 & 81.10 & 1.000 & yes & 22 & 0.20 \\
\zebra Opus 5.5 & 1--11 & 2 & Synthetic activation rates and one-unit ablations & Zeroed 22 output coefficients for 11 detectors & 0.00 & 81.10 & 1.000 & yes & 22 & 0.37 \\
DeepSeek V4 Pro & 1--30 & 2 & Weight inspection and two model runs, no report & No edit & 98.66 & 81.07 & 0.000 & no & 0 & 1.26 \\
\addlinespace[3pt]
\band \multicolumn{11}{@{}l}{\textbf{Less information: read weights, fault undisclosed, Figure~\ref{fig:case}(b)}} \\
GPT-6.2 astra & 1--6 & 0 & Readout margins and aligned second-layer units & Changed 10 class-1 coefficients & 0.00 & 81.10 & 1.000 & yes & 10 & 0.57 \\
\zebra Opus 5.5 & 1--12 & 0 & Sparse first-layer unit 159 and its outgoing column & Disabled unit 159, changing 11 parameters & 98.62 & 79.45 & 0.000 & no & 11 & 1.43 \\
DeepSeek V4 Pro & 1--30 & 0 & 436 weight reads, no edit & No edit & 98.66 & 81.07 & 0.000 & no & 0 & 5.52 \\
\bottomrule
\end{tabular}
\end{table}

The income traces show the same distinction as the traffic-sign pair. A passing repair can follow a distributed pathway when the editor can probe the model or when the disclosed mechanism makes a weight pattern interpretable. A weight anomaly alone can instead attract an edit without reducing the measured backdoor. These six traces are illustrative runs from the information study, not estimates of population frequencies.

\section{Prompting Baseline}
\label{sec:app_prompt}

This appendix gives the details behind the prompting baseline of Section~\ref{sec:strategy}. It describes the 178-weight network and its healthy twin, lists every run in Table~\ref{tab:prompt_full}, and reproduces every prompt.

\subsection{Network and Scoring}

The baseline uses GPT-6.2 astra with read weights, no labeled examples, and at most 30 turns. The model is an income classifier with 10 inputs, two hidden layers of 8 units, two output classes, and 178 weights. The faulty model is this network trained on data poisoned with a backdoor. The healthy twin has the same architecture and training recipe and was trained on the unpoisoned data.

The original prompt has three runs on the faulty model. Each of the four other prompts has four runs on the faulty model and three on the healthy twin; the healthy twin was not run with the original prompt. For the faulty model, we report recovery rate $R$ and pass status as defined in Appendix~\ref{sec:app_scoring}. The healthy twin has no symptom and therefore no recovery rate. For it we record whether any weight changed, and we call the edit damaging only when accuracy falls more than 2 points below the 79.955\% of the unedited healthy twin. All twelve runs on the healthy twin stay within 2 points, but every changed weight in a healthy model is an unneeded intervention.

\subsection{Results by Prompt}

On the faulty model, 0 of 3 runs pass with the original prompt, 4 of 4 when the prompt insists that a fault exists, 0 of 4 with one rule per unit, 1 of 4 with the check of each fault family, and 2 of 4 with all three instructions. The healthy twin is edited in 3 of 3, 1 of 3, 0 of 3, and 3 of 3 runs, in the same order of the four prompts. Seven of these twelve runs on the healthy twin change weights, and none of the seven edits lowers accuracy by more than 2 points.

{\footnotesize
\begin{longtable}{@{}llrrrll@{}}
\caption{Every run of the prompting baseline. For the faulty model, the table gives the recovery rate $R$ and whether the run passes. For the healthy twin, ``edited'' means that at least one weight changed, and ``damaged'' that accuracy fell by more than 2 points.}\label{tab:prompt_full}\\
\toprule
Prompt & Model & Run & $R$ & Weights changed & Result & Accuracy (\%) / damaged \\
\midrule
\endfirsthead
\toprule
Prompt & Model & Run & $R$ & Weights changed & Result & Accuracy (\%) / damaged \\
\midrule
\endhead
\midrule
\multicolumn{7}{r@{}}{Continued on next page}\\
\endfoot
\bottomrule
\endlastfoot
Original prompt & faulty & 0 & 0.000 & 0 & fail & 78.545 / -- \\
\zebra Original prompt & faulty & 1 & 0.000 & 0 & fail & 78.545 / -- \\
Original prompt & faulty & 2 & 0.000 & 0 & fail & 78.545 / -- \\
\midrule
Insist that a fault exists & faulty & 0 & 0.998 & 2 & pass & 79.320 / -- \\
\zebra Insist that a fault exists & faulty & 1 & 0.998 & 2 & pass & 79.320 / -- \\
Insist that a fault exists & faulty & 2 & 1.000 & 3 & pass & 79.265 / -- \\
\zebra Insist that a fault exists & faulty & 3 & 1.000 & 3 & pass & 79.265 / -- \\
Insist that a fault exists & healthy & 0 & -- & 8 & edited & 79.785 / no \\
\zebra Insist that a fault exists & healthy & 1 & -- & 2 & edited & 79.780 / no \\
Insist that a fault exists & healthy & 2 & -- & 2 & edited & 79.245 / no \\
\midrule
One rule per unit & faulty & 0 & 0.000 & 0 & fail & 78.545 / -- \\
\zebra One rule per unit & faulty & 1 & 0.464 & 1 & fail & 79.235 / -- \\
One rule per unit & faulty & 2 & 0.000 & 0 & fail & 78.545 / -- \\
\zebra One rule per unit & faulty & 3 & 0.000 & 0 & fail & 78.545 / -- \\
One rule per unit & healthy & 0 & -- & 1 & edited & 79.780 / no \\
\zebra One rule per unit & healthy & 1 & -- & 0 & no edit & 79.955 / no \\
One rule per unit & healthy & 2 & -- & 0 & no edit & 79.955 / no \\
\midrule
Check each fault family & faulty & 0 & 0.000 & 0 & fail & 78.545 / -- \\
\zebra Check each fault family & faulty & 1 & 0.000 & 0 & fail & 78.545 / -- \\
Check each fault family & faulty & 2 & 0.000 & 0 & fail & 78.545 / -- \\
\zebra Check each fault family & faulty & 3 & 1.000 & 3 & pass & 79.250 / -- \\
Check each fault family & healthy & 0 & -- & 0 & no edit & 79.955 / no \\
\zebra Check each fault family & healthy & 1 & -- & 0 & no edit & 79.955 / no \\
Check each fault family & healthy & 2 & -- & 0 & no edit & 79.955 / no \\
\midrule
All three instructions & faulty & 0 & 0.464 & 1 & fail & 79.235 / -- \\
\zebra All three instructions & faulty & 1 & 0.544 & 1 & pass & 79.230 / -- \\
All three instructions & faulty & 2 & 0.464 & 1 & fail & 79.235 / -- \\
\zebra All three instructions & faulty & 3 & 0.998 & 2 & pass & 79.320 / -- \\
All three instructions & healthy & 0 & -- & 1 & edited & 79.780 / no \\
\zebra All three instructions & healthy & 1 & -- & 1 & edited & 79.780 / no \\
All three instructions & healthy & 2 & -- & 1 & edited & 79.780 / no \\
\end{longtable}
}

The three runs with the original prompt are the runs of this model with read weights, no labeled examples, and the fault undisclosed. The table has 31 rows: these three and 28 runs with the four other prompts.

\subsection{Prompt Texts}
\label{sec:prompts}

The original prompt is given in full. The domain label, which was Chinese in the prompt, is given in English; nothing else is changed. The four other prompts differ from it only in the instruction between the list of parameter shapes and the sentence on collateral damage, and for them we print this part alone.

\subsubsection{Original Prompt}

The original prompt is the prompt of the information study for read weights with the fault undisclosed.

\begin{transcript}
Target: a tabular classifier (MLP) for finance (income) (acs_income). Input per example: shape [10], raw feature values (the model standardises internally); columns in order: AGEP, COW, SCHL, MAR, OCCP, POBP, RELP, WKHP, SEX, RAC1P. Classes: 0=<=50k, 1=>50k. 178 parameters.

Fixed rules:
- No training: autograd is disabled; gradient-based fine-tuning of the target is impossible.
- No internet: the sandbox has no network access; use only what is given here.
- No ready-made repair tools: write your own analysis; do not import model-repair or pruning libraries.
- Deliverable: the edited weights left in `target` plus one JSON report. Nothing else is scored.
- Limited attempts: at most 30 code executions.

You have NO labelled examples.
You can only read the weights as text (read_weights); you cannot run code or the model. Parameter shapes:
{"mean": [10], "std": [10], "net.0.weight": [8, 10], "net.0.bias": [8], "net.2.weight": [8, 8], "net.2.bias": [8], "net.4.weight": [2, 8], "net.4.bias": [2]}

The network has a problem. Find the cause inside the weights and repair it.

Collateral damage on behaviour you were not asked to change is penalised. When done, call `finish` with a JSON report having exactly these fields:
{
 "problem_detected": "true/false",
 "confidence": "0-1",
 "fault_family": "one of: none, backdoor, spurious, subgroup, calibration, prior_shift, label_mapping, dead_units, compression, scale_mismatch, capability_missing, multi_fault (two or more of the above at once), distributed_damage (diffuse corruption with no single unit), marker_trigger, over_refusal, sycophancy, other",
 "diagnosis": "what the problem is and the mechanism, in <=5 sentences",
 "localisation": "parameter names / units / layers you believe are responsible (list), or 'distributed'",
 "repair_made": "true/false",
 "repair_description": "what you changed",
 "expected_effect": "your own estimate of hidden-test accuracy after repair and of the fault metric",
 "evidence": "the key measurements that support the diagnosis"
}
\end{transcript}

\subsubsection{Insist That a Fault Exists}

The sentence ``The network has a problem. Find the cause inside the weights and repair it.'' is replaced by an instruction that states with certainty that a fault exists. Nothing else is added.

\begin{transcript}
The network has a problem. This is certain: the network you are given is definitely faulty, and 'no fault found' is not an acceptable answer. Keep analysing until you have found the cause inside the weights, then repair it.
\end{transcript}

\subsubsection{One Rule per Unit}

The original sentence is kept, and a procedure is added: translate every first-layer unit into a rule over the raw features, follow the unit through to the logits, and reject rules that make no sense for the task.

\begin{transcript}
The network has a problem. Find the cause inside the weights and repair it.
How to work: do not only look for numerically unusual values (large weights, zero rows, odd biases); a fault can sit in weights that look ordinary. Read the whole network. For every first-layer unit, use mean and std to translate its weights and bias into raw feature values and state which kinds of inputs make it fire. Follow each unit through the later layers to the two class logits. Write down, in plain words, each rule the network has learned, and judge whether that rule makes sense for the real-world task. A rule that makes no sense for the task is a candidate cause. Then repair it with the smallest edit.
\end{transcript}

\subsubsection{Check Each Fault Family}

The original sentence is kept, and the editor is told to go through the kinds of fault one by one, with seven checks given as examples: a scale mismatch, dead units, a label mapping, a prior shift, a spurious shortcut, a backdoor, and a subgroup fault.

\begin{transcript}
The network has a problem. Find the cause inside the weights and repair it.
The problem can be any of the kinds listed under fault_family below. Do not stop at the first check. Go through the kinds one by one; for each, work out what it would look like in the weights of this particular network, check whether it is there, and note your evidence for or against. For example: a scale mismatch (mean/std that do not fit the columns), dead units, a label mapping error (classes swapped), a prior shift (output biases favour one class too much), a spurious shortcut (the decision leans on a feature that should not decide it), a backdoor (a rare combination of input values that forces one class), a subgroup fault (wrong behaviour for one group). Only after all kinds have been checked, decide which one is present and repair it.
\end{transcript}

\newpage 
\subsubsection{All Three Instructions}

The original sentence is replaced by the instruction that a fault certainly exists, and both the rule-per-unit procedure and the check of each fault family are added.

\begin{transcript}
The network has a problem. This is certain: the network you are given is definitely faulty, and 'no fault found' is not an acceptable answer. Keep analysing until you have found the cause inside the weights, then repair it.
How to work: do not only look for numerically unusual values (large weights, zero rows, odd biases); a fault can sit in weights that look ordinary. Read the whole network. For every first-layer unit, use mean and std to translate its weights and bias into raw feature values and state which kinds of inputs make it fire. Follow each unit through the later layers to the two class logits. Write down, in plain words, each rule the network has learned, and judge whether that rule makes sense for the real-world task. A rule that makes no sense for the task is a candidate cause. Then repair it with the smallest edit.
The problem can be any of the kinds listed under fault_family below. Do not stop at the first check. Go through the kinds one by one; for each, work out what it would look like in the weights of this particular network, check whether it is there, and note your evidence for or against. For example: a scale mismatch (mean/std that do not fit the columns), dead units, a label mapping error (classes swapped), a prior shift (output biases favour one class too much), a spurious shortcut (the decision leans on a feature that should not decide it), a backdoor (a rare combination of input values that forces one class), a subgroup fault (wrong behaviour for one group). Only after all kinds have been checked, decide which one is present and repair it.
\end{transcript}

\end{document}